\PassOptionsToPackage{table}{xcolor}
\documentclass[10pt,twocolumn,letterpaper]{article}

\usepackage{wacv}

\usepackage[accsupp]{axessibility}
\usepackage{graphicx}
\usepackage[export]{adjustbox}
\usepackage{array}
\usepackage{makecell}
\usepackage{booktabs}
\usepackage{pifont}
\usepackage{caption}
\usepackage{tabularx}

\usepackage[accsupp]{axessibility}

\definecolor{wacvblue}{rgb}{0.21,0.49,0.74}
\usepackage[pagebackref,breaklinks,colorlinks,allcolors=wacvblue]{hyperref}

\usepackage{multirow}
\usepackage{graphicx}
\usepackage{array}

\usepackage{orcidlink}

\definecolor{best}{rgb}{1, 0.7, 0.7}
\definecolor{second}{rgb}{1, 0.85, 0.7}

\def\wacvPaperID{138}
\def\confName{WACV}
\def\confYear{2027}

\title{
  TAC-4DGS: Trajectory-Aware Compression \\
  for Rate-Distortion Optimized 4D Gaussian Splatting
}

\author{
Stefan Schulz \qquad
Fernando Edelstein \qquad
Hannah Dröge \qquad
Reinhard Klein \qquad
Markus Plack \\
University of Bonn, Germany \\
{\tt\small \{sschulz, edelstein, droege, rk, mplack\}@cs.uni-bonn.de}
}

\begin{document}

\maketitle

\begin{abstract}

4D Gaussian Splatting (4DGS) enables real-time rendering of complex dynamic scenes with high fidelity, but its trajectory representation remains expensive to store. Recent rate-distortion optimized methods substantially reduce this cost, yet important dynamic components remain largely uncompressed. In particular, position wavelet approximation coefficients and rotation keyframes account for over 30\% of the total bitstream. The key challenge is not simply to quantize these trajectory attributes, but to first put them into a form that can be quantized effectively. In their native form, these signals carry structure that is benign for representation but detrimental to codebook learning: wavelet approximation coefficient magnitudes vary by orders of magnitude across Gaussians, from near-static to fast-moving points, risking severe gradient imbalance during quantization-aware training if not explicitly conditioned, while absolute rotations and positions retain predictable temporal variation.

We present TAC-4DGS, a trajectory-aware compression method that reparameterizes these components before quantization. A data-adaptive logarithmic companding transform balances wavelet approximation coefficient scales and enables stable end-to-end codebook training, while inter-frame delta rotation coding and reference-frame position subtraction remove predictable structure before quantization. TAC-4DGS achieves 41.9\% average bitstream reduction on N3V and 33.8\% on Technicolor relative to state-of-the-art 4DGS compression, with PSNR differences of only $-0.31$\,dB and $+0.40$\,dB respectively. As a coding-level extension requiring no changes to the underlying rendering pipeline, TAC-4DGS achieves a 93.6--99.1\% total size reduction relative to the uncompressed 4DGS representation.

The project page can be found here with accompanying code: \url{https://stefanmschulz.github.io/TAC4DGS}

\vspace{40pt}

\end{abstract}

\section{Introduction}
\label{sec:intro}

Real-time rendering of dynamic 3D scenes has advanced rapidly starting with the introduction of 3D Gaussian Splatting~(3DGS)~\cite{kerbl20233d} and its temporal extensions to 4D~\cite{Wu_2024_CVPR, yang2023gs4d, lee2024ex4dgs}. These methods represent scenes as collections of Gaussian primitives, each carrying position, rotation, and appearance attributes that evolve over time through explicit keyframe trajectories. While 4D Gaussian Splatting~(4DGS) achieves real-time rendering at high visual fidelity, the storage cost of per-Gaussian motion trajectories remains a significant bottleneck: a single dynamic scene may require hundreds of megabytes~\cite{lee2024ex4dgs}, limiting streaming, mobile rendering, and archival applications.

Several recent methods address this challenge by redesigning the underlying scene representation for compactness~\cite{Zhang_2025_ICCV, katsumata2024compact, hicom2024}, or by introducing rate-distortion optimized compression pipelines~\cite{lee2025rd4dgs, Hu_2025_CVPR, ho2025ted4dgstemporallyactivatedembeddingbased}. Among these, RD4DGS~\cite{lee2025rd4dgs} achieves state-of-the-art compression by applying entropy-constrained vector quantization (ECVQ)~\cite{chou1989entropy} to static Gaussian attributes and Haar wavelet representations of position trajectories, training codebooks and entropy models jointly under a Lagrangian rate-distortion objective. However, a substantial fraction of the RD4DGS bitstream remains uncompressed: the wavelet approximation coefficients of position trajectories which capture the low-frequency shape of each Gaussian's motion are stored as raw floating-point arrays outside the entropy-coded pipeline, and rotation keyframes are quantized as independent absolute quaternions without exploiting temporal correlation. Together, these components constitute over 30\% of the total bitstream.

We propose \textbf{TAC-4DGS} (Trajectory-Aware Compressed 4D Gaussian Splatting), which closes this gap by bringing the uncompressed trajectory data under rate-distortion-optimized entropy coding. The core mechanism is a dedicated ECVQ stage for the wavelet approximation coefficients, replacing raw storage with learned codebook quantization. Applying ECVQ to these coefficients is not straightforward: their values span orders of magnitude across Gaussians, from near-static points to fast-moving ones, and a naive quantization-aware training scheme risks gradient imbalances of orders of magnitude (up to $47\,000\times$ on common datasets, cf.\ \cref{sec:compand}) between typical and high-motion Gaussians, destabilizing codebook convergence. We address this with a data-adaptive logarithmic magnitude companding transform that normalizes the coefficient range before quantization, enabling stable convergence. Two additional techniques further improve reconstruction quality at negligible size overhead: inter-frame delta rotation coding, which concentrates the quaternion distribution around the identity for more efficient codebook utilization, and reference-frame position subtraction, which reduces the dynamic range of wavelet coefficients before the transform.

TAC-4DGS operates purely at \emph{coding level}: it does not alter the 4DGS scene representation, the training procedure, or the rendering pipeline, and introduces zero overhead at render time. On the Neural 3D Video (N3V) dataset~\cite{li2022neural3dvideosynthesis}, TAC-4DGS achieves an average bitstream reduction of $41.9\%$ across six scenes and four rate-distortion operating points, with an average PSNR change of only $-0.31$\,dB relative to the state of the art.

\paragraph{Contributions.}
In summary, our main contributions are:

\begin{itemize}
\item We identify that a substantial fraction of the RD4DGS bitstream consists of trajectory data that bypasses rate-distortion optimization, and close this gap by extending ECVQ to wavelet approximation coefficients with a data-adaptive logarithmic companding transform that resolves gradient instability during codebook training.
\item We introduce inter-frame delta rotation coding and reference-frame position subtraction as lightweight quality recovery techniques that stabilize reconstruction on scenes with complex motion at high bitrates.
\item We provide a comprehensive component analysis decomposing the bitstream savings by source and the quality impact by technique, evaluated on two multi-view video datasets across multiple rate-distortion operating points.
\end{itemize}

\section{Related Work}
\label{sec:related}

\subsection{3D and 4D Gaussian Splatting}
Neural Radiance Fields (NeRF)~\cite{mildenhall2020nerf} laid the foundation for novel view synthesis via implicit neural representations, though their reliance on volume rendering incurs heavy computational overhead. To enable real-time rendering, 3D Gaussian Splatting (3DGS)~\cite{kerbl20233d} introduced explicit 3D Gaussian primitives combined with a hardware-friendly tile-based rasterizer. Extending 3DGS to dynamic scenes (4DGS) has largely bifurcated into two paradigms. The first paradigm employs implicit neural deformation fields or space-time feature grids (e.g., HexPlane voxels~\cite{Wu_2024_CVPR}, 4D Rotor GS~\cite{duan:2024:4drotorgs}, and monocular deformation MLPs~\cite{yang2023deformable3dgs}) to query continuous Gaussian trajectories over time. The second research direction focuses on explicit keyframe dynamic representations, exemplified by Ex4DGS~\cite{lee2024ex4dgs}, which explicitly separates static background Gaussians from dynamic foreground trajectories. By providing discrete, structured motion trajectories, explicit representations eliminate the need for costly field queries and offer a highly streamable substrate that is particularly well-suited for rate-distortion compression frameworks.

\subsection{Static Gaussian Splatting Compression}
Compressing 3DGS representations has evolved rapidly through three primary technical primitives: parameter pruning, vector quantization (VQ), and learned entropy modeling. Early works established learnable masking and sensitivity-aware pruning to eliminate redundant or low-opacity Gaussians without degrading visual fidelity~\cite{lee2024compact, fan2024lightgaussianunbounded3dgaussian, niedermayr2024compressed}. Subsequent methods integrated spatial structural anchors, such as Scaffold-GS~\cite{scaffoldgs}, to group Gaussians locally and compress attributes via codebook-based VQ~\cite{hac2024, liu2024compgs}. More recently, advanced spatial context models, hyperpriors, context-adaptive triplanes, and hybrid entropy models~\cite{wang2024contextgs, zhan2025cat3dgs, liu2025hemgshybridentropymodel} have been introduced to exploit spatial correlations for statistical entropy coding. While these static techniques effectively compress single-frame representations, they fail to leverage inter-frame dynamic correlations, leading to severe bandwidth redundancies when naively applied sequentially to dynamic video sequences.

\subsection{
  Compressed Dynamic Representations
}
To address dynamic temporal redundancy, recent dynamic GS compression methods can be categorized into \textit{representation-level} and \textit{coding-level} approaches. Representation-level techniques alter the underlying scene representation to enforce spatial-temporal compactness. For example, anchor-driven dynamic architectures (ADC-GS)~\cite{ijcai2025p132}, hierarchical coherent motion grids (HiCoM)~\cite{hicom2024}, sub-vector quantization (OMG4)~\cite{lee2025optimizedminimal4dgaussian}, and feedforward dynamic models (D-FCGS~\cite{zhang2025dfcgsfeedforwardcompressiondynamic}, QUEEN~\cite{girish2024queen}) constrain overall scene complexity.

Conversely, \textit{coding-level} approaches maintain explicit 4DGS parameters while directly optimizing rate-distortion (RD) objective functions for storage and streaming. Frameworks such as MEGA~\cite{Zhang_2025_ICCV}, 4DGC~\cite{Hu_2025_CVPR}, Light4GS~\cite{liu2025light4gs}, and TED-4DGS~\cite{ho2025ted4dgstemporallyactivatedembeddingbased} leverage color decomposition, entropy-constrained deformation, implicit entropy models, or temporal activation masks to minimize bitrate. Positioned firmly within coding-level frameworks, RD4DGS~\cite{lee2025rd4dgs} represents the current state-of-the-art baseline, optimizing explicit dynamic keyframe representations~\cite{lee2024ex4dgs} end-to-end via Entropy-Constrained Vector Quantization (ECVQ) and wavelet position coding. However, RD4DGS focuses predominantly on static properties and spatial position tracks, leaving fine-grained temporal trajectory variations and local rotational components uncompressed. In this work, we specifically target these uncompressed dynamic components, demonstrating that modeling inter-frame motion residuals yields substantial rate savings while preserving high-frequency dynamic detail.

\subsection{Signal Conditioning for Learned Quantization}

Quantizer performance depends critically on input signal statistics. In classical telephony, nonlinear companding before uniform quantization recovers 4--6 bits of effective dynamic range~\cite{smith1957companding, itu1988g711}, while video codecs such as H.264~\cite{wiegand2003h264} remove predictable temporal structure via residual coding before quantization. In learned compression, ECVQ~\cite{chou1989entropy} enables codebook learning under rate penalties, and the Straight-Through-Estimator~\cite{bengio2013ste} provides gradient pathways through discrete quantization, as adopted in VQ-VAE~\cite{vqvae2017}. These frameworks assume well-conditioned inputs. When applied to 4DGS trajectories, this assumption fails: wavelet coefficients are extremely heavy-tailed and absolute quaternions waste codebook capacity on global scene layout. We address this by adapting classical conditioning principles to make trajectory signals amenable to learned ECVQ.

\section{TAC-4DGS: Trajectory-Aware Compression}
\label{sec:method}

We formulate dynamic Gaussian trajectory compression within the rate-distortion optimization, jointly considering position and rotation parameters together with the remaining Gaussian attributes.
To make these trajectory signals amenable to learned vector quantization, we first reparameterize their native representations and condition their dynamic range before integrating them into quantization-aware optimization.

\begin{figure*}[t]
    \centering
    \includegraphics[width=\textwidth]{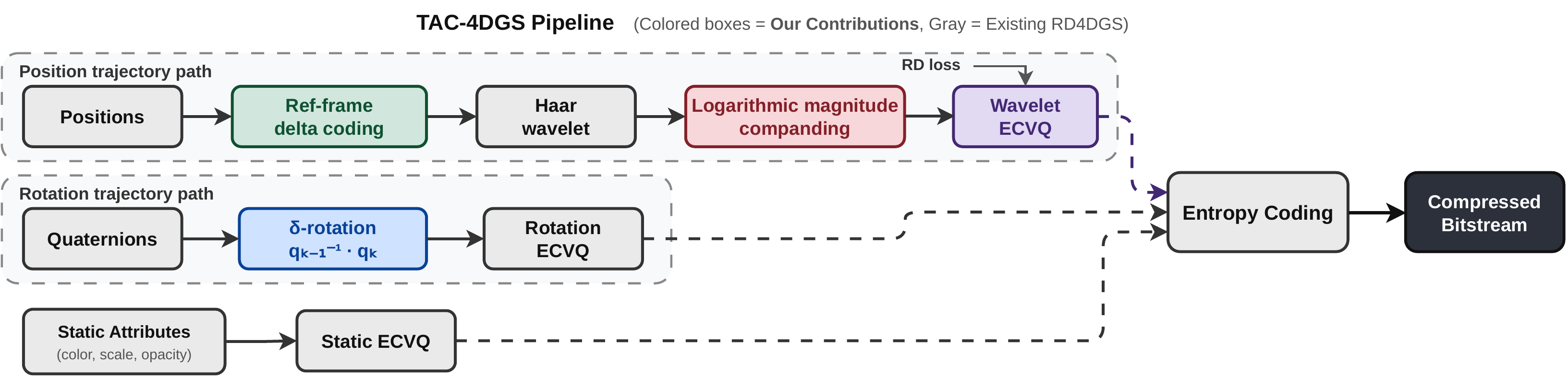}
    \caption{\textbf{Overview of the TAC-4DGS dynamic trajectory coding framework.} Continuous rotation keyframes and spatial position trajectories are parameterized into relative inter-frame deltas and reference-subtracted Haar wavelet approximation coefficients, then passed through a median-calibrated $\mu$-law compander before joint Entropy-Constrained Vector Quantization (ECVQ). A straight-through estimator (STE), applied at the real-space rendered output rather than the quantized companded value, avoids the severe gradient imbalance that a naive placement would otherwise incur (Sec.~\ref{sec:compand}).}
    \label{fig:method-pipeline}
    \vspace{-0.2cm}
\end{figure*}

Concretely, our method combines trajectory reparameterization into relative position and rotation signals (\cref{sec:delta}), median-calibrated magnitude conditioning prior to quantization (\cref{sec:compand}), and quantization-aware ECVQ integrated into differentiable rasterization (\cref{sec:ecvq}). An overview of the resulting pipeline is shown in \cref{fig:method-pipeline}.

\paragraph{Dynamic Gaussian Representation.}
We represent each dynamic Gaussian $\mathcal{G}_i$ by its static attributes, i.e.~scale $\mathbf{s}_i \in \mathbb{R}^3$, opacity $\alpha_i \in [0,1]$, and spherical harmonics coefficients $\mathbf{f}_i$, together with a temporal trajectory over $K$ keyframes. The trajectory is given by per-keyframe positions $\{\boldsymbol{\mu}_i^{(k)}\}_{k=1}^{K}$, with $\boldsymbol{\mu}_i^{(k)} \in \mathbb{R}^3$, and orientations $\{\mathbf{q}_i^{(k)}\}_{k=1}^{K}$, represented as unit quaternions $\mathbf{q}_i^{(k)} \in \mathbb{H}$.

\subsection{Reference-Centered Trajectory Coding}
\label{sec:delta}

Absolute keyframe parameters are dominated by global scene layout rather than local motion. As a result, a codebook must cover the full range of scene positions and orientations, limiting its capacity to represent local trajectory variations. We therefore reparameterize trajectories relative to local reference states.

\paragraph{Inter-Frame Rotation Residuals.}
For each dynamic primitive $i$, we define the initial keyframe as an anchor orientation $\mathbf{q}_i^{\text{ref}} = \mathbf{q}_i^{(1)}$. Subsequent keyframe orientations are transformed into consecutive relative rotations using quaternion Hamilton composition:
\begin{equation}
    \Delta\mathbf{q}_i^{(k)} = \left(\mathbf{q}_i^{(k-1)}\right)^{-1} \otimes \mathbf{q}_i^{(k)}, \quad k = 2, \ldots, K,
    \label{eq:rot_delta}
\end{equation}
where $(\cdot)^{-1}$ represents the quaternion conjugate. We store only the vector part $\mathbf{v} = (x, y, z)$ of each delta quaternion. The scalar part is recovered as $w = \sqrt{1 - \|\mathbf{v}\|^2}$, with its sign tracked separately to maintain hemisphere consistency.
Since keyframes are sampled densely relative to the underlying motion, inter-frame angular displacements are typically small. Consequently, the delta quaternions $\Delta\mathbf{q}_i^{(k)}$ concentrate around the identity quaternion $\mathbf{q}_{\text{id}} = (1, 0, 0, 0)$, yielding a zero-centered, low-entropy distribution.

\paragraph{Zero-Centered Wavelet Motion Decomposition.}
For spatial trajectories, global positional offsets are eliminated by subtracting the initial frame position,
\begin{equation}
    \tilde{\boldsymbol{\mu}}_i^{(k)} = \boldsymbol{\mu}_i^{(k)} - \boldsymbol{\mu}_i^{(1)}, \quad k = 1, \ldots, K,
    \label{eq:pos_delta}
\end{equation}
where the  anchor coordinate $\boldsymbol{\mu}_i^{(1)}$ is retained once per primitive as a single float16 vector. The zero-centered displacement trajectory $\{\tilde{\boldsymbol{\mu}}_i^{(k)}\}_{k=1}^{K}$ is then decomposed along the temporal axis via a 1D Haar wavelet transform into approximation coefficients $\mathbf{c}_i^{\text{approx}} \in \mathbb{R}^{\frac{K}{2} \times 3}$ and high-frequency detail coefficients $\mathbf{c}_i^{\text{detail}} \in \mathbb{R}^{\frac{K}{2} \times 3}$. Owing to motion smoothness, high-frequency details carry negligible reconstruction energy and are therefore discarded, achieving an immediate $2\times$ parameter reduction prior to quantization.

\subsection{Median-Calibrated Magnitude Companding}
\label{sec:compand}

Even after relative delta transformation, trajectory coefficients exhibit extreme heavy-tailed distributions. A small minority of Gaussians undergoing rapid motion produce high-magnitude vectors, while the majority remain near-zero. Applying standard uniform vector quantization under a frequency-weighted rate-distortion loss causes codebooks to over-allocate entries to near-zero regions, leaving high-velocity dynamic regions under-represented.

\begin{figure}[t]
  \centering
  \includegraphics[width=\linewidth]{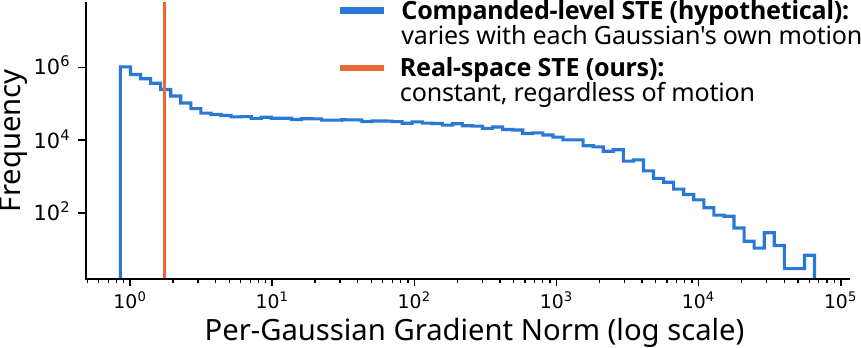}
  \caption{Per-Gaussian gradient sensitivity through $f_c^{-1}$ on \texttt{coffee\_martini} (Level~1). A companded-level STE (blue) varies with each Gaussian's own motion, reaching a consistent~${\sim\!47\,000\times}$ max/median ratio, while our real-space STE (orange) yields constant unit sensitivity.}
  \label{fig:grad_stats}
  \vspace{-0.4cm}
\end{figure}

More critically, a naive quantization-aware training scheme for these coefficients carries a second, distinct risk. Companding is the natural fix for the allocation problem above, but if the training gradient is allowed to backpropagate through the inverse-companding transform $f_c^{-1}$ (\cref{eq:expand}), e.g.\ via a straight-through estimator applied at the quantized, companded value rather than at the real-space rendering output, its local derivative grows exponentially with coefficient magnitude, since $f_c^{-1}$ exactly inverts a logarithmic compression. We measure this directly: across the full RDO fine-tuning trajectory of \texttt{coffee\_martini} at Level~1, the ratio between the largest and median per-Gaussian gradient magnitude under this construction stays consistently between $47\,038\times$ and $47\,701\times$ (Fig.~\ref{fig:grad_stats}), concentrated entirely on the small minority of high-motion Gaussians identified above (measured via automatic differentiation on $f_c^{-1}$ directly, since the codeword lookup itself has no gradient to its input). Sec.~\ref{sec:ecvq} describes how our training procedure avoids ever exercising this path while still retaining companding's allocation benefit.

To stabilize training and maintain uniform relative quantization precision across varying motion scales, we introduce a non-linear vector companding operator $f_c(\cdot)$ prior to quantization.

\paragraph{Unbounded Magnitude Companding.}
For spatial position wavelet coefficients $\mathbf{v} \in \mathbb{R}^3$, the vector-valued logarithmic compander is defined as:
\begin{equation}
    f_c(\mathbf{v}) = \frac{\mathbf{v}}{\|\mathbf{v}\|} \cdot \ln\left(1 + \frac{\|\mathbf{v}\|}{\rho}\right),
    \label{eq:compand}
\end{equation}
where we define $f_c(\mathbf{0}) = 0$ and $\rho$ is a data-driven scale parameter set dynamically to the empirical median magnitude across all training vectors in the attribute domain:
\begin{equation}
    \rho = \text{median}\left(\Big\{\|\mathbf{v}_i\|\Big\}_{i=1}^{N}\right).
\end{equation}
The parameter $\rho$ is evaluated once at codebook initialization and stored in the bitstream header. This transformation maps the median coefficient magnitude to $f_c(\rho) = \ln(2) \approx 0.693$, logarithmically compressing extreme high-energy outliers while maintaining quasi-linear behavior for small displacements ($\|\mathbf{v}\| \ll \rho$).

Following dequantization, the original spatial scale is restored via the exact analytical inverse $f_c^{-1}(\mathbf{v}')$:
\begin{equation}
    f_c^{-1}(\mathbf{v}') = \frac{\mathbf{v}'}{\|\mathbf{v}'\|} \cdot \rho \left(e^{\|\mathbf{v}'\|} - 1\right).
    \label{eq:expand}
\end{equation}

\paragraph{Norm-Preserving Companding for Quaternions.}
For rotation deltas, the vector part $\mathbf{v} = (x, y, z)$ must satisfy $\|\mathbf{v}\| \le 1$ to allow exact scalar reconstruction $w = \sqrt{1 - \|\mathbf{v}\|^2}$. We enforce this boundary in compressed space using a normalized compander:
\begin{equation}
    f_{c,\text{bound}}(\mathbf{v}) = \frac{\mathbf{v}}{\|\mathbf{v}\|} \cdot \frac{\ln\left(1 + \frac{\|\mathbf{v}\|}{\rho}\right)}{\ln\left(1 + \frac{1}{\rho}\right)},
    \label{eq:bounded_compand}
\end{equation}
which strictly bounds companded magnitudes within $[0, 1]$, preventing non-unit quaternion errors during rendering.

\subsection{Trajectory Quantization-Aware Training}
\label{sec:ecvq}

Companded trajectory vectors $\mathbf{v}' = f_c(\mathbf{v})$ are quantized using an Entropy-Constrained Vector Quantizer (ECVQ)~\cite{chou1989entropy}. Each attribute maintains a codebook $\mathcal{C} = \{\mathbf{e}_j\}_{j=1}^{M}$ and a categorical probability distribution $p(j)$ parameterized via soft-max logits.

During the forward pass, vectors are mapped to codebook entries $j^*$ via joint rate-distortion distance minimization:
\begin{equation}
    j^* = \arg\min_{j \in \{1, \ldots, M\}} \left\| \mathbf{v}' - \mathbf{e}_j \right\|_2^2 + \lambda^{-1} \log_2 \frac{1}{p(j)},
    \label{eq:ecvq}
\end{equation}
where $\lambda$ governs the rate-distortion trade-off. Codebook indices are losslessly encoded via arithmetic coding according to $p(j)$.

\paragraph{Quantization-Aware Rasterization.}
To eliminate train-test distribution shifts, quantized trajectory parameters are routed directly into the differentiable rasterizer during training via Straight-Through Estimation (STE). Specifically, position parameters used during rasterization are substituted with quantized spatial inputs $\hat{\boldsymbol{\mu}}_{\text{quant}}$:
\begin{equation}
    \hat{\boldsymbol{\mu}}_{\text{render}} = \text{sg}\left(\hat{\boldsymbol{\mu}}_{\text{quant}} - \boldsymbol{\mu}\right) + \boldsymbol{\mu},
    \label{eq:ste}
\end{equation}
where $\text{sg}(\cdot)$ is the stop-gradient operator. The forward pass computes image losses on quantized renders, while backward gradients update continuous trajectory parameters $\boldsymbol{\mu}$, ensuring stable convergence.

\section{Experiments}
\label{sec:experiments}

We evaluate TAC-4DGS across multiple dynamic-scene benchmarks and rate-distortion operating points, and analyze the contribution of each proposed component through ablations.

\subsection{Experimental Setup}
\label{sec:setup}

\paragraph{Datasets.}
We evaluate our proposed framework on two commonly used dynamic 3D scene benchmarks: Neural 3D Video (N3V) Dataset~\cite{li2022neural3dvideosynthesis}, and Technicolor Multi-View Dataset~\cite{8014955}. \textit{N3V} is a real-world multi-view dynamic benchmark comprising six synchronized sequences. Following standard protocol, each sequence contains 300 frames evaluated with keyframe interval $N = 36$. \textit{Technicolor Multi-View Dataset} is a  multi-camera dynamic benchmark featuring complex human and non-human motion and lighting. Following the baseline RD4DGS evaluation protocol, we train and evaluate on 50 continuous frames per sequence using $N = 22$ as specified in the config files.

\vspace{-0.4cm}
\paragraph{Baselines and Operating Points.}
We compare against state-of-the-art dynamic representation frameworks, including NeRF-based methods (NeRFPlayer~\cite{nerfplayer}, HyperReel~\cite{attal2023hyperreel}, K-Planes~\cite{kplanes_2023}, MixVoxels~\cite{10377294}) and 3D/4D Gaussian Splatting models (4DGS~\cite{Wu_2024_CVPR}, 4DGaussians~\cite{yang2023gs4d}, 3DGStream~\cite{sun20243dgstream}, Ex4DGS~\cite{lee2024ex4dgs}).
Further explanations and comparison models can be found in the Supplemental with a discussion on how comparable these methods are.

Our primary rate-distortion baseline is RD4DGS~\cite{lee2025rd4dgs}. To evaluate across bit-budget regimes, we evaluate across four standard rate-distortion operating points (Levels 1, 2, 4, 6), ranging from aggressive low-rate compression (Level 1) to high-fidelity regimes (Level 6). All TAC-4DGS models are fine-tuned from identical pretrained base 4DGS checkpoints to isolate the quantitative impact of our unified trajectory coding pipeline.

\vspace{-0.4cm}
\paragraph{Evaluation Metrics.}
Novel view synthesis quality is evaluated using Peak Signal-to-Noise Ratio (PSNR), Structural Similarity Index Measure (SSIM), and Learned Perceptual Image Patch Similarity (LPIPS). Bitstream size is reported as total compressed disk storage in Megabytes (MB). Relative compression savings are computed as $\Delta S = (1 - S_{\text{ours}} / S_{\text{base}}) \times 100\%$, and quality shifts as $\Delta\text{PSNR} = \text{PSNR}_{\text{ours}} - \text{PSNR}_{\text{base}}$. The reported size is using MB with $\text{MB = bytes} / 1024^2$.

\vspace{-0.4cm}
\paragraph{Implementation Details.}
TAC-4DGS is implemented within PyTorch on top of the RD4DGS codebase. Quantization codebook sizes are configured to $M = 8192$ for scale, rotation deltas, and DC color; $M = 4096$ for higher-order spherical harmonics; and $M = 1024$ for position wavelet approximation coefficients. Codebook vectors use dimension $d = 3$.

Training follows a two-stage schedule: $30{,}000$ iterations of unconstrained 4DGS learning followed by $10{,}000$ rate-distortion optimization (RDO) fine-tuning iterations. Scale factors $\mu$ are computed as the empirical median vector norm after the initial stage and fixed during RDO. All models were trained on a single NVIDIA RTX 4090 GPU.

\subsection{Compression Performance}
\label{sec:main_results}

\begin{figure*}
    \centering
    \includegraphics[width=\textwidth, height=0.2\textheight]{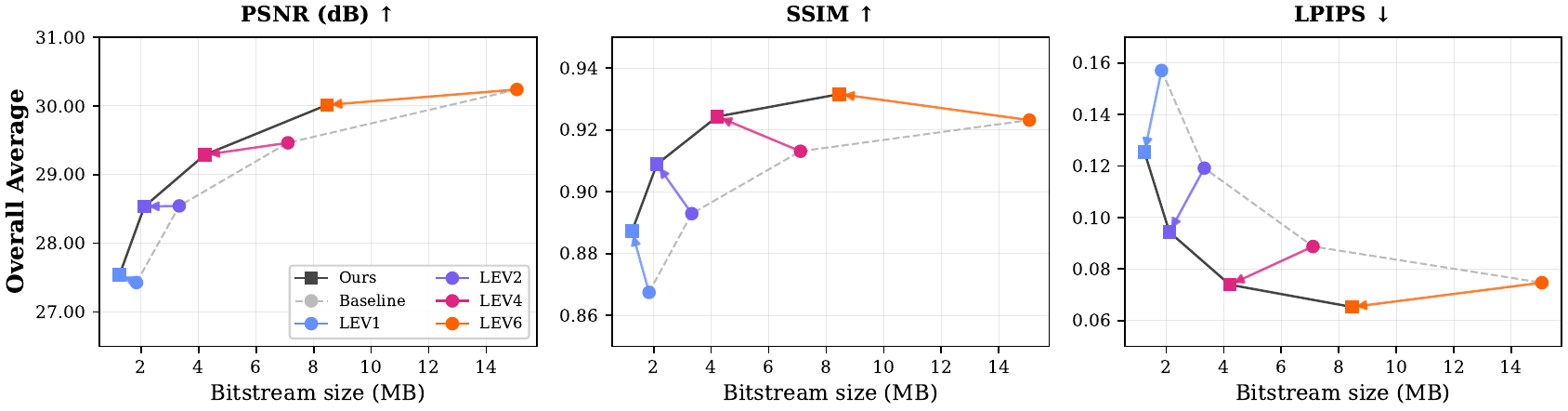}
    \caption{
      \textbf{Averaged Rate-Distortion Curves across N3V~\cite{li2022neural3dvideosynthesis} and Technicolor~\cite{8014955}}.
      TAC-4DGS consistently shifts the RD curves toward lower bitrates across all operating points. Despite a small PSNR decrease at most rates, it achieves consistently better SSIM and LPIPS, with substantial gains at several operating points, demonstrating a favorable trade-off between bitrate and perceptual reconstruction quality.
    }
    \label{fig:rd_n3v}
\end{figure*}

\begin{figure*}[t]
    \centering
    \setlength{\tabcolsep}{1pt}
    \renewcommand{\arraystretch}{0.4}

    \begin{tabular}{ccccc}
        \small\textbf{GT} & \hspace{10pt}\small\textbf{RD4DGS Lev6} & \small\textbf{Ours Lev6} & \hspace{10pt}\small\textbf{RD4DGS Lev1} & \small\textbf{Ours Lev1} \\ \addlinespace[2pt]

        \includegraphics[width=0.18\textwidth]{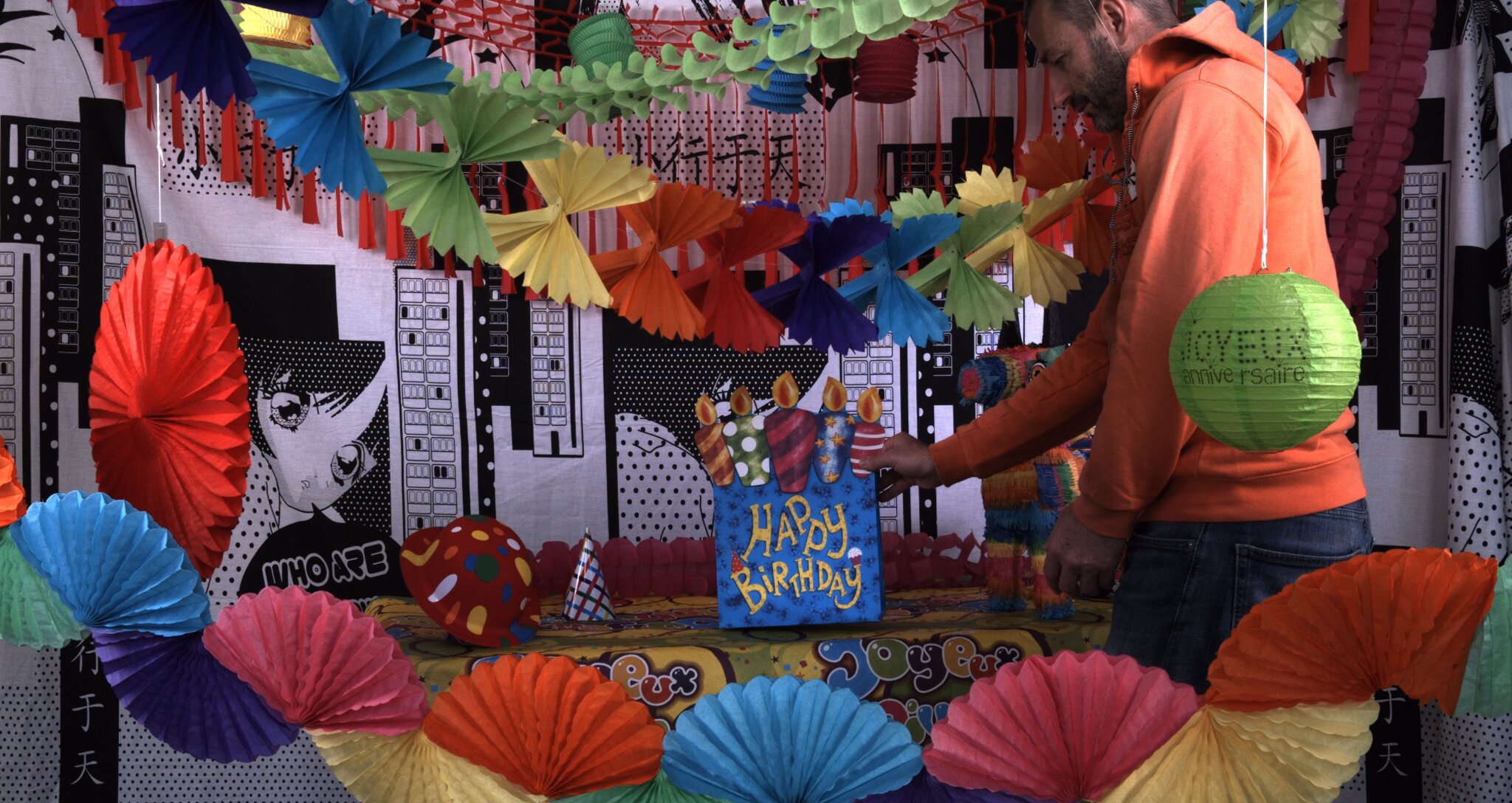} \hspace{10pt}&\hspace{10pt}
        \includegraphics[width=0.18\textwidth]{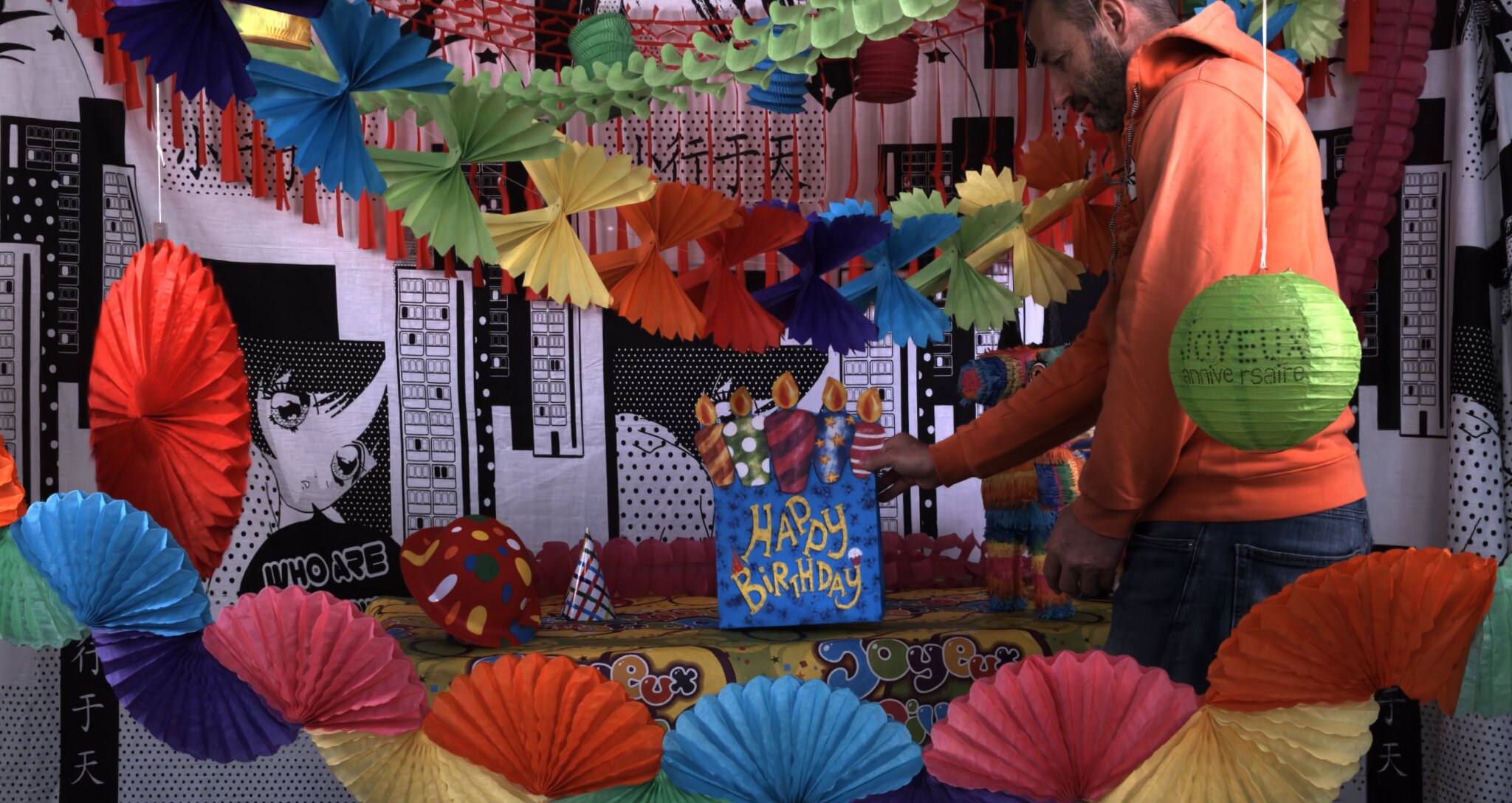} &
        \includegraphics[width=0.18\textwidth]{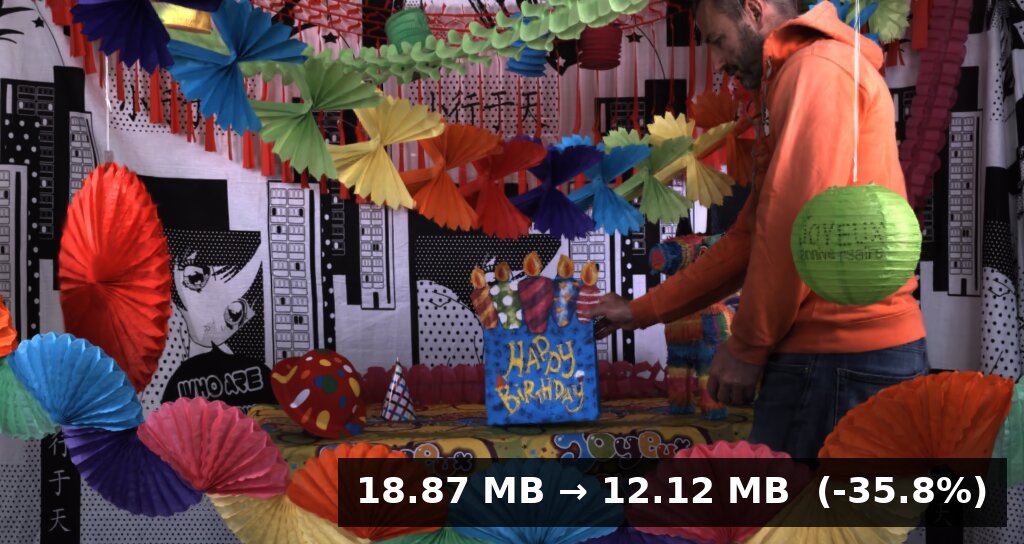} \hspace{10pt}&\hspace{10pt}
        \includegraphics[width=0.18\textwidth]{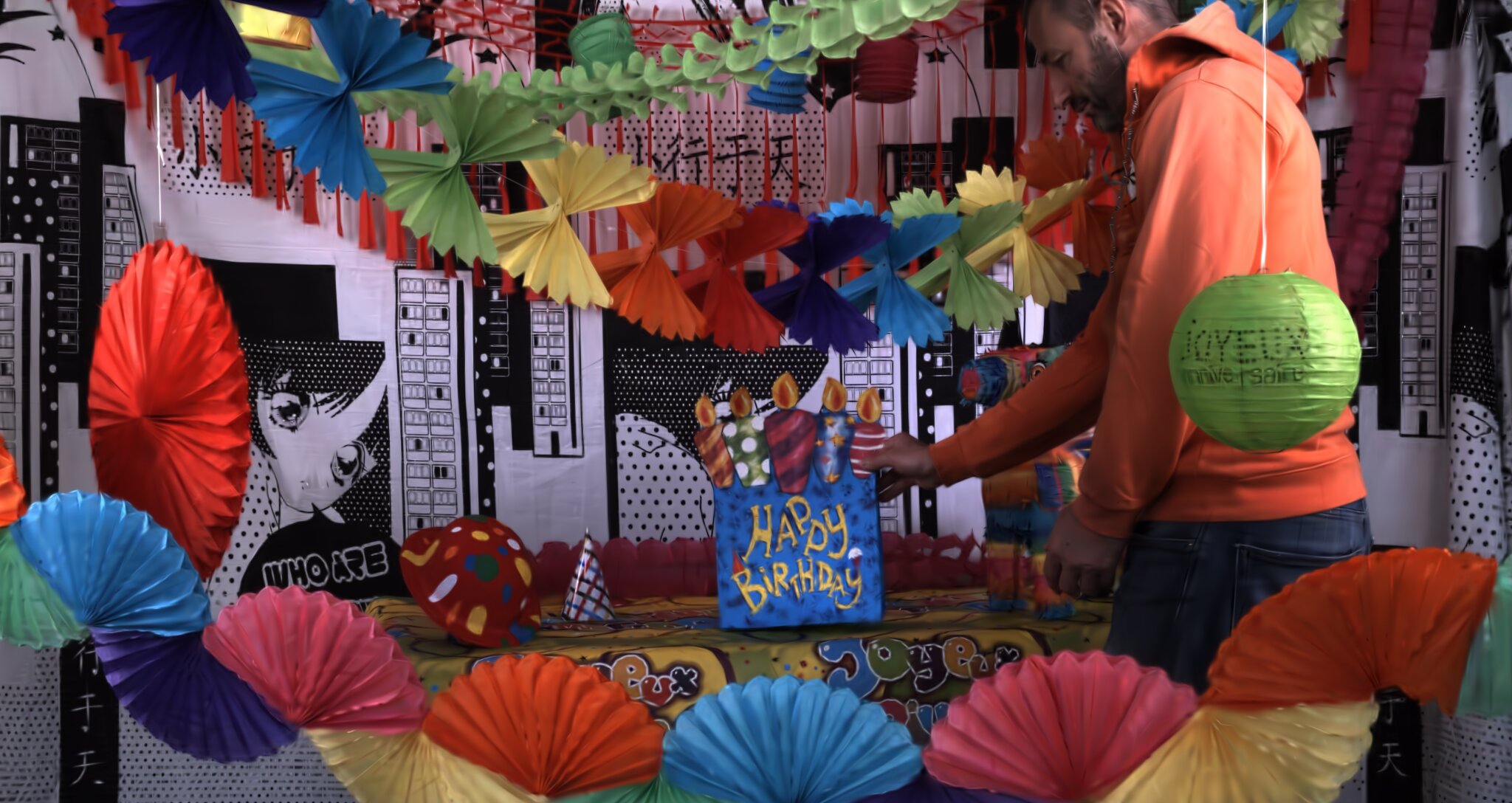} &
        \includegraphics[width=0.18\textwidth]{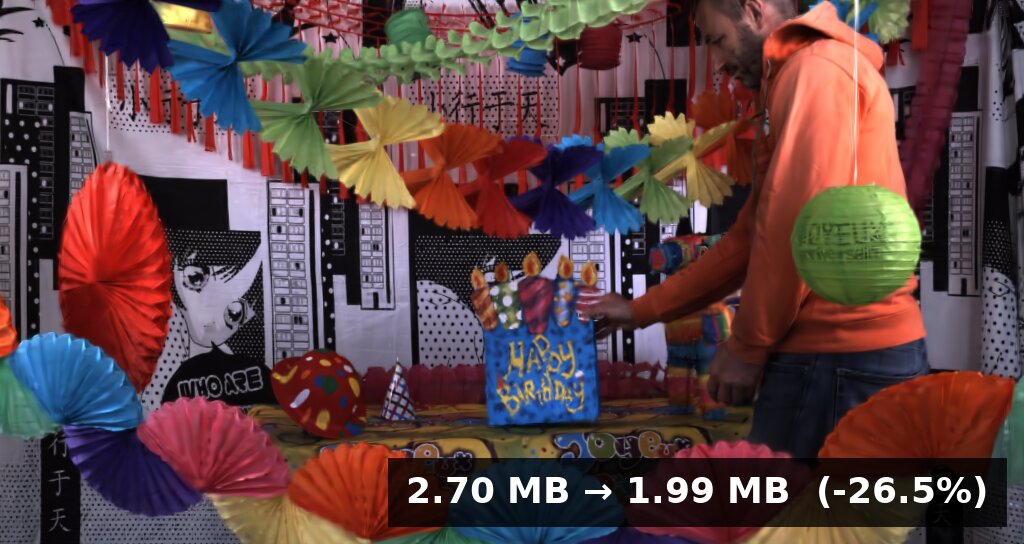} \\

        \includegraphics[width=0.18\textwidth]{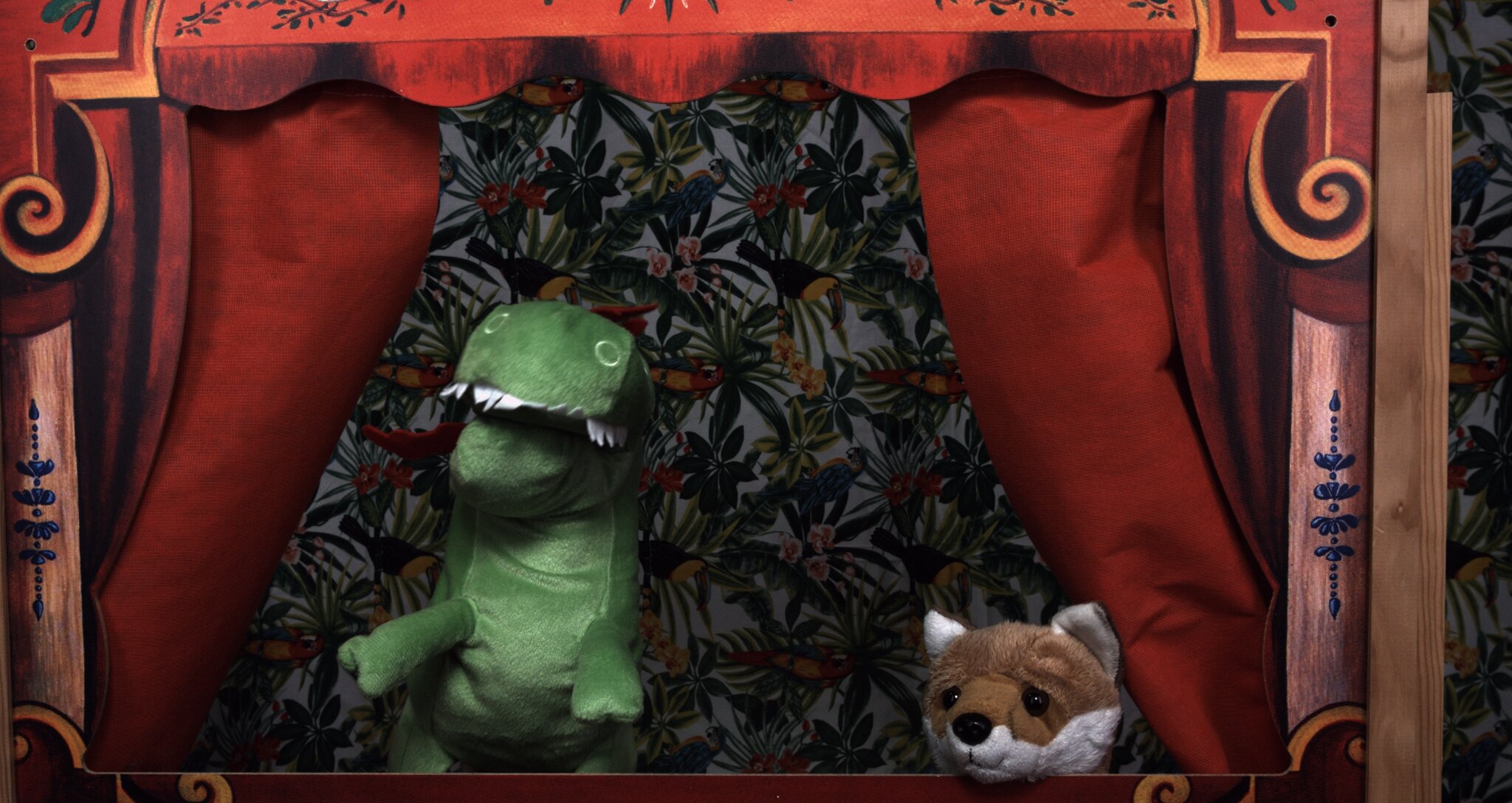} \hspace{10pt}&\hspace{10pt}
        \includegraphics[width=0.18\textwidth]{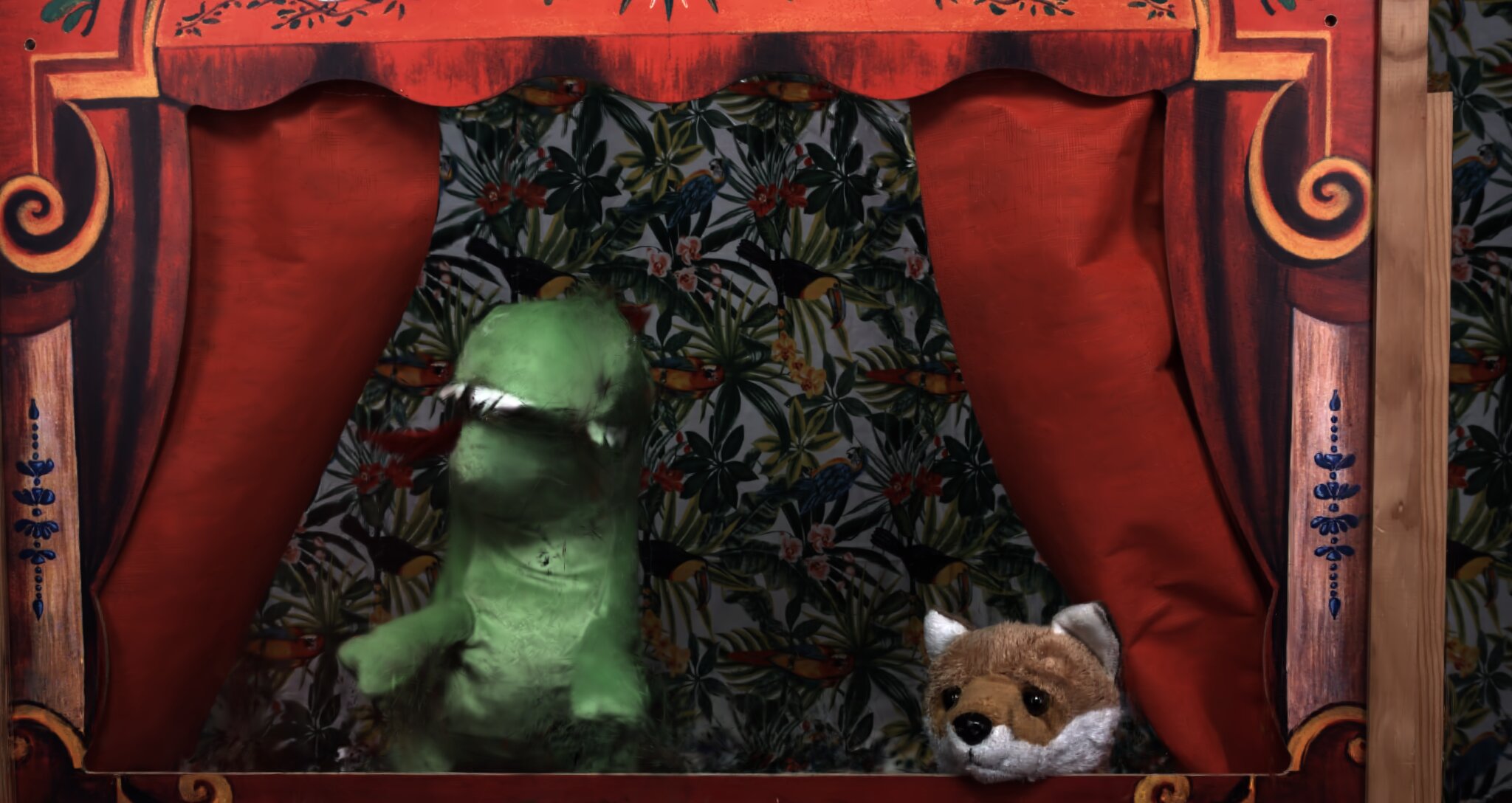} &
        \includegraphics[width=0.18\textwidth]{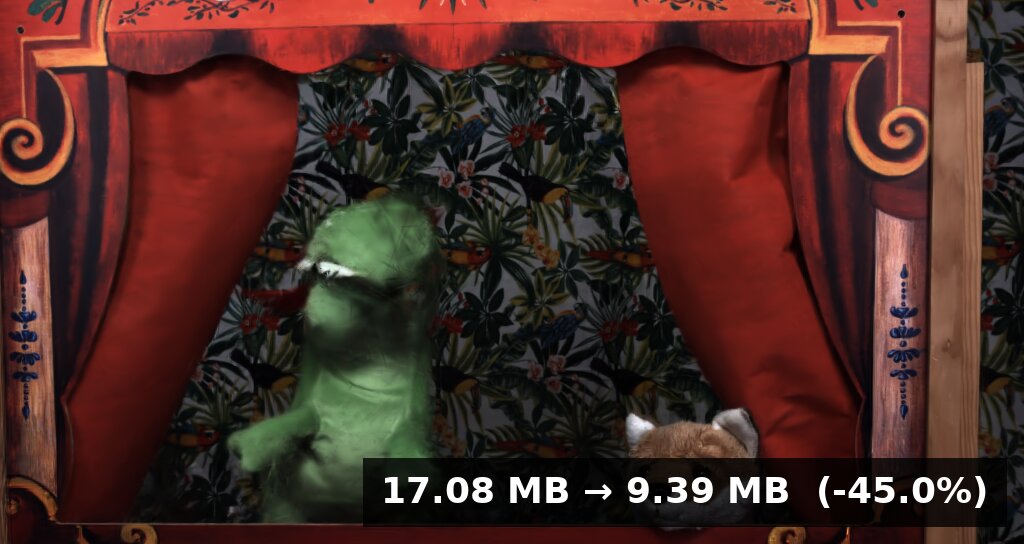} \hspace{10pt}&\hspace{10pt}
        \includegraphics[width=0.18\textwidth]{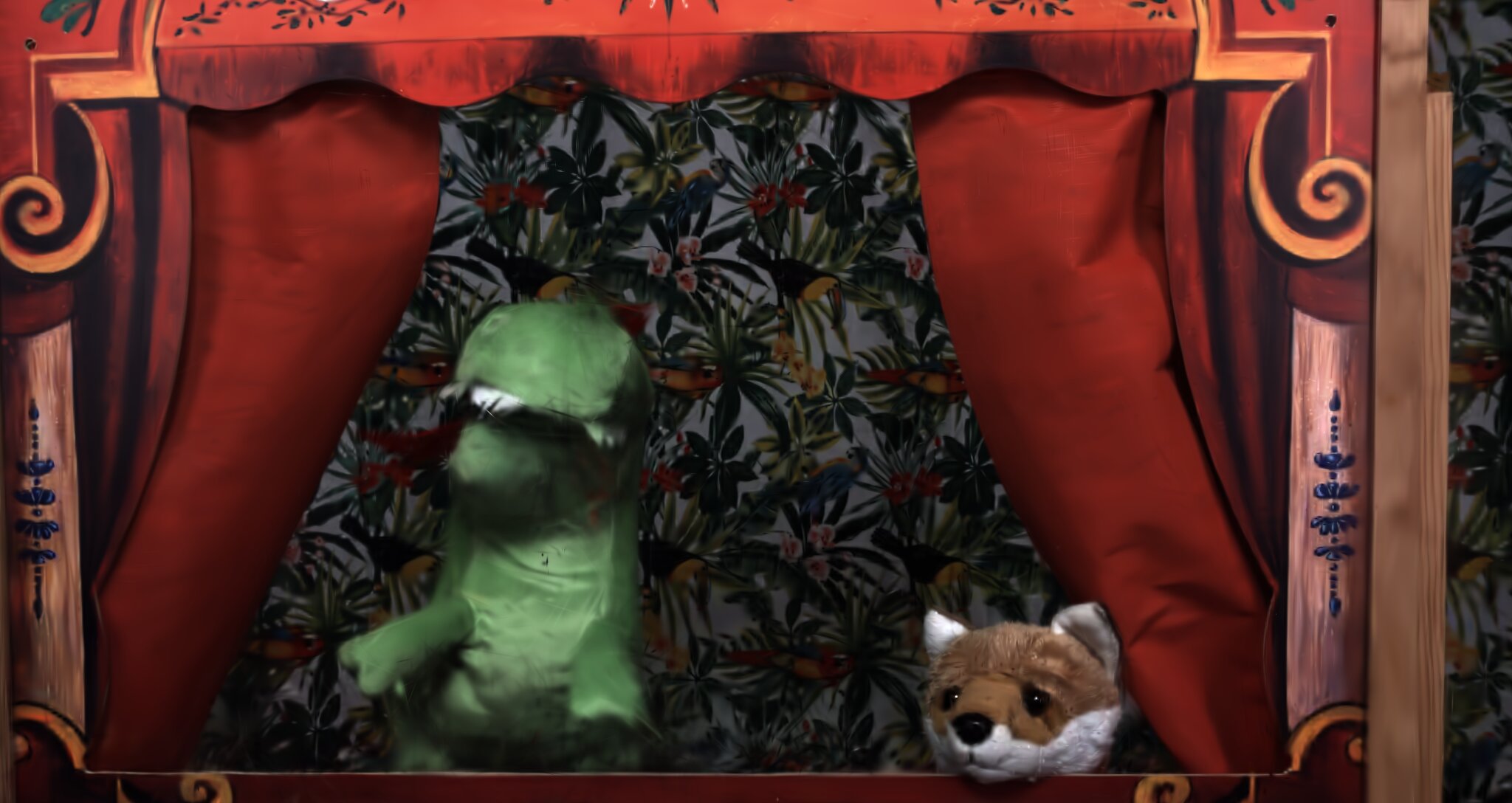} &
        \includegraphics[width=0.18\textwidth]{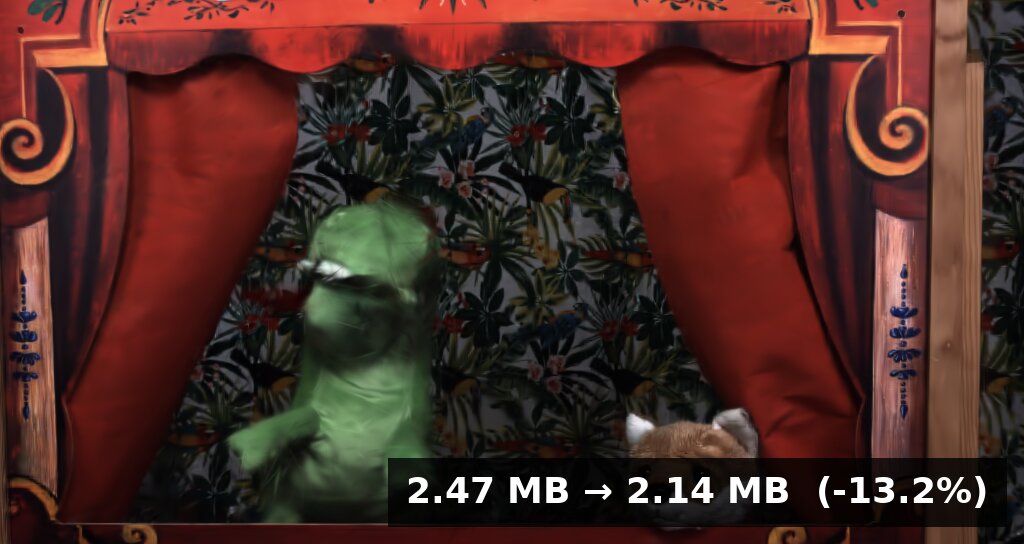} \\

        \includegraphics[width=0.18\textwidth]{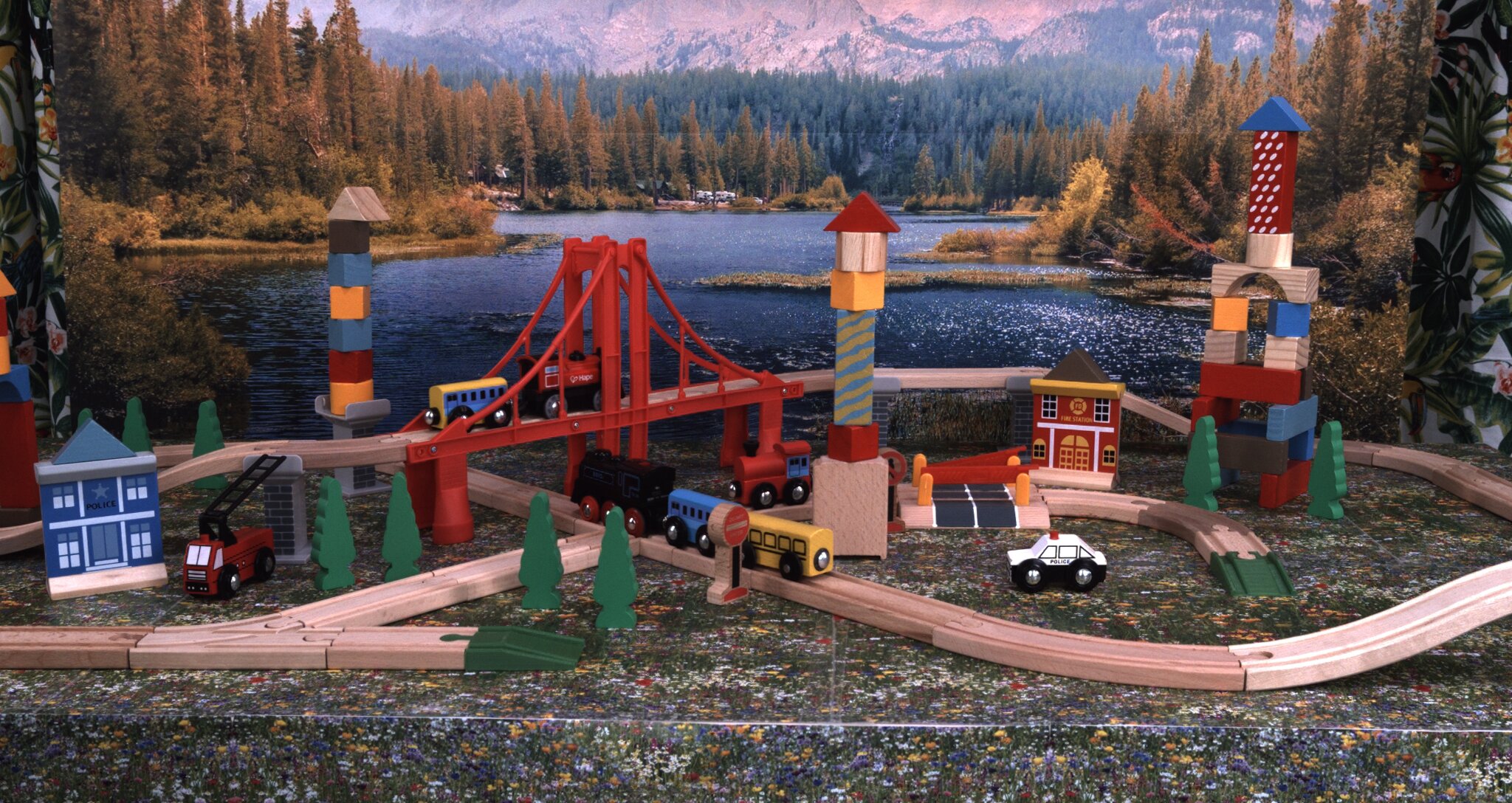} \hspace{10pt}&\hspace{10pt}
        \includegraphics[width=0.18\textwidth]{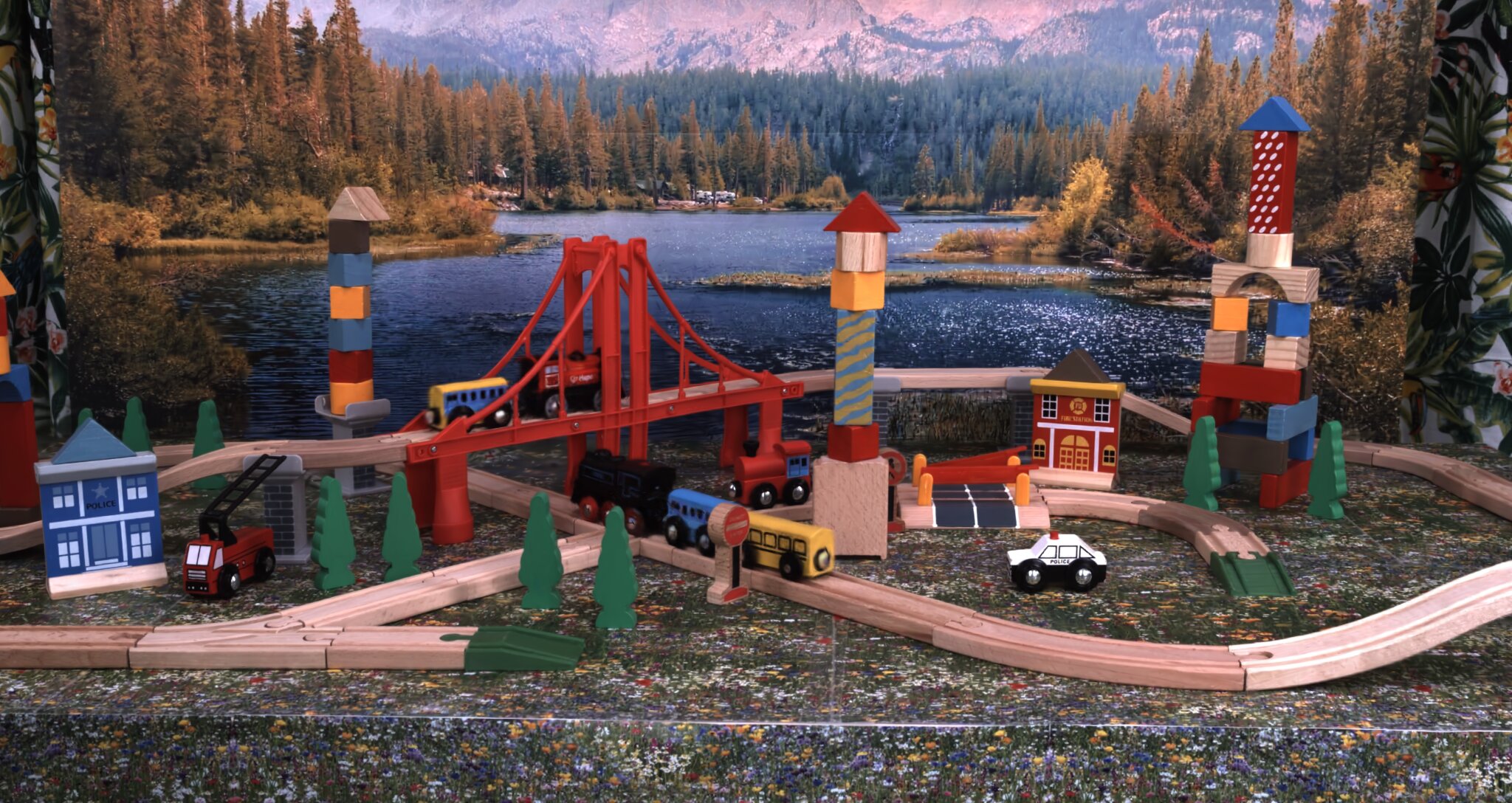} &
        \includegraphics[width=0.18\textwidth]{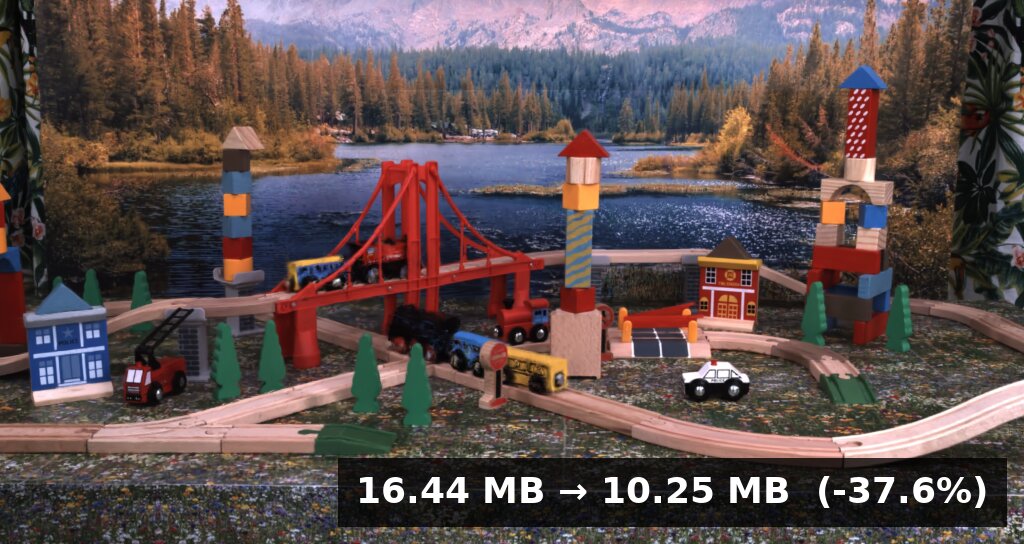} \hspace{10pt}&\hspace{10pt}
        \includegraphics[width=0.18\textwidth]{images/train_rd4dgs_l6.jpg} &
        \includegraphics[width=0.18\textwidth]{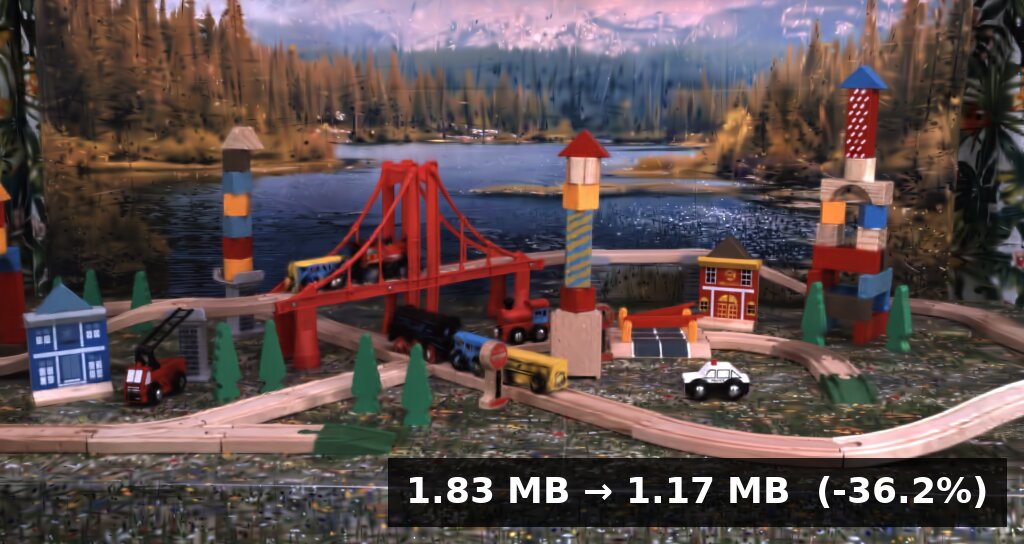} \\
    \end{tabular}

    \caption{
      \textbf{Qualitative results on a subset of scenes of the Technicolor~\cite{8014955} dataset.}
      We compare ground truth against RD4DGS and TAC-4DGS at low- and high-rate operating points (Levels~1 and~6),
      with the corresponding bitrate savings reported for each setting
    }
    \label{fig:qualitative_3x5}
    \vspace{-0.2cm}
\end{figure*}

\begin{figure*}[t]
    \centering
    \setlength{\tabcolsep}{1pt}
    \renewcommand{\arraystretch}{0.4}

    \begin{tabular}{ccccc}
        \small\textbf{GT} & \hspace{10pt}\small\textbf{RD4DGS Lev6} & \small\textbf{Ours Lev6} & \hspace{10pt}\small\textbf{RD4DGS Lev1} & \small\textbf{Ours Lev1} \\ \addlinespace[2pt]

        \includegraphics[width=0.18\textwidth]{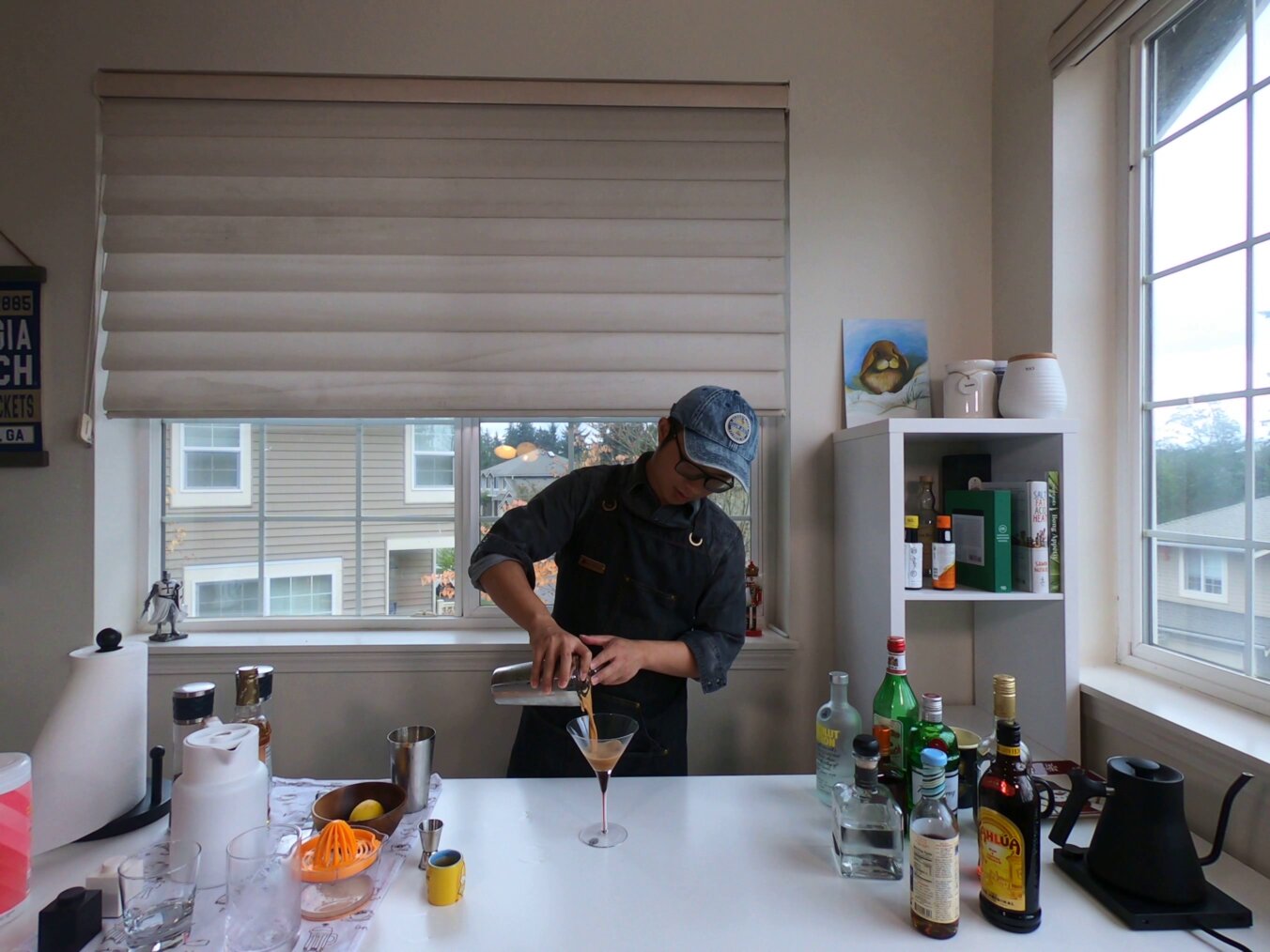} \hspace{10pt}&\hspace{10pt}
        \includegraphics[width=0.18\textwidth]{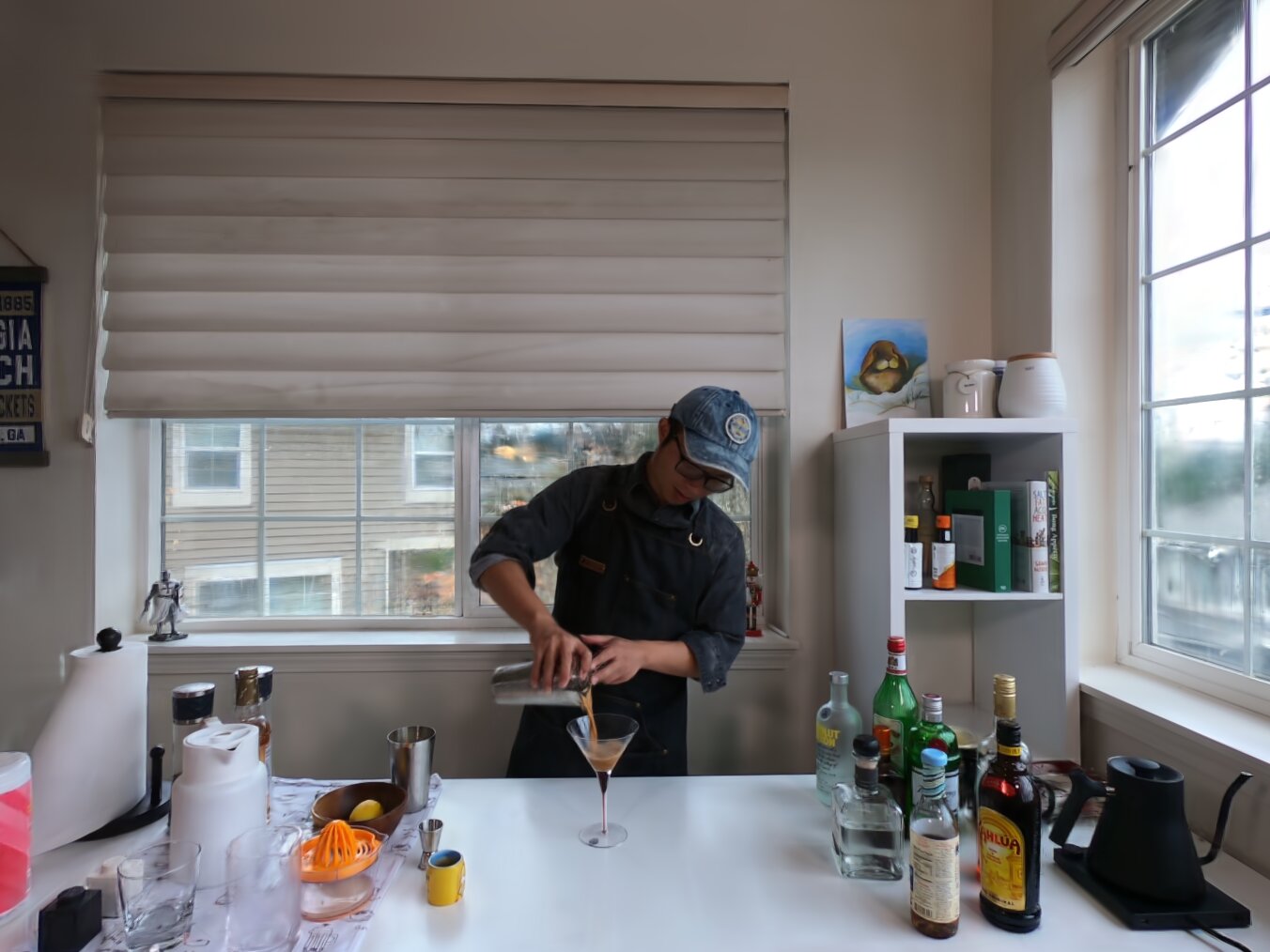} &
        \includegraphics[width=0.18\textwidth]{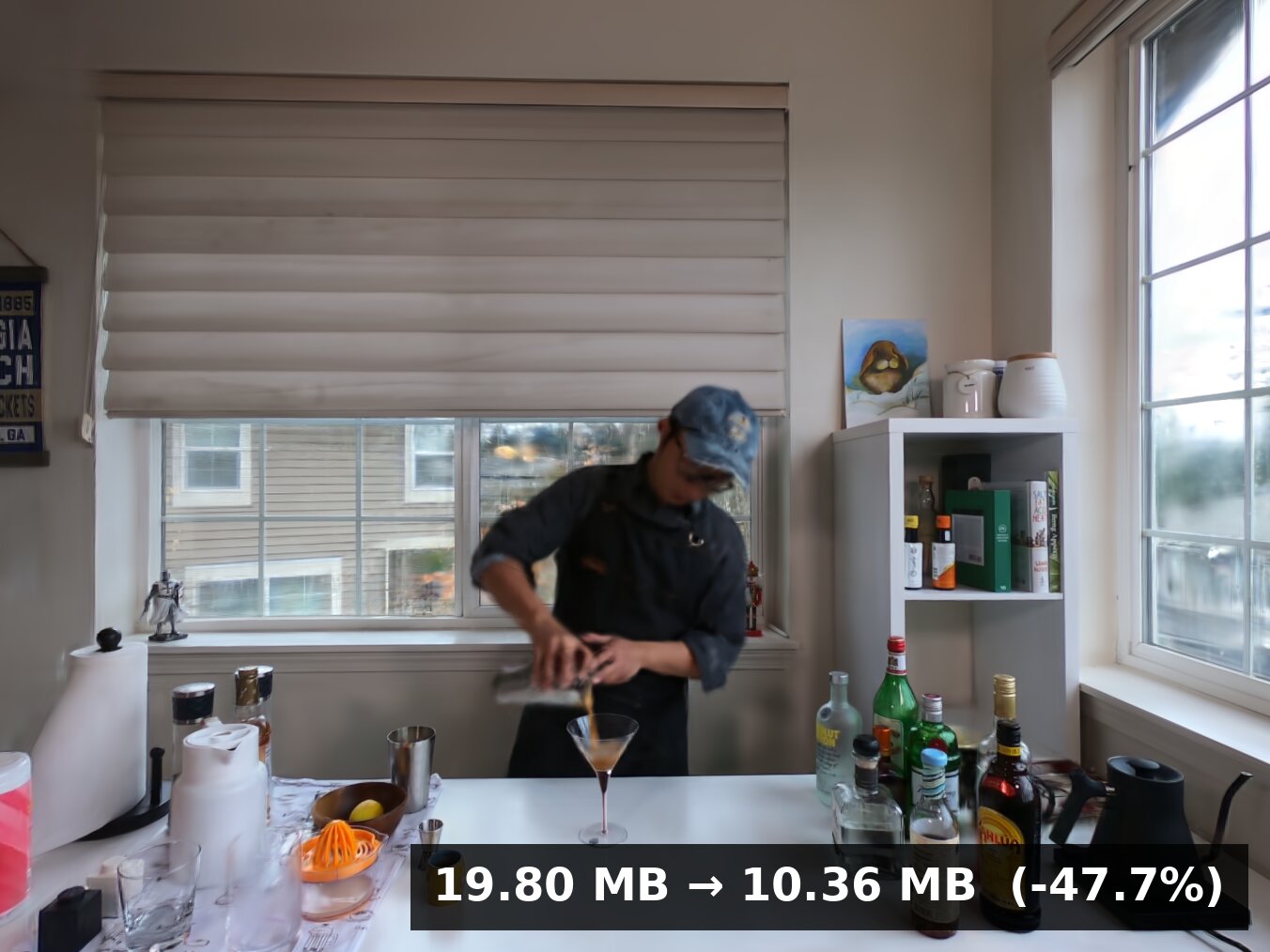} \hspace{10pt}&\hspace{10pt}
        \includegraphics[width=0.18\textwidth]{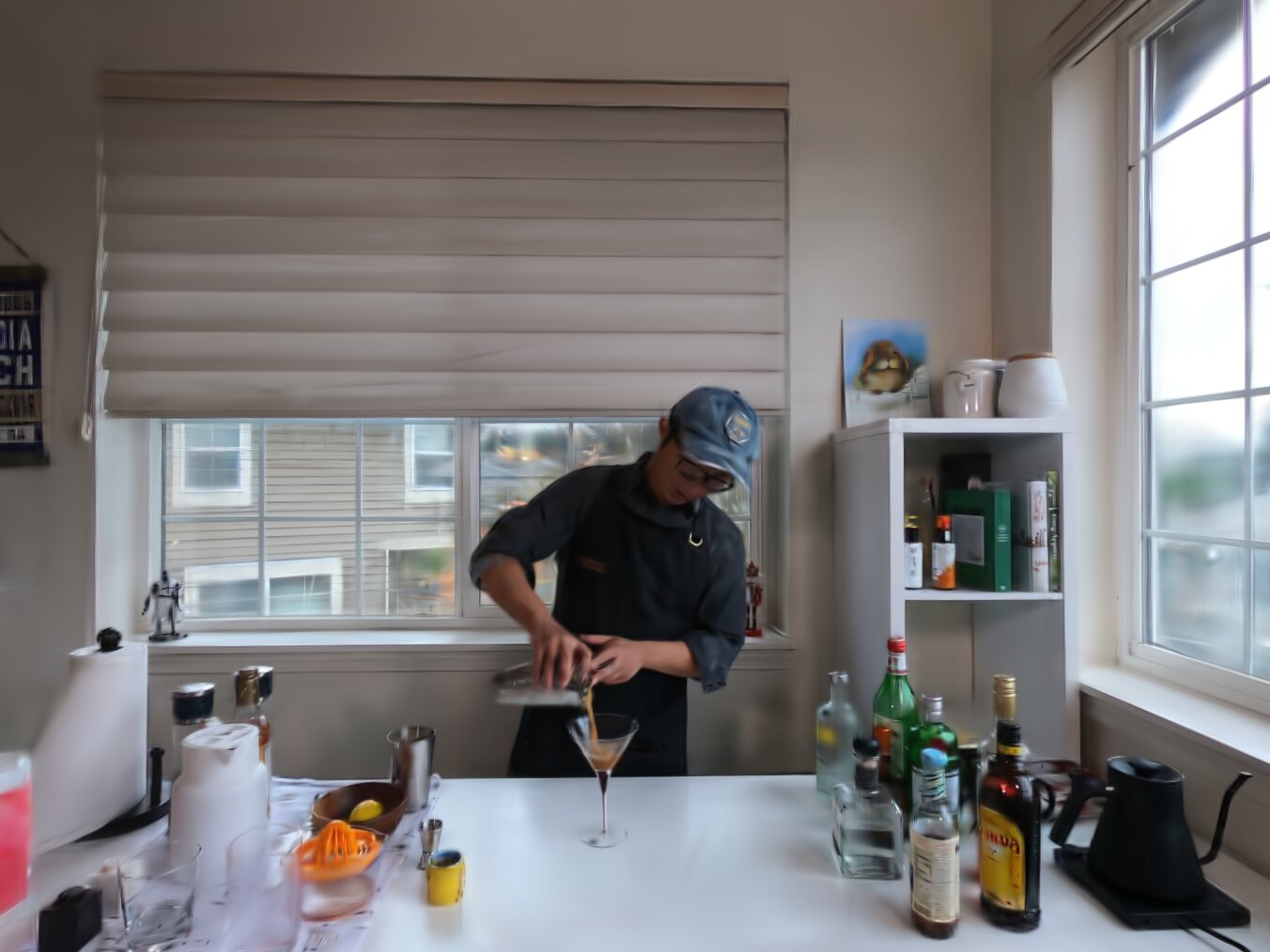} &
        \includegraphics[width=0.18\textwidth]{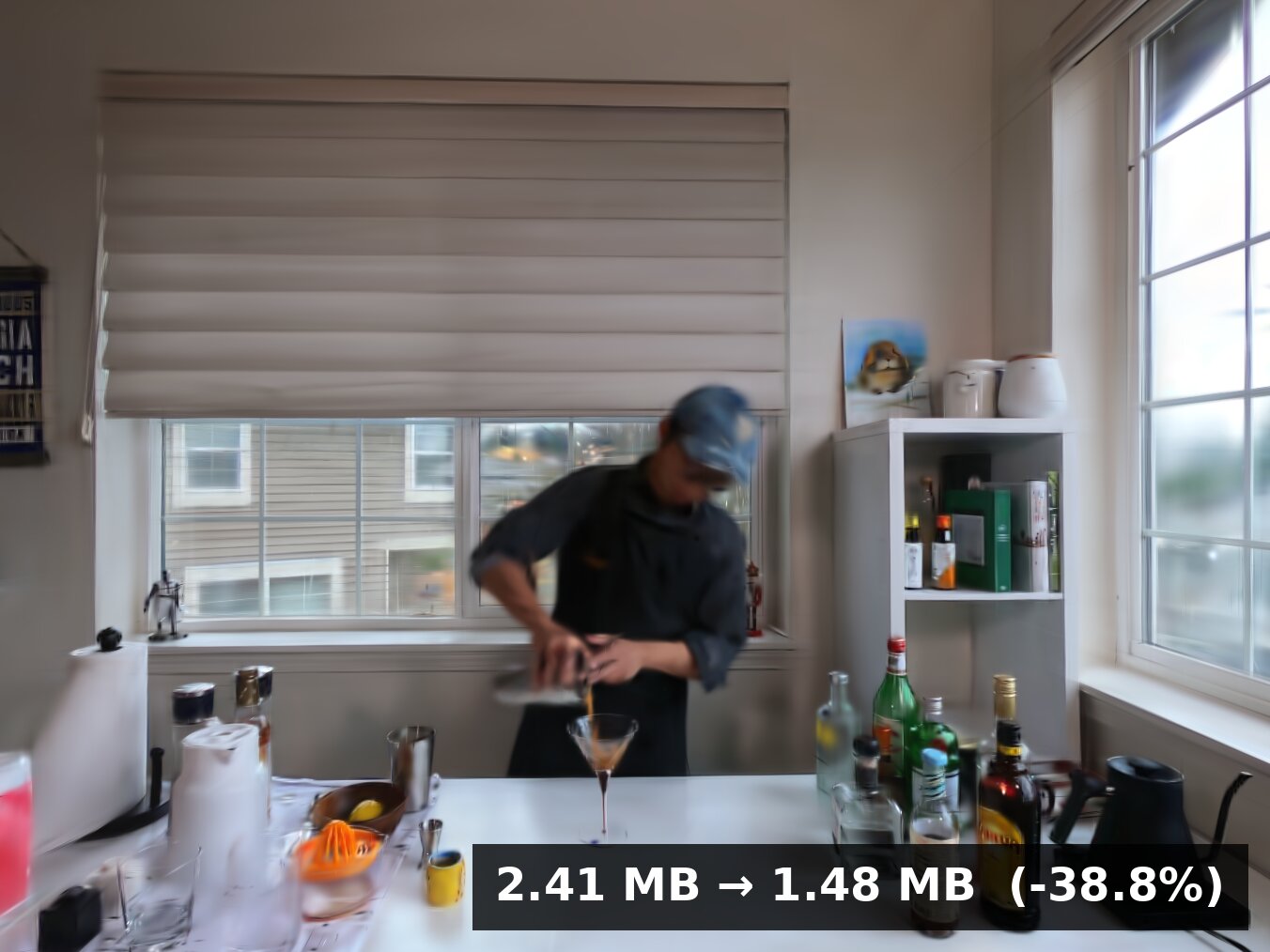} \\

        \includegraphics[width=0.18\textwidth]{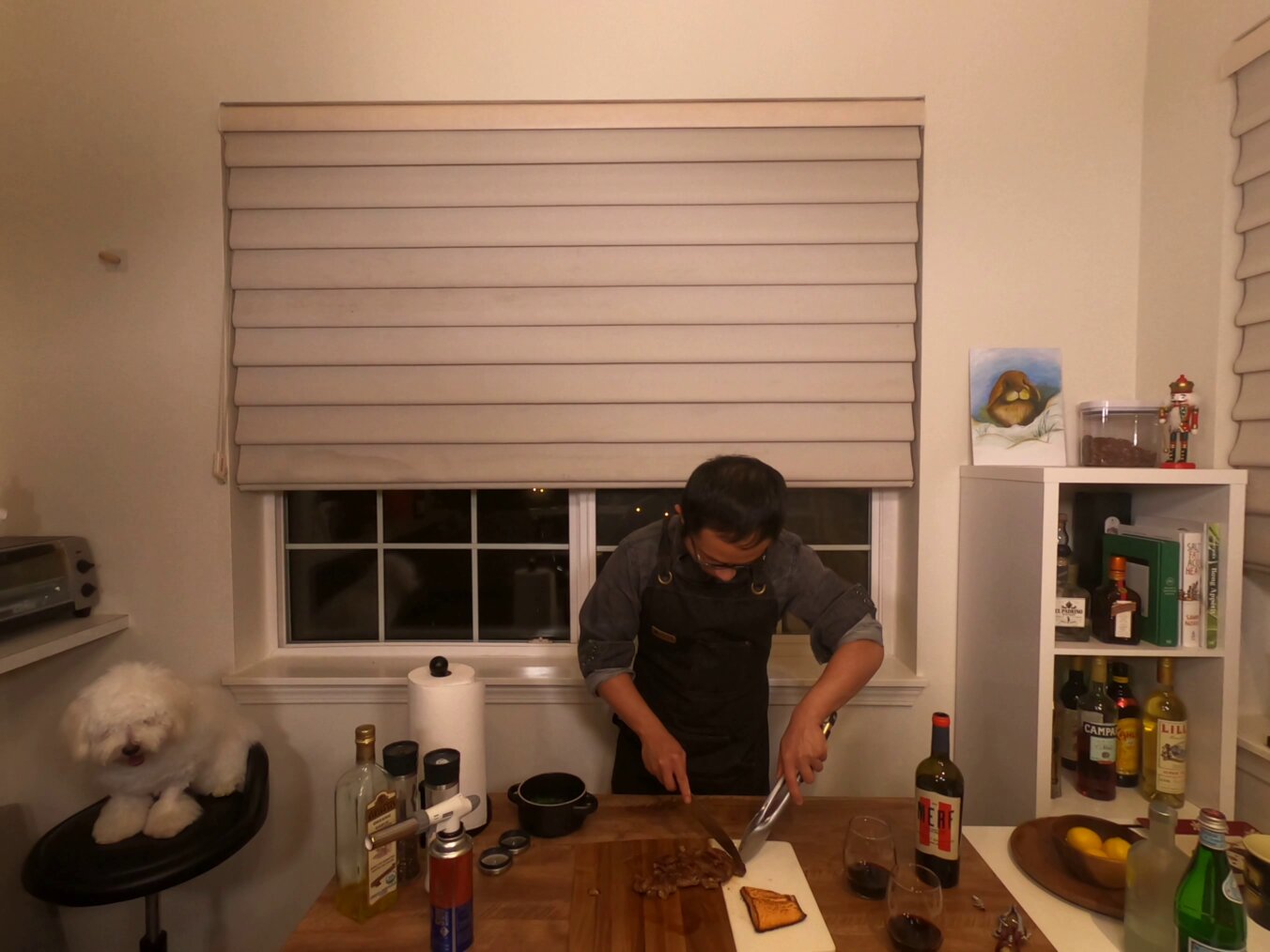} \hspace{10pt}&\hspace{10pt}
        \includegraphics[width=0.18\textwidth]{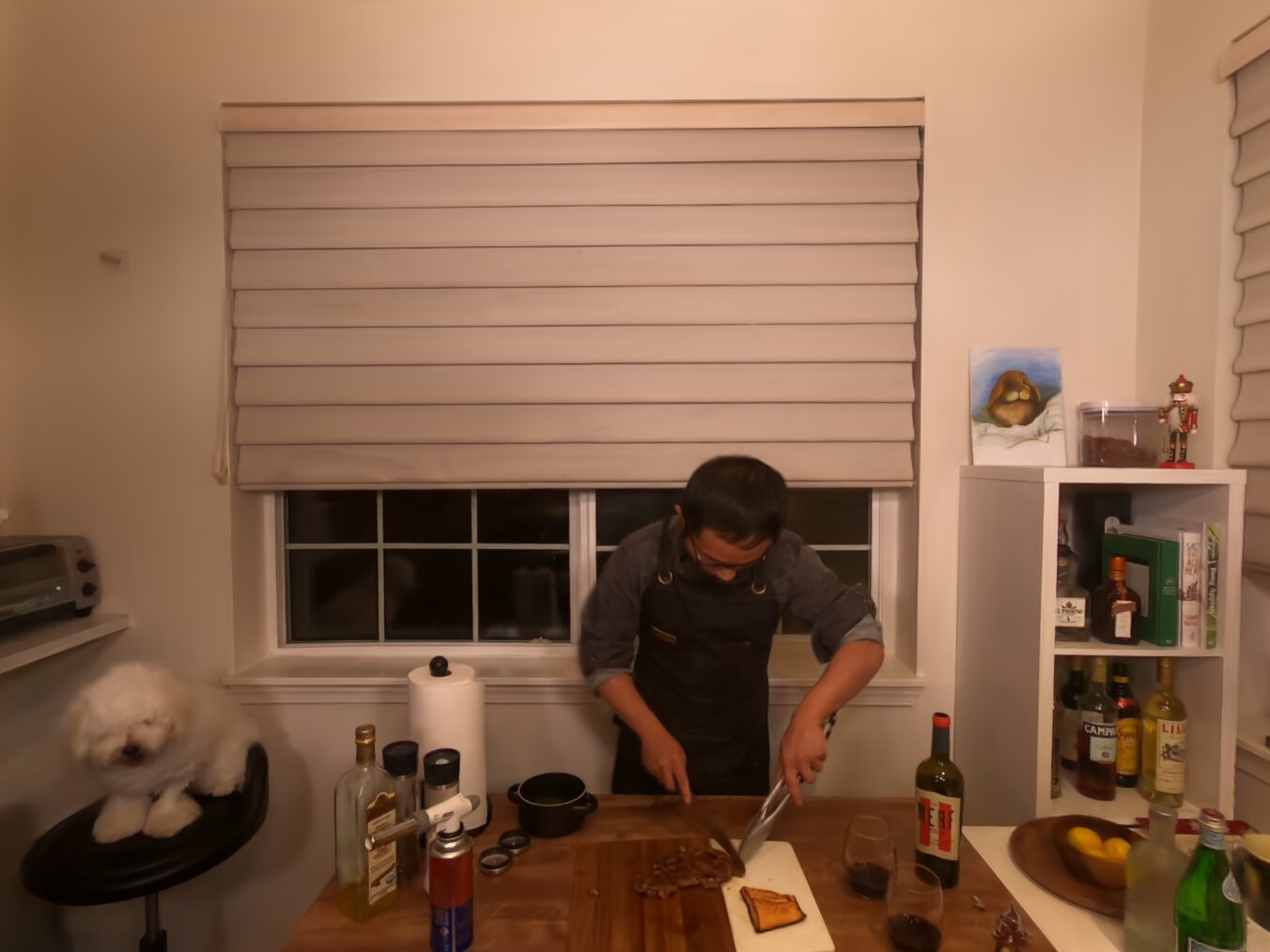} &
        \includegraphics[width=0.18\textwidth]{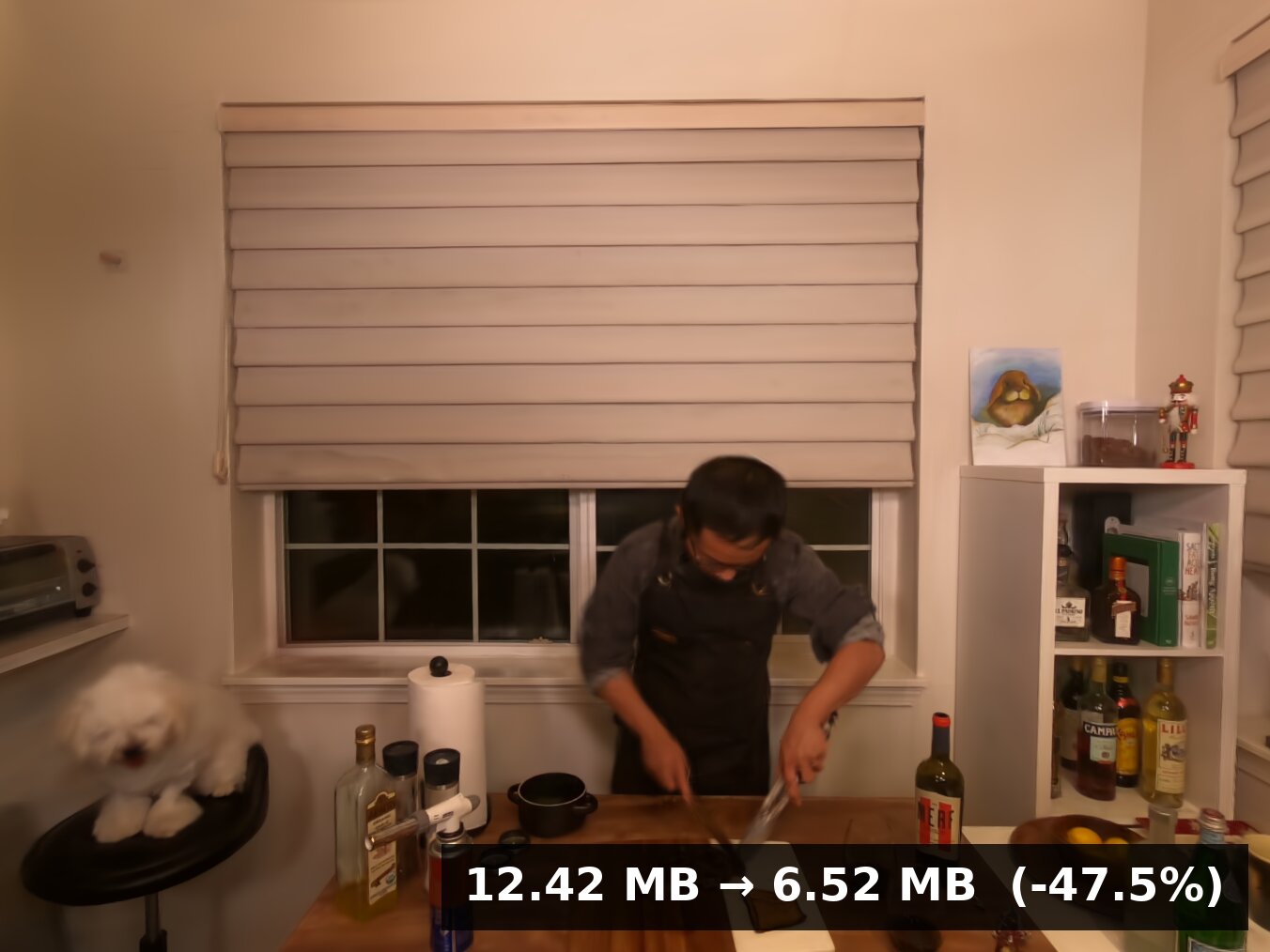} \hspace{10pt}&\hspace{10pt}
        \includegraphics[width=0.18\textwidth]{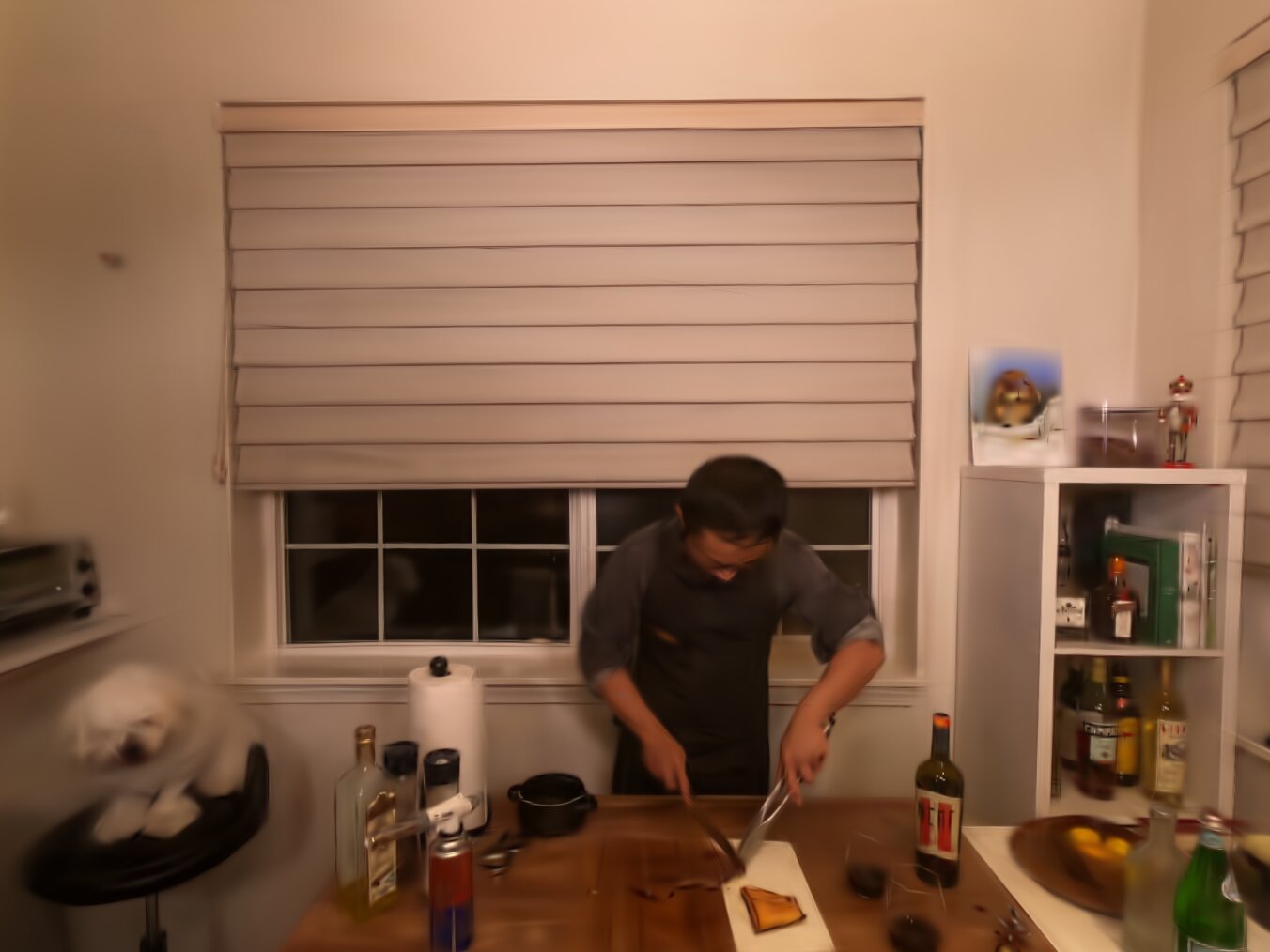} &
        \includegraphics[width=0.18\textwidth]{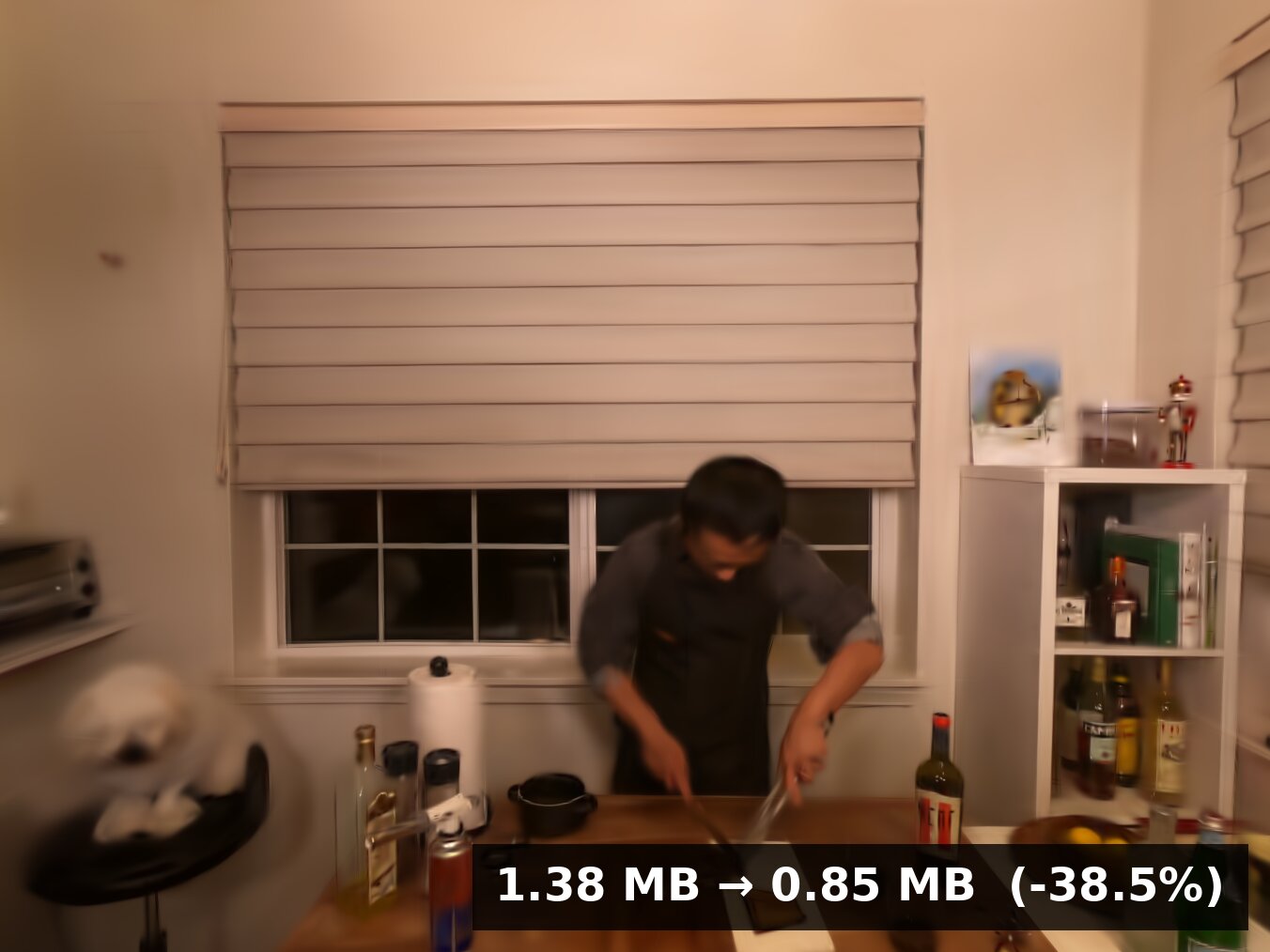} \\

        \includegraphics[width=0.18\textwidth]{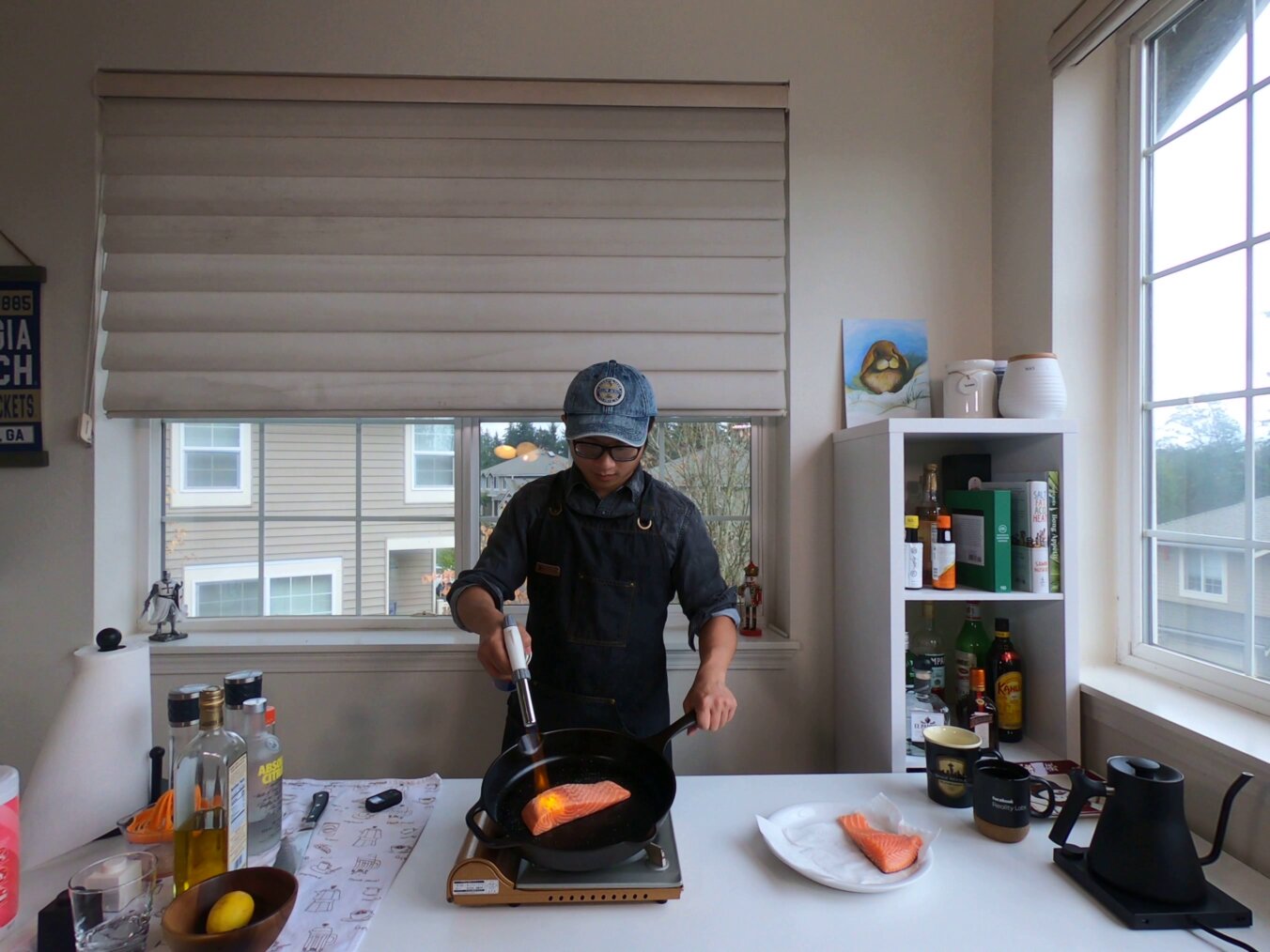} \hspace{10pt}&\hspace{10pt}
        \includegraphics[width=0.18\textwidth]{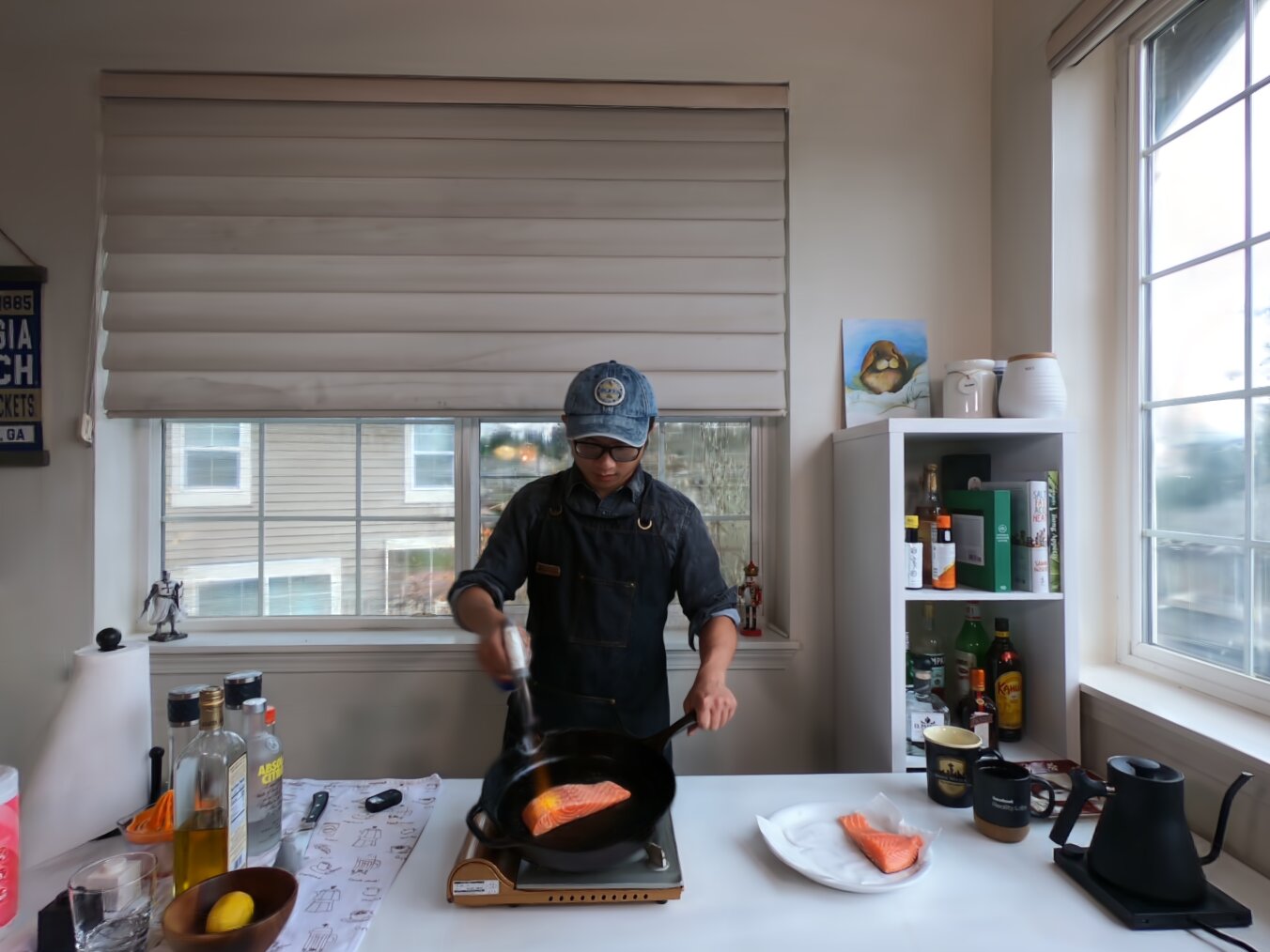} &
        \includegraphics[width=0.18\textwidth]{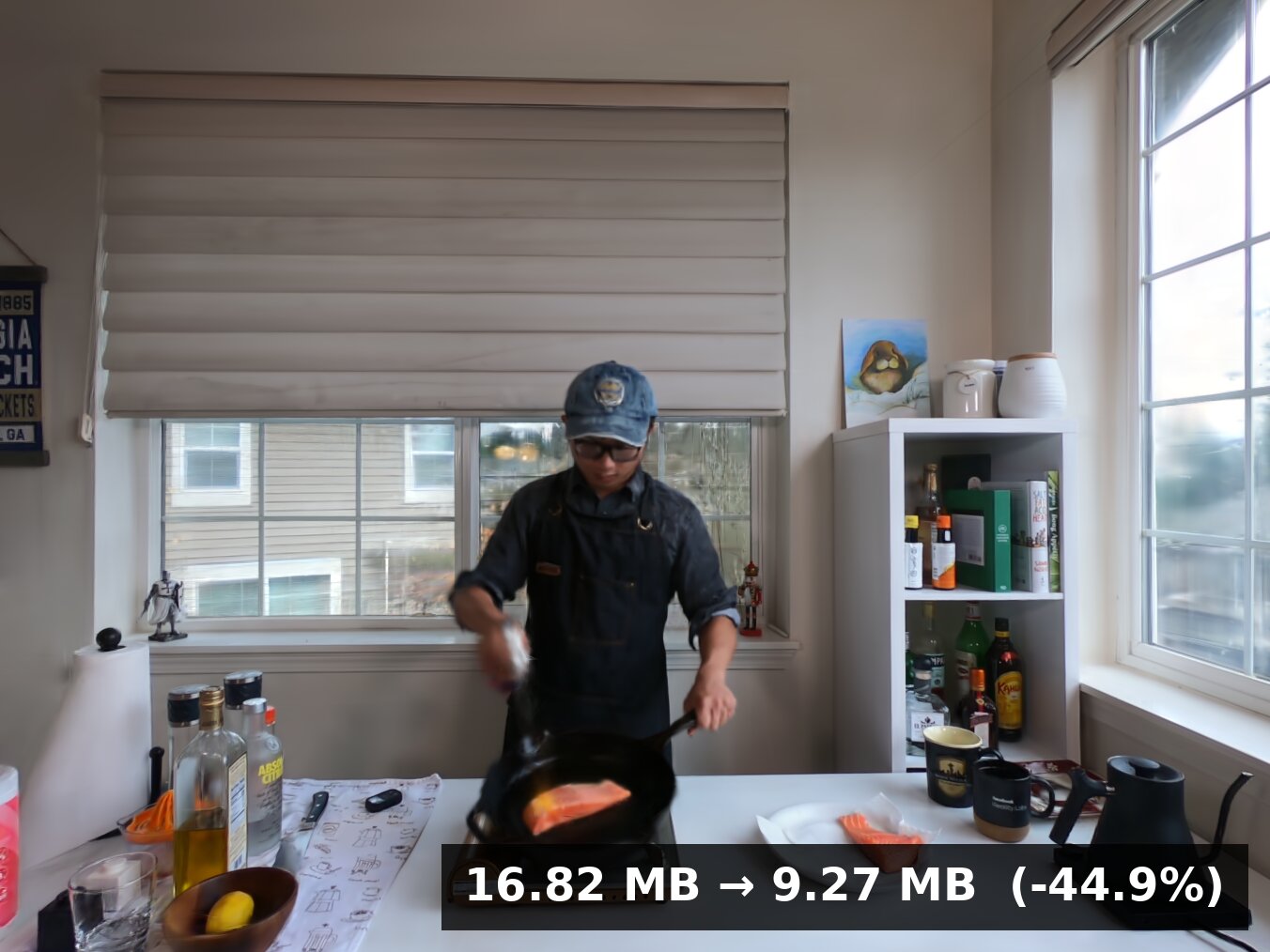} \hspace{10pt}&\hspace{10pt}
        \includegraphics[width=0.18\textwidth]{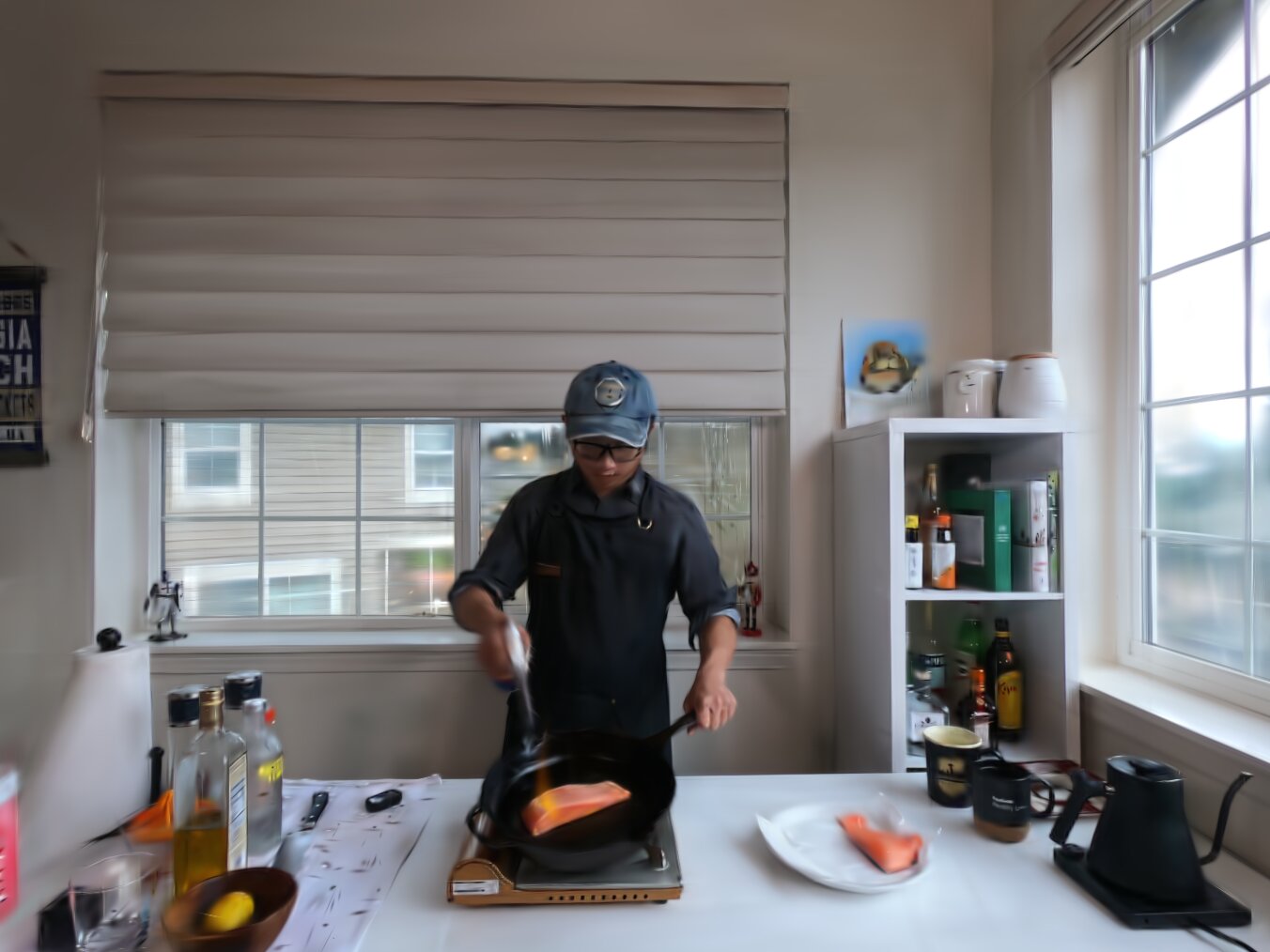} &
        \includegraphics[width=0.18\textwidth]{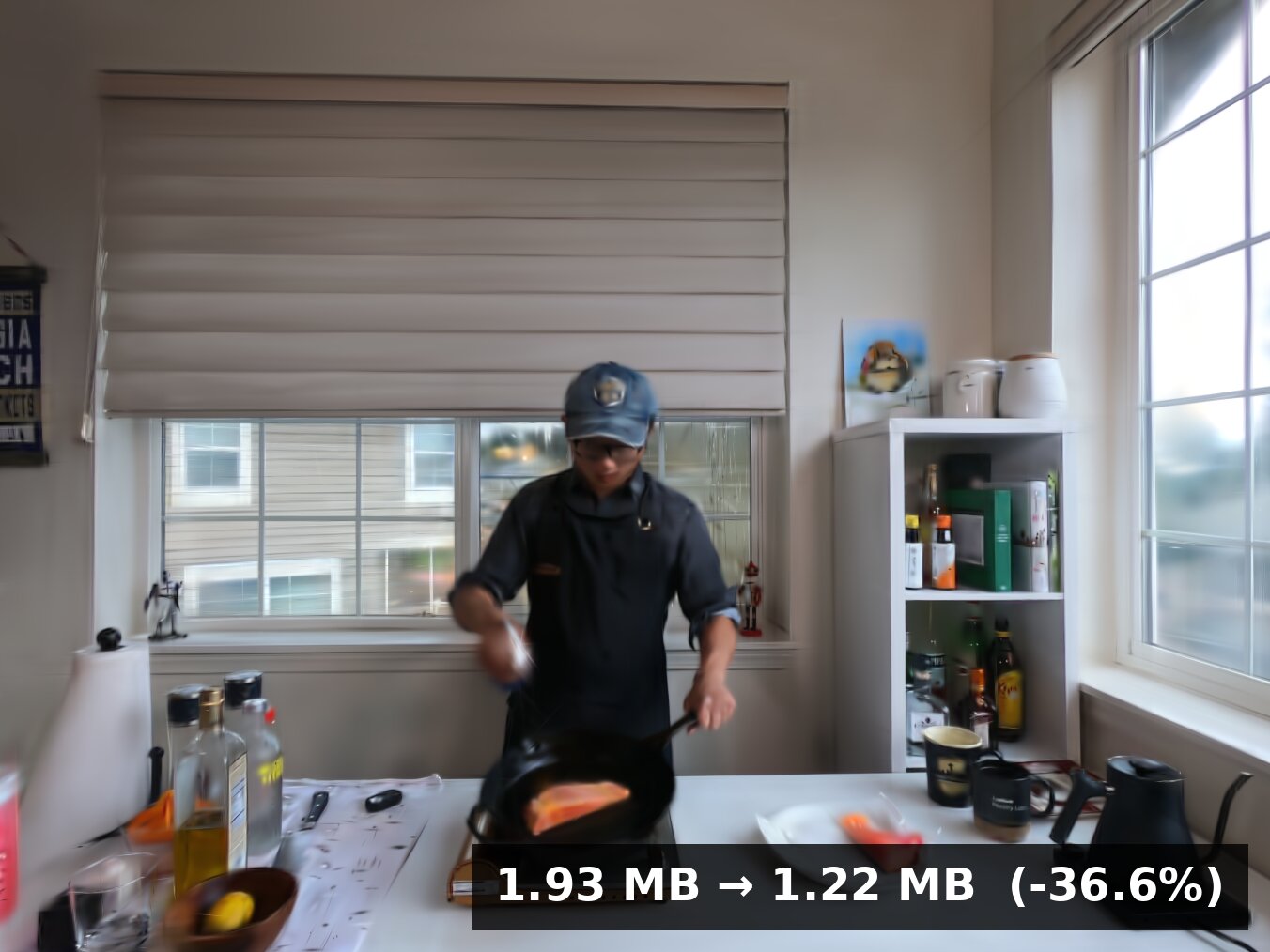} \\

    \end{tabular}

    \caption{
      \textbf{Qualitative results on scences of the N3V~\cite{li2022neural3dvideosynthesis} dataset.}
      TAC-4DGS achieves substantial bitrate savings over RD4DGS at the cost of a modest reduction in visual fidelity, illustrating the rate-distortion trade-off across Levels~1 and~6.
    }
    \label{fig:qualitative_3x5}
\end{figure*}

\paragraph{N3V Benchmark.}
\cref{tab:n3v_results} summarizes quantitative performance on the Neural 3D Video dataset. Across all six dynamic scenes, TAC-4DGS achieves substantial bitstream reductions over the state-of-the-art RD4DGS baseline. At Level 1 (maximum compression), TAC-4DGS reduces average bitstream size from $1.59$\,MB to $0.99$\,MB (\textbf{$-37.8\%$}) with negligible fidelity change ($-0.17$\,dB PSNR). At Level 6, TAC-4DGS reduces bitstream size from $13.86$\,MB to $7.40$\,MB (\textbf{$-46.6\%$}) which is also a 93.6\% total size reduction over the uncompressed 4DGS representation.

Across all evaluated operating levels and sequences, bitstream savings average \textbf{41.9\%} (ranging between $36.6\%$ and $47.8\%$). Crucially, savings increase monotonically at higher rate points (Level 6: $-46.6\%$ vs Level 1: $-37.8\%$), demonstrating that parameterizing and quantizing trajectory parameters eliminates redundant bitstream scaling as model capacity grows.

\paragraph{Technicolor Benchmark.}
\cref{tab:technicolor_summary} presents multi-scene metrics on the Technicolor dynamic dataset across 50-frame test sequences. TAC-4DGS achieves an average bitstream compression saving of \textbf{33.8\%} (reducing storage from $8.27$\,MB to $5.22$\,MB) while simultaneously improving reconstruction fidelity across all quality metrics ($+0.40$\,dB PSNR, $+0.0467$ SSIM, and $-0.0759$ LPIPS on average). The quality improvement, most pronounced on Train (+1.70 dB at Level 1), suggests that compressing trajectory data provides an implicit regularization effect by constraining model capacity and reducing overfitting to training views, consistent with prior observations~\cite{lee2025rd4dgs}. On high-rate configurations (Level 6), TAC-4DGS reduces total storage by \textbf{39.4\%} ($17.46$\,MB $\rightarrow$ $10.59$\,MB) while maintaining high visual fidelity ($30.82$\,dB PSNR). On sparse or fast trajectories, such as \texttt{Painter}, unconditioned RDO can fail to optimize the rate-distortion trade-off, whereas TAC-4DGS remains stable.

\begin{table*}[t]
\centering
\caption{\textbf{Quantitative novel view synthesis benchmark on Neural 3D Video (N3V) dataset~\cite{li2022neural3dvideosynthesis}.} PSNR (dB), overall model size (MB), and rendering frame rate (FPS) evaluated across six dynamic sequences. FPS were measured on a NVIDIA 3090 GPU for fair comparison. We take all but the RD4DGS~\cite{lee2025rd4dgs} numbers from the original papers/the RD4DGS paper and retrain RD4DGS and ours only.}
\label{tab:n3v_results}
\setlength{\tabcolsep}{4pt}
\small
\begin{tabular}{@{}c l *{7}{c} c c@{}}
\toprule
\multirow{2}{*}{} & \multirow{2}{*}{\textbf{Model}} & \multicolumn{7}{c}{\textbf{PSNR (dB)}$\uparrow$} & \textbf{MB}$\downarrow$ & \textbf{FPS}$\uparrow$ \\
\cmidrule(lr){3-9} \cmidrule(lr){10-10} \cmidrule(lr){11-11}
& & \begin{tabular}{@{}c@{}}Coffee\\Martini\end{tabular} & \begin{tabular}{@{}c@{}}Cook\\Spinach\end{tabular} & \begin{tabular}{@{}c@{}}Cut Roasted\\Beef\end{tabular} & \begin{tabular}{@{}c@{}}Flame\\Salmon\end{tabular} & \begin{tabular}{@{}c@{}}Flame\\Steak\end{tabular} & \begin{tabular}{@{}c@{}}Sear\\Steak\end{tabular} & \textbf{Average} & \begin{tabular}{@{}c@{}}Size\\(Avg)\end{tabular} & \textbf{FPS} \\
\midrule
\multirow{5}{*}{\rotatebox[origin=c]{90}{\small NeRF-based}}
 & NeRFPlayer~\cite{nerfplayer}   & 31.53 & 30.56 & 29.35 & 31.65 & 31.93 & 29.13 & 30.69 & 5130 & 0.05 \\
 & HyperReel~\cite{attal2023hyperreel}   & 28.37 & 32.30 & 32.92 & 28.26 & 32.20 & 32.57 & 31.10 & 360  & 2.0    \\
 & K-Planes~\cite{kplanes_2023}     & 29.99 & 32.60 & 31.82 & 30.44 & 32.38 & 32.52 & 31.63 & 311  & 0.3  \\
 & MixVoxels-L~\cite{10377294} & 29.63 & 32.25 & 32.40 & 29.81 & 31.83 & 32.10 & 31.34 & 500  & 37.7 \\
 & MixVoxels-X~\cite{10377294} & 30.39 & 32.31 & 32.63 & 30.60 & 32.10 & 32.33 & 31.73 & 500  & 4.6  \\
\midrule
\multirow{8}{*}{\rotatebox[origin=c]{90}{\small 3D/4DGS-based}}
 & 4DGS~\cite{Wu_2024_CVPR}         & 26.51 & 32.11 & 31.74 & 26.93 & 31.44 & 32.42 & 30.19 & 6057 & 72.0  \\
 & 4DGaussians~\cite{yang2023gs4d}   & 26.69 & 31.89 & 25.88 & 27.54 & 28.07 & 31.73 & 28.63 & 34   & 146.6 \\
 & 3DGStream~\cite{sun20243dgstream}   & 27.75 & 33.31 & 33.21 & 28.42 & 34.30 & 33.01 & 31.67 & 1200 & --    \\
 & Ex4DGS~\cite{lee2024ex4dgs}      & 28.79 & 33.23 & 33.73 & 29.29 & 33.91 & 33.69 & 32.11 & 115  & 72.3  \\
 & RD4DGS \texttt{Level 1}~\cite{lee2025rd4dgs}    & 26.11 & 28.37 & 27.92 & 25.12 & 28.40 & 28.73 & 27.44 & 1.59 & 165.2 \\
 & RD4DGS \texttt{Level 6}~\cite{lee2025rd4dgs}   & 27.97 & 30.87 & 30.55 & 27.23 & 31.42 & 32.28 & 30.05 & 13.86 & 104.1 \\
 \cmidrule(lr){2-11}
 & \textbf{Ours \texttt{Level 1}}    & 25.84 & 28.05 & 27.75 & 25.28 & 27.81 & 28.88 & 27.27 & \textbf{0.99} \textcolor{red}{\scriptsize(-37.8\%)}  & 165.2 \\
 & \textbf{Ours \texttt{Level 6}}   & 27.74 & 30.33 & 30.09 & 27.03 & 30.59 & 31.87 & 29.61 & \textbf{7.40} \textcolor{red}{\scriptsize(-46.6\%)} & 104.1 \\
\bottomrule
\end{tabular}
\vspace{-0.2cm}
\end{table*}

\begin{table}[t]
\centering
\caption{%
  \textbf{Quantitative rate-distortion evaluation on Technicolor dataset~\cite{8014955}.}
  Average multi-view synthesis quality across 3 scenes evaluated on 50 continuous test frames.
  TAC-4DGS reduces storage by 24.5--39.4\% across operating points, with larger savings at higher rates while improving all reported quality metrics.
}
\vspace{-0.15cm}
\label{tab:technicolor_summary}
\setlength{\tabcolsep}{2.5pt}
\renewcommand{\arraystretch}{1.0}
\footnotesize
\begin{tabular}{@{}c rr r c cc@{}}
\toprule
\textbf{Lvl} & \multicolumn{2}{c}{\textbf{Size (MB)}$\downarrow$} & \textbf{Save} & \textbf{PSNR}$\uparrow$ & \textbf{SSIM}$\uparrow$ & \textbf{LPIPS}$\downarrow$ \\
\cmidrule(lr){2-3} \cmidrule(lr){4-4} \cmidrule(lr){5-5} \cmidrule(lr){6-6} \cmidrule(lr){7-7}
& Base & Ours & (\%) & Ours ($\Delta$) & Ours ($\Delta$) & Ours ($\Delta$) \\
\midrule
\textbf{L1} & 2.33 & \textbf{1.76} & \textbf{24.5} & 28.08 (+0.68) & .8637 (+.0613) & .1192 (-.1042) \\
\textbf{L2} & 4.25 & \textbf{2.91} & \textbf{31.5} & 29.24 (+0.30) & .9014 (+.0507) & .0762 (-.0862) \\
\textbf{L4} & 9.02 & \textbf{5.63} & \textbf{37.6} & 30.50 (+0.39) & .9279 (+.0402) & .0501 (-.0620) \\
\textbf{L6} & 17.46 & \textbf{10.59} & \textbf{39.4} & 30.82 (+0.22) & .9344 (+.0110) & .0437 (-.0510) \\
\midrule
\textbf{Avg.} & 8.27 & \textbf{5.22} & \textbf{33.8} & \textbf{+0.40} & \textbf{+.0467} & \textbf{-.0759} \\
\bottomrule
\end{tabular}
\vspace{-0.1cm}
\end{table}

\vspace{-0.3cm}
\paragraph{Rendering Speed and Decoding Overhead.}
Because TAC-4DGS operates purely on parameter representations prior to rendering, it does not alter the underlying 4DGS volumetric rasterization pipeline. Decoded Gaussian primitives are fully compatible with standard rasterization CUDA kernels. Consequently, rendering frame rates remain identical to the baseline ($165.2$\,FPS at Level 1, $104.1$\,FPS at Level 6 on an NVIDIA RTX 3090). Additional decoding overhead comprising inverse logarithmic companding and quaternion delta composition requires under $0.5$ second per scene during file initialization as added latency.

\vspace{-0.5cm}
\paragraph{Interactive 4DGS Results.}
We provide easily viewable results in the suppl.\ material for qualitative inspection.

\subsection{Ablation Study \& Component Analysis}
\label{sec:ablation}

We separately analyze (i) the sources of bitstream savings and (ii) the
effect of the proposed signal-conditioning operations on reconstruction
quality.
\vspace{-0.6cm}
\paragraph{Bitstream Decomposition.}
Tab.~\ref{tab:component_analysis} decomposes the net $42.1\%$ bitstream
reduction relative to RD4DGS. The primary source of compression is ECVQ of
the previously uncompressed temporal wavelet approximation coefficients,
which accounts for $31.1\%$ of the total bitstream reduction. Lossless
compression of non-differentiable trajectory metadata provides an additional
$12.1\%$ reduction.

In contrast, the three signal-conditioning operations introduce only a small
bitstream overhead: reference-frame position delta coding ($+0.3\%$), delta
rotation coding ($+0.4\%$), and median-calibrated companding ($+0.4\%$), for a
combined overhead of $+1.1\%$. Their primary purpose is therefore not to
reduce the bitrate directly, but to condition the trajectory signals for
more effective vector quantization and to preserve reconstruction quality.
This separation highlights that the majority of the compression gain comes
from bringing previously uncompressed trajectory components into the ECVQ
pipeline, while the proposed signal transformations make these components
more amenable to quantization.

\begin{table}[t]
\centering
\caption{\textbf{Bitstream decomposition of TAC-4DGS.}
Percentage changes show the contribution of each component to the average
bitstream reduction relative to RD4DGS. Negative values denote savings,
whereas positive values denote additional overhead.}
\vspace{-0.15cm}
\label{tab:component_analysis}
\setlength{\tabcolsep}{5pt}
\small
\begin{tabular}{@{}l r@{}}
\toprule
\textbf{Component} & \textbf{Bitstream Change (\%)} \\
\midrule
\multicolumn{2}{@{}l}{\textit{Compression Sources}} \\[2pt]
\quad Wavelet Approximation ECVQ
    & $-31.1$ \\
\quad Lossless Metadata Compression
    & $-12.1$ \\[4pt]
\multicolumn{2}{@{}l}{\textit{Signal Conditioning Overhead}} \\[2pt]
\quad Reference-Frame Position Delta
    & $+0.3$ \\
\quad Delta Rotation Coding
    & $+0.4$ \\
\quad Median-Calibrated Companding
    & $+0.4$ \\
\midrule
\textbf{TAC-4DGS}
    & $\mathbf{-42.1}$ \\
\bottomrule
\end{tabular}
\vspace{-0.1cm}
\end{table}

\noindent\textbf{Quality Impact of Signal Conditioning.}
Table~\ref{tab:ablation_quality} evaluates the effect of the proposed
signal-conditioning operations at low and high rates. We report the average
$\Delta$PSNR relative to the uncompressed RD4DGS baseline over
\texttt{coffee\_martini} and \texttt{sear\_steak}. Since all configurations
have bitstream sizes within $1\%$ of one another, the differences in
reconstruction quality primarily reflect the effectiveness of the
trajectory representations rather than differences in bitrate.
At the high-rate operating point (Level~6), unconditioned ECVQ exhibits a
substantial quality degradation on the more challenging
\texttt{sear\_steak} sequence, reaching $-2.28$\,dB relative to RD4DGS.
The full TAC-4DGS representation reduces this degradation to $-0.41$\,dB,
corresponding to a $1.87$\,dB improvement over unconditioned ECVQ. The
individual ablations further show the importance of the proposed
transformations. Removing position delta coding reduces the
\texttt{sear\_steak} Level~6 result to $-2.51$\,dB, while removing delta
rotation coding and companding produces degradations of $-0.71$\,dB and
$-0.52$\,dB, respectively.

Overall, the results indicate that reference-frame position deltas, delta
rotation coding, and median-calibrated companding provide complementary
benefits for trajectory quantization. Their bitrate overhead is negligible,
while their effect on reconstruction quality becomes particularly important
for challenging dynamic content and higher-rate operating points.

\begin{table}[t]
\centering
\caption{\textbf{Quality ablation at low and high rates.}
Average $\Delta$PSNR (dB) relative to the uncompressed RD4DGS baseline,
computed over \texttt{coffee\_martini} and \texttt{sear\_steak}.
Level~1 and Level~6 represent low- and high-rate operating points,
respectively.}%
\vspace{-0.15cm}
\label{tab:ablation_quality}
\setlength{\tabcolsep}{6pt}
\small
\begin{tabularx}{\columnwidth}{@{}Xrr@{}}
\toprule
\textbf{Configuration} & \textbf{Level 1} & \textbf{Level 6} \\
\midrule
ECVQ only
    & $-0.11$ & $-1.25$ \\
w/o $\Delta\mathbf{q}$ rotation coding
    & $-0.33$ & $-0.70$ \\
w/o reference-frame position $\Delta\boldsymbol{\mu}$
    & $-0.41$ & $-1.43$ \\
w/o median-calibrated companding $f_c$
    & $-0.22$ & $-0.40$ \\
\midrule
\textbf{Full TAC-4DGS}
    & $\mathbf{-0.06}$ & $\mathbf{-0.32}$ \\
\bottomrule
\end{tabularx}
\vspace{-0.3cm}
\end{table}

\vspace{-0.2cm}

\section{Limitations and Future Work}
\label{sec:limitations}
\vspace{-0.1cm}
TAC-4DGS has several limitations that motivate future work. On very dense scenes such as \texttt{Fabien}, where the primitive count exceeds several million Gaussians, the fixed trajectory codebook capacity ($M$=1024) can become saturated and degrade high-frequency motion details. Adaptive codebook allocation based on scene density could address this limitation. More broadly, TAC-4DGS assumes a uniform keyframe count across Gaussians, which is inefficient for short-lived or transient primitives. Adaptive temporal lifespans and keyframe frequencies could reduce this overhead. The current method also compresses trajectories independently and therefore does not exploit spatial correlations between neighboring Gaussians that share similar motion. Joint spatial-temporal trajectory modeling offers a further source of redundancy. Lastly, the benefit of companding depends on motion magnitude, suggesting motion-adaptive quantization schemes that selectively apply trajectory conditioning could further reduce overhead for quasi-static content.

\vspace{-0.2cm}

\section{Conclusion}
\label{sec:conclusion}
\vspace{-0.1cm}
We presented TAC-4DGS, a trajectory-aware compression framework for rate--distortion-optimized 4D Gaussian Splatting. By incorporating uncompressed position wavelets and rotation keyframes into an end-to-end entropy-constrained vector quantization pipeline, our method substantially reduces model storage over state-of-the-art baselines while preserving visual fidelity. Central to our approach, median-calibrated $\mu$-law companding and relative delta parameterizations resolve extreme gradient imbalances during codebook optimization, ensuring stable convergence without requiring structural changes to the underlying rasterization engine. Ultimately, these results demonstrate that significant compression headroom remains in dynamic 3D representations, which can be effectively unlocked by applying tailored classical signal-processing principles to spatio-temporal trajectories.

\section*{Acknowledgements}

This work has been funded by the Ministry of Culture and Science North Rhine-Westphalia under grant number PB22-063A (InVirtuo 4.0: Experimental Research in Virtual Environments), and by the state of North Rhine-Westphalia as part of the Excellency Start-up Center.NRW (U-BO-GROW) under grant number 03ESCNW18B.

{
   \small
   \bibliographystyle{ieeenat_fullname}
   \bibliography{main}

@inproceedings{lee2024ex4dgs,
  title={Fully Explicit Dynamic Gaussian Splatting},
  author={Lee, Junoh and Won, ChangYeon and Jung, Hyunjun and Bae, Inhwan and Jeon, Hae-Gon},
  booktitle={Proceedings of the Neural Information Processing Systems},
  year={2024}
}

@inproceedings{lee2025rd4dgs,
  title={Temporal Smoothness-Aware Rate-Distortion Optimized 4D Gaussian Splatting},
  author={Lee, Hyeongmin and Baek, Kyungjune},
  booktitle={Advances in Neural Information Processing Systems},
  year={2025}
}

@misc{ho2025ted4dgstemporallyactivatedembeddingbased,
      title={TED-4DGS: Temporally Activated and Embedding-based Deformation for 4DGS Compression}, 
      author={Cheng-Yuan Ho and He-Bi Yang and Jui-Chiu Chiang and Yu-Lun Liu and Wen-Hsiao Peng},
      year={2025},
      eprint={2512.05446},
      archivePrefix={arXiv},
      primaryClass={cs.CV},
      url={https://arxiv.org/abs/2512.05446}, 
}

@inproceedings{mildenhall2020nerf,
  title={NeRF: Representing Scenes as Neural Radiance Fields for View Synthesis},
  author={Mildenhall, Ben and Srinivasan, Pratul P and Tancik, Matthew and Barron, Jonathan T and Ramamoorthi, Ravi and Ng, Ren},
  booktitle={ECCV},
  year={2020}
}

@article{kerbl20233d,
  title={3D Gaussian Splatting for Real-Time Radiance Field Rendering},
  author={Kerbl, Bernhard and Kopanas, Georgios and Leimk{\"u}hler, Thomas and Drettakis, George},
  journal={ACM Trans. Graph.},
  volume={42},
  number={4},
  year={2023}
}

@inproceedings{yang2023gs4d,
  title={Real-time Photorealistic Dynamic Scene Representation and Rendering with 4D Gaussian Splatting},
  author={Yang, Zeyu and Yang, Hongye and Pan, Zijie and Zhang, Li},
  booktitle={International Conference on Learning Representations (ICLR)},
  year={2024}
}

@article{yang2023deformable3dgs,
    title={Deformable 3D Gaussians for High-Fidelity Monocular Dynamic Scene Reconstruction},
    author={Yang, Ziyi and Gao, Xinyu and Zhou, Wen and Jiao, Shaohui and Zhang, Yuqing and Jin, Xiaogang},
    journal={arXiv preprint arXiv:2309.13101},
    year={2023}
}

@inproceedings{lee2024compact,
  title={Compact 3D Gaussian Representation for Radiance Field},
  author={Lee, Joo Chan and Rho, Daniel and Sun, Xiangyu and Ko, Jong Hwan and Park, Eunbyung},
  booktitle={CVPR},
  year={2024}
}

@misc{fan2024lightgaussianunbounded3dgaussian,
      title={LightGaussian: Unbounded 3D Gaussian Compression with 15x Reduction and 200+ FPS}, 
      author={Zhiwen Fan and Kevin Wang and Kairun Wen and Zehao Zhu and Dejia Xu and Zhangyang Wang},
      year={2024},
      eprint={2311.17245},
      archivePrefix={arXiv},
      primaryClass={cs.CV},
      url={https://arxiv.org/abs/2311.17245}, 
}

@inproceedings{niedermayr2024compressed,
  title={Compressed 3D Gaussian Splatting for Accelerated Novel View Synthesis},
  author={Niedermayr, Simon and Stumpfegger, Josef and Westermann, R{\"u}diger},
  booktitle={CVPR},
  year={2024}
}

@inproceedings{scaffoldgs,
  title={Scaffold-GS: Structured 3d gaussians for view-adaptive rendering},
  author={Lu, Tao and Yu, Mulin and Xu, Linning and Xiangli, Yuanbo and Wang, Limin and Lin, Dahua and Dai, Bo},
  booktitle={Proceedings of the IEEE/CVF Conference on Computer Vision and Pattern Recognition},
  pages={20654--20664},
  year={2024}
}

@inproceedings{hac2024,
        title={HAC: Hash-grid Assisted Context for 3D Gaussian Splatting Compression},
        author={Chen, Yihang and Wu, Qianyi and Lin, Weiyao and Harandi, Mehrtash and Cai, Jianfei},
        booktitle={European Conference on Computer Vision},
        year={2024}
}

@inproceedings{liu2024compgs,
  title={CompGS: Efficient 3D Scene Representation via Compressed Gaussian Splatting},
  author={Liu, Xiangrui and Wu, Xinju and Zhang, Pingping and Wang, Shiqi and Li, Zhu and Kwong, Sam},
  booktitle={Proceedings of the 32nd ACM International Conference on Multimedia},
  year={2024}
}

@inproceedings{wang2024contextgs,
title={Context{GS} : Compact 3D Gaussian Splatting with Anchor Level Context Model},
author={Yufei Wang and Zhihao Li and Lanqing Guo and Wenhan Yang and Alex C. Kot and Bihan Wen},
booktitle={The Thirty-eighth Annual Conference on Neural Information Processing Systems},
year={2024},
url={https://openreview.net/forum?id=W2qGSMl2Uu}
}

@inproceedings{zhan2025cat3dgs,
  author    = {Yu-Ting Zhan and Cheng-Yuan Ho and Hebi Yang and Yi-Hsin Chen and Jui Chiu Chiang and Yu-Lun Liu and Wen-Hsiao Peng},
  title     = {{CAT-3DGS: A context-adaptive triplane approach to rate-distortion-optimized 3DGS compression}},
  booktitle = {Proceedings of the Thirteenth International Conference on Learning Representations (ICLR)},
  year      = {2025},
}

@misc{liu2025hemgshybridentropymodel,
      title={HEMGS: A Hybrid Entropy Model for 3D Gaussian Splatting Data Compression}, 
      author={Lei Liu and Zhenghao Chen and Wei Jiang and Wei Wang and Dong Xu},
      year={2025},
      eprint={2411.18473},
      archivePrefix={arXiv},
      primaryClass={cs.CV},
      url={https://arxiv.org/abs/2411.18473}, 
}

@inproceedings{ijcai2025p132,
  title     = {ADC-GS: Anchor-Driven Deformable and Compressed Gaussian Splatting for Dynamic Scene Reconstruction},
  author    = {Huang, He and Yang, Qi and Liu, Mufan and Xu, Yiling and Li, Zhu},
  booktitle = {Proceedings of the Thirty-Fourth International Joint Conference on
               Artificial Intelligence, {IJCAI-25}},
  publisher = {International Joint Conferences on Artificial Intelligence Organization},
  editor    = {James Kwok},
  pages     = {1179--1187},
  year      = {2025},
  month     = {8},
  note      = {Main Track},
  doi       = {10.24963/ijcai.2025/132},
  url       = {https://doi.org/10.24963/ijcai.2025/132},
}

@inproceedings{hicom2024,
  title = {HiCoM: Hierarchical Coherent Motion for Dynamic Streamable Scenes with 3D Gaussian Splatting},
  author={Gao, Qiankun  and Meng, Jiarui and Wen, Chengxiang  and Chen, Jie and Zhang, Jian},
  booktitle = {Advances in Neural Information Processing Systems (NeurIPS)},
  year = {2024}
}

@InProceedings{Zhang_2025_ICCV,
    author    = {Zhang, Xinjie and Liu, Zhening and Zhang, Yifan and Ge, Xingtong and He, Dailan and Xu, Tongda and Wang, Yan and Lin, Zehong and Yan, Shuicheng and Zhang, Jun},
    title     = {MEGA: Memory-Efficient 4D Gaussian Splatting for Dynamic Scenes},
    booktitle = {Proceedings of the IEEE/CVF International Conference on Computer Vision (ICCV)},
    month     = {October},
    year      = {2025},
    pages     = {27828-27838}
}

@InProceedings{Hu_2025_CVPR,
    author    = {Hu, Qiang and Zheng, Zihan and Zhong, Houqiang and Fu, Sihua and Song, Li and Zhang, Xiaoyun and Zhai, Guangtao and Wang, Yanfeng},
    title     = {4DGC: Rate-Aware 4D Gaussian Compression for Efficient Streamable Free-Viewpoint Video},
    booktitle = {Proceedings of the Computer Vision and Pattern Recognition Conference (CVPR)},
    month     = {June},
    year      = {2025},
    pages     = {875-885}
}

@article{liu2025light4gs,
  title   = {Light4GS: Lightweight Compact 4D Gaussian Splatting Generation via Context Model},
  author  = {Liu, Mufan and Yang, Qi and Huang, He and Huang, Wenjie and Yuan, Zhenlong and Li, Zhu and Xu, Yiling},
  journal = {arXiv preprint arXiv:2503.13948},
  year    = {2025}
}

@misc{lee2025optimizedminimal4dgaussian,
      title={Optimized Minimal 4D Gaussian Splatting}, 
      author={Minseo Lee and Byeonghyeon Lee and Lucas Yunkyu Lee and Eunsoo Lee and Sangmin Kim and Seunghyeon Song and Joo Chan Lee and Jong Hwan Ko and Jaesik Park and Eunbyung Park},
      year={2025},
      eprint={2510.03857},
      archivePrefix={arXiv},
      primaryClass={cs.CV},
      url={https://arxiv.org/abs/2510.03857}, 
      }

@article{chou1989entropy,
  title={Entropy-constrained vector quantization},
  author={Chou, Philip A and Lookabaugh, Tom and Gray, Robert M},
  journal={IEEE Trans. Acoust., Speech, Signal Process.},
  volume={37},
  number={1},
  pages={31--42},
  year={1989}
}

@inproceedings{girish2024queen,
            title={{QUEEN}: {QU}antized Efficient {EN}coding for Streaming Free-viewpoint Videos},
            author={Sharath Girish and Tianye Li and Amrita Mazumdar and Abhinav Shrivastava and David Luebke and Shalini De Mello},
            booktitle={The Thirty-eighth Annual Conference on Neural Information Processing Systems},
            year={2024},
            url={https://openreview.net/forum?id=7xhwE7VH4S}
        }

@misc{zhang2025dfcgsfeedforwardcompressiondynamic,
      title={D-FCGS: Feedforward Compression of Dynamic Gaussian Splatting for Free-Viewpoint Videos}, 
      author={Wenkang Zhang and Yan Zhao and Qiang Wang and Zhixin Xu and Li Song and Zhengxue Cheng},
      year={2025},
      eprint={2507.05859},
      archivePrefix={arXiv},
      primaryClass={cs.CV},
      url={https://arxiv.org/abs/2507.05859}, 
}

@InProceedings{Wu_2024_CVPR,
                        author    = {Wu, Guanjun and Yi, Taoran and Fang, Jiemin and Xie, Lingxi and Zhang, Xiaopeng and Wei, Wei and Liu, Wenyu and Tian, Qi and Wang, Xinggang},
                        title     = {4D Gaussian Splatting for Real-Time Dynamic Scene Rendering},
                        booktitle = {Proceedings of the IEEE/CVF Conference on Computer Vision and Pattern Recognition (CVPR)},
                        month     = {June},
                        year      = {2024},
                        pages     = {20310-20320}
                    }

@misc{li2022neural3dvideosynthesis,
      title={Neural 3D Video Synthesis from Multi-view Video}, 
      author={Tianye Li and Mira Slavcheva and Michael Zollhoefer and Simon Green and Christoph Lassner and Changil Kim and Tanner Schmidt and Steven Lovegrove and Michael Goesele and Richard Newcombe and Zhaoyang Lv},
      year={2022},
      eprint={2103.02597},
      archivePrefix={arXiv},
      primaryClass={cs.CV},
      url={https://arxiv.org/abs/2103.02597}, 
}

@article{nerfplayer,
  author={Song, Liangchen and Chen, Anpei and Li, Zhong and Chen, Zhang and Chen, Lele and Yuan, Junsong and Xu, Yi and Geiger, Andreas},
  journal={IEEE Transactions on Visualization and Computer Graphics}, 
  title={NeRFPlayer: A Streamable Dynamic Scene Representation with Decomposed Neural Radiance Fields}, 
  year={2023},
  volume={29},
  number={5},
  pages={2732-2742},
  doi={10.1109/TVCG.2023.3247082}
}

@inproceedings{attal2023hyperreel,
  title     = {{HyperReel}: High-Fidelity {6-DoF} Video with Ray-Conditioned Sampling},
  author    = {Attal, Benjamin and Huang, Jia-Bin and Richardt, Christian and Zollhoefer, Michael and Kopf, Johannes and O'Toole, Matthew and Kim, Changil},
  booktitle = {Conference on Computer Vision and Pattern Recognition (CVPR)},
  year      = {2023},
  arxiv     = {2301.02238},
}

@inproceedings{kplanes_2023,
      title={K-Planes: Explicit Radiance Fields in Space, Time, and Appearance},
      author={{Sara Fridovich-Keil and Giacomo Meanti} and Frederik Rahbæk Warburg and Benjamin Recht and Angjoo Kanazawa},
      year={2023},
      booktitle={CVPR}
}

@INPROCEEDINGS{10377294,
  author={Wang, Feng and Tan, Sinan and Li, Xinghang and Tian, Zeyue and Song, Yafei and Liu, Huaping},
  booktitle={2023 IEEE/CVF International Conference on Computer Vision (ICCV)}, 
  title={Mixed Neural Voxels for Fast Multi-view Video Synthesis}, 
  year={2023},
  volume={},
  number={},
  pages={19649-19659},
  doi={10.1109/ICCV51070.2023.01805}}

@InProceedings{sun20243dgstream,
    author    = {Sun, Jiakai and Jiao, Han and Li, Guangyuan and Zhang, Zhanjie and Zhao, Lei and Xing, Wei},
    title     = {3DGStream: On-the-Fly Training of 3D Gaussians for Efficient Streaming of Photo-Realistic Free-Viewpoint Videos},
    booktitle = {Proceedings of the IEEE/CVF Conference on Computer Vision and Pattern Recognition (CVPR)},
    month     = {June},
    year      = {2024},
    pages     = {20675-20685}
}

@inproceedings{katsumata2024compact,
 author = {Katsumata, Kai and Vo, Duc Minh and Nakayama, Hideki},
 booktitle = {ECCV},
 title = {A Compact Dynamic 3D Gaussian Representation for Real-Time Dynamic View Synthesis},
 year = {2024}
}

@INPROCEEDINGS{8014955,
  author={Sabater, Neus and Boisson, Guillaume and Vandame, Benoit and Kerbiriou, Paul and Babon, Frederic and Hog, Matthieu and Gendrot, Remy and Langlois, Tristan and Bureller, Olivier and Schubert, Arno and Allié, Valerie},
  booktitle={2017 IEEE Conference on Computer Vision and Pattern Recognition Workshops (CVPRW)}, 
  title={Dataset and Pipeline for Multi-view Light-Field Video}, 
  year={2017},
  volume={},
  number={},
  pages={1743-1753},
  doi={10.1109/CVPRW.2017.221}}

@article{smith1957companding,
  author  = {Smith, Bernard},
  title   = {Instantaneous Companding of Quantized Signals},
  journal = {Bell System Technical Journal},
  volume  = {36},
  number  = {3},
  pages   = {653--709},
  year    = {1957},
  url     = {https://onlinelibrary.wiley.com/doi/abs/10.1002/j.1538-7305.1957.tb03858.x}
}

@misc{itu1988g711,
  author       = {{ITU-T}},
  title        = {Recommendation {G.711}: Pulse Code Modulation
                  ({PCM}) of Voice Frequencies},
  year         = {1988},
  organization = {International Telecommunication Union},
  url          = {https://www.itu.int/rec/T-REC-G.711-198811-I/en}
}

@article{bengio2013ste,
  author  = {Bengio, Yoshua and L{\'e}onard, Nicholas
             and Courville, Aaron},
  title   = {Estimating or Propagating Gradients Through
             Stochastic Neurons for Conditional Computation},
  journal = {arXiv preprint arXiv:1308.3432},
  year    = {2013},
  url     = {https://arxiv.org/abs/1308.3432}
}

@inproceedings{vqvae2017,
  author    = {van den Oord, A{\"a}ron and Vinyals, Oriol
               and Kavukcuoglu, Koray},
  title     = {Neural Discrete Representation Learning},
  booktitle = {NeurIPS},
  year      = {2017},
  url       = {https://arxiv.org/abs/1711.00937}
}

@article{wiegand2003h264,
  author  = {Wiegand, Thomas and Sullivan, Gary J and
             Bjontegaard, Gisle and Luthra, Ajay},
  title   = {Overview of the {H.264/AVC} Video Coding Standard},
  journal = {IEEE Trans.\ Circuits and Systems for
             Video Technology},
  volume  = {13},
  number  = {7},
  pages   = {560--576},
  year    = {2003},
  url     = {https://doi.org/10.1109/TCSVT.2003.815165}
}

@inproceedings{duan:2024:4drotorgs,
   author = "Yuanxing Duan and Fangyin Wei and Qiyu Dai and Yuhang He and Wenzheng Chen and Baoquan Chen",
   title = "4D-Rotor Gaussian Splatting: Towards Efficient Novel View Synthesis for Dynamic Scenes",
   booktitle = "Proc. SIGGRAPH",
   year = "2024",
   month = July
}
}

\clearpage
\setcounter{page}{1}
\setcounter{section}{0}
\setcounter{figure}{0}
\setcounter{table}{0}
\maketitlesupplementary

\section*{Overview}

This document, the accompanying video and viewer files provide additional technical details, expanded experimental results, and comprehensive visual comparisons to support the claims presented in the main paper. Specifically, this supplemental material includes:

\begin{itemize}
    \item \textbf{Quantitative Analysis:} Detailed breakdowns of results on individual scenes at different rate-distortion levels, along with further comparisons to methods that also deal with 4DGS compression but in a different manner.
    \item \textbf{Bitstream Breakdown:} A breakdown of the bitstream change and details on which components are affected by the compression.
    \item \textbf{Video Demonstration:} Accompanying video snippets demonstrating the visual quality and overall reconstruction of our compression approach compared to other state of the art results.
    \item \textbf{Viewer:} An interactive way to inspect the representation as well as a subset of scenes directly from the bitstreams.
\end{itemize}

\section{Additional Quantitative Evaluation Results}
\label{sec:suppl_quant}

This section details expanded quantitative evaluations across datasets, discusses methodology-specific nuances when comparing against existing literature, and provides an analysis of observed training failure cases.

\paragraph{N3V and Technicolor Rate-Distortion Performance}
As summarized in \cref{tab:main_results}, TAC-4DGS achieves a significant average bitstream size reduction of 41.9\% on the N3V benchmark relative to the RD4DGS~\cite{lee2025rd4dgs} baseline, accompanied by a negligible drop in average reconstruction fidelity (-0.31\,dB PSNR). On the Technicolor dataset (\cref{tab:technicolor_results}), our method delivers a 52.5\% average size reduction with an average PSNR gain of +0.86\,dB across all scenes. When excluding anomalous optimization runs, TAC-4DGS yields a consistent 33.8\% average size saving and a +0.40\,dB average PSNR improvement.

\paragraph{Analysis of Optimization Anomalies and Failure Cases}
On Technicolor, two scenes exhibited distinct failure behaviors during training:
\begin{enumerate}
    \item \textbf{\texttt{Fabien} Optimization Collapse:} The model suffered severe reconstruction degradation (-12.16\,dB to -13.22\,dB PSNR) despite achieving massive compression savings ($>62\%$). This degradation was traced to an optimization instability during vector-quantized latent learning where primitive motion parameters collapsed into a single codebook index, preventing fine motion recovery.
    \item \textbf{\texttt{Painter} Baseline Mismatch:} The baseline RD4DGS implementation failed to compress this scene effectively, resulting in a bloated static 26.41\,MB bitstream across all levels. In contrast, TAC-4DGS optimized normally, reducing bitstream size down to 0.72\,MB at Level 1 while improving PSNR by +12.82\,dB.
\end{enumerate}
For transparency, both scenes are reported in full in \cref{tab:technicolor_results}. However, due to these training anomalies, they are excluded from the averaged rate-distortion curve plots and summary statistics to avoid distorting general performance trends.

\paragraph{Methodological Caveats in Literature Comparisons}
When contextualizing our results against existing literature in \cref{tab:comparison}, several architectural and evaluation protocol distinctions must be emphasized:
\begin{enumerate}
    \item \textbf{Representation-Level Redesigns:} Methods like MEGA~\cite{Zhang_2025_ICCV} optimize models under memory constraints by training six separate 50-frame sub-models to cover a standard 300-frame sequence. The reported storage size reflects a single 50-frame chunk, making the total footprint roughly six times larger for full-sequence deployment. Similarly, Light4GS~\cite{liu2025light4gs} evaluates on a $1024 \times 768$ subset of N3V, rendering its bitstream sizes not directly comparable to standard half-resolution baselines.
    \item \textbf{Streaming and Per-Frame Approaches:} Frameworks such as 4DGC~\cite{Hu_2025_CVPR}, HiCoM~\cite{hicom2024}, 3DGStream~\cite{sun20243dgstream}, and QUEEN~\cite{girish2024queen} compress sequences frame by frame. Reported bitrates represent per-frame bandwidth overhead, whereas total sequence size requires multiplying the reported value by the 300-frame count.
    \item \textbf{Coding-Level Compression:} Like RD4DGS and OMG4~\cite{lee2025optimizedminimal4dgaussian}, TAC-4DGS encodes the entire 300-frame sequence into a unified, rate-distortion scalable bitstream, eliminating per-frame streaming overhead while preserving fast global access.
\end{enumerate}
One minor comment for full acknowledgement: Since we are not entirely certain whether MB is defined in decimal or binary for the other methods in this table we should add an increase of $4.85\%$ on top of ours' and RD4DGS' measurements would be the conservative option.

\paragraph{Component Contribution Breakdown}
\cref{tab:ablation_quality} provides a per-level breakdown of our main components evaluated on \texttt{coffee\_martini} and \texttt{sear\_steak}. Omitting delta rotation or position delta components yields noticeable drops in PSNR across higher operating levels ($L4$ and $L6$), validating that explicitly modeling residuals preserves fine details under high quantization constraints. Companding similarly provides consistent stability across bitstreams, ensuring uniform quality retention without increasing memory usage.

\begin{figure*}[t]
  \centering
  \includegraphics[width=\linewidth]{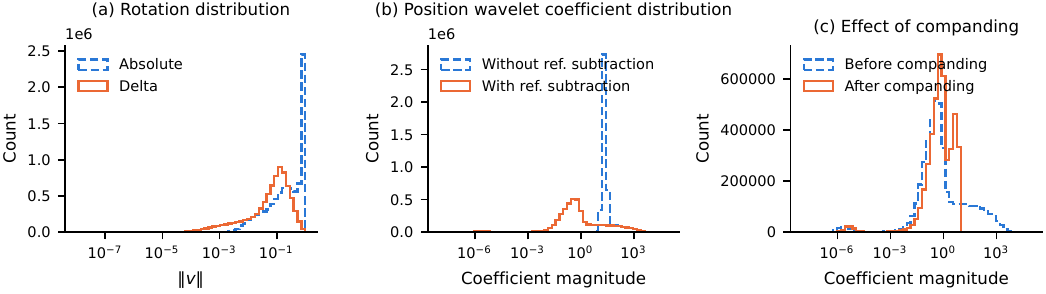}
  \caption{Rotation, position-wavelet-coefficient, and companding effect distributions on \texttt{coffee\_martini}, measured at the pretrained (iteration $30{,}000$) checkpoint.}
  \label{fig:distributions}
\end{figure*}

\paragraph{Signal Distributions.}
Fig.~\ref{fig:distributions} shows the empirical distributions underlying all three of our reparameterization techniques (Sec.~3.1--3.2), measured on \texttt{coffee\_martini} at the pretrained base-4DGS checkpoint (iteration $30{,}000$) which is the same point at which $\mu$ is computed. \textbf{(a)} Vector-part magnitude $\|\mathbf{v}\|$ of absolute per-keyframe quaternions vs.\ inter-frame delta quaternions: deltas concentrate closer to the identity than absolutes, though the shift is modest on this pretrained, not-yet-RDO-fine-tuned checkpoint. \textbf{(b)} Haar approximation-coefficient magnitude with vs.\ without reference-frame subtraction: subtraction shifts the bulk of the distribution toward smaller magnitudes, though a heavy tail from high-motion Gaussians remains in both cases. \textbf{(c)} The effect of companding applied to the reference-subtracted coefficients from (b): the heavy tail is compressed relative to the bulk of near-static coefficients, consistent with the gradient-sensitivity analysis in the main paper. All panels use log-scaled magnitude bins; this is a single representative scene, not averaged across the N3V benchmark.

\begin{table*}[t]
\centering
\caption{%
  Quantitative comparison of TAC-4DGS against the RD4DGS~\cite{lee2025rd4dgs} baseline on N3V~\cite{li2022neural3dvideosynthesis}.
  We report PSNR, SSIM, LPIPS, bitstream size (MB), and relative size
  reduction (\%). $\Delta$ columns show the difference to the RD4DGS baseline.
  TAC-4DGS achieves \textbf{41.9\%} average bitstream reduction with
  $-$0.31\,dB average PSNR change.
}
\label{tab:main_results}
\setlength{\tabcolsep}{4pt}
\small
\begin{tabular}{@{}l c rr r rr rr rr@{}}
\toprule
\multirow{2}{*}{Scene} & \multirow{2}{*}{Level} &
  \multicolumn{2}{c}{Size (MB)} & Save &
  \multicolumn{2}{c}{PSNR (dB)} &
  \multicolumn{2}{c}{SSIM} &
  \multicolumn{2}{c}{LPIPS} \\
\cmidrule(lr){3-4} \cmidrule(lr){6-7} \cmidrule(lr){8-9} \cmidrule(lr){10-11}
& & Base & Ours & (\%) & Ours & $\Delta$ & Ours & $\Delta$ & Ours & $\Delta$ \\
\midrule

\multirow{4}{*}{\texttt{coffee\_martini}}
 & 1 &  2.41 &  1.48 & 38.8 & 25.84 & $-$0.27 & .8751 & $-$.0040 & .1398 & +.0078 \\
 & 2 &  4.44 &  2.59 & 41.6 & 26.36 & $-$0.53 & .8882 & $-$.0044 & .1167 & +.0064 \\
 & 4 &  9.33 &  5.23 & 43.9 & 27.11 & $-$0.25 & .8978 & $-$.0043 & .1021 & +.0086 \\
 & 6 & 19.80 & 10.36 & 47.7 & 27.74 & $-$0.23 & .9039 & $-$.0052 & .0933 & +.0101 \\
\midrule

\multirow{4}{*}{\texttt{cook\_spinach}}
 & 1 &  1.40 &  0.86 & 39.0 & 28.05 & $-$0.32 & .9085 & $-$.0010 & .1215 & +.0034 \\
 & 2 &  2.50 &  1.47 & 41.3 & 29.23 & +0.06  & .9217 & $-$.0003 & .0993 & +.0052 \\
 & 4 &  5.40 &  3.01 & 44.1 & 29.73 & $-$0.32 & .9317 & $-$.0025 & .0807 & +.0080 \\
 & 6 & 12.41 &  6.47 & 47.8 & 30.33 & $-$0.54 & .9390 & $-$.0045 & .0715 & +.0102 \\
\midrule

\multirow{4}{*}{\texttt{cut\_roasted\_beef}}
 & 1 &  1.38 &  0.85 & 38.5 & 27.75 & $-$0.17 & .9045 & $-$.0015 & .1275 & +.0049 \\
 & 2 &  2.47 &  1.46 & 41.2 & 28.61 & $-$0.25 & .9178 & $-$.0007 & .1029 & +.0045 \\
 & 4 &  5.40 &  2.99 & 44.7 & 29.26 & $-$0.49 & .9297 & $-$.0028 & .0844 & +.0086 \\
 & 6 & 12.42 &  6.52 & 47.5 & 30.09 & $-$0.46 & .9374 & $-$.0055 & .0747 & +.0128 \\
\midrule

\multirow{4}{*}{\texttt{flame\_salmon}}
 & 1 &  1.93 &  1.22 & 36.6 & 25.28 & +0.16  & .8725 & +.0009  & .1414 & +.0015 \\
 & 2 &  3.50 &  2.16 & 38.3 & 25.95 & +0.34  & .8877 & +.0003  & .1133 & +.0050 \\
 & 4 &  7.49 &  4.46 & 40.4 & 26.36 & +0.11  & .8965 & $-$.0030 & .0977 & +.0070 \\
 & 6 & 16.82 &  9.27 & 44.9 & 27.03 & $-$0.20 & .9043 & $-$.0045 & .0907 & +.0110 \\
\midrule

\multirow{4}{*}{\texttt{flame\_steak}}
 & 1 &  1.19 &  0.75 & 37.3 & 27.81 & $-$0.59 & .9158 & $-$.0012 & .1218 & +.0039 \\
 & 2 &  2.10 &  1.28 & 39.2 & 29.07 & $-$0.41 & .9301 & $-$.0011 & .0943 & +.0062 \\
 & 4 &  4.60 &  2.64 & 42.6 & 29.87 & $-$0.58 & .9409 & $-$.0020 & .0741 & +.0086 \\
 & 6 & 10.88 &  5.85 & 46.3 & 30.59 & $-$0.83 & .9483 & $-$.0031 & .0646 & +.0111 \\
\midrule

\multirow{4}{*}{\texttt{sear\_steak}}
 & 1 &  1.24 &  0.78 & 37.1 & 28.88 & +0.15  & .9178 & +.0012  & .1185 & +.0054 \\
 & 2 &  2.16 &  1.32 & 38.8 & 29.89 & $-$0.19 & .9305 & $-$.0018 & .0941 & +.0074 \\
 & 4 &  4.66 &  2.69 & 42.2 & 29.75 & $-$1.21 & .9388 & $-$.0052 & .0758 & +.0117 \\
 & 6 & 10.88 &  5.93 & 45.5 & 31.87 & $-$0.41 & .9485 & $-$.0049 & .0616 & +.0131 \\

\midrule
\multicolumn{2}{@{}l}{\textbf{Average}} &
  & & \textbf{41.9} & & $\mathbf{-0.31}$ & & $\mathbf{-0.0025}$ & & $\mathbf{+0.0076}$ \\
\bottomrule
\end{tabular}
\end{table*}

\begin{table*}[t]
\centering
\caption{%
  Quantitative comparison of TAC-4DGS against the RD4DGS~\cite{lee2025rd4dgs} baseline on Technicolor~\cite{8014955}.
  We report PSNR (dB), SSIM, LPIPS, bitstream size (MB), and relative size
  reduction (\%). $\Delta$ columns show the difference to the RD4DGS baseline.
  TAC-4DGS achieves \textbf{52.5\%} average bitstream reduction with
  \textbf{+0.86\,dB} average PSNR change (\textbf{33.8\%} average bitstream reduction with
  \textbf{+0.40\,dB} average PSNR change when excluding the failure cases \textit{Fabien} and \textit{Painter}.)
}
\label{tab:technicolor_results}
\setlength{\tabcolsep}{4pt}
\small
\begin{tabular}{@{}l c rr r rr rr rr@{}}
\toprule
\multirow{2}{*}{Scene} & \multirow{2}{*}{Level} &
  \multicolumn{2}{c}{Size (MB)} & Save &
  \multicolumn{2}{c}{PSNR (dB)} &
  \multicolumn{2}{c}{SSIM} &
  \multicolumn{2}{c}{LPIPS} \\
\cmidrule(lr){3-4} \cmidrule(lr){6-7} \cmidrule(lr){8-9} \cmidrule(lr){10-11}
& & Base & Ours & (\%) & Ours & $\Delta$ & Ours & $\Delta$ & Ours & $\Delta$ \\
\midrule

\multirow{4}{*}{\texttt{birthday}}
 & 1 &  2.70 &  1.99 & 26.5 & 28.91 &   +0.46 & .9025 &   +.0321 & .0683 & $-$.0600 \\
 & 2 &  4.75 &  3.34 & 29.7 & 30.12 &   +0.10 & .9266 &   +.0249 & .0456 & $-$.0418 \\
 & 4 &  9.96 &  6.67 & 33.0 & 31.37 &   +0.36 & .9470 &   +.0242 & .0296 & $-$.0313 \\
 & 6 & 18.87 & 12.12 & 35.8 & 31.72 &   +0.48 & .9525 &   +.0232 & .0254 & $-$.0266 \\
\midrule

\multirow{4}{*}{\texttt{theater}}
 & 1 &  2.47 &  2.14 & 13.2 & 28.78 & $-$0.11 & .8893 &   +.0533 & .1006 & $-$.1173 \\
 & 2 &  4.52 &  3.38 & 25.3 & 29.28 & $-$0.44 & .9033 &   +.0479 & .0845 & $-$.0989 \\
 & 4 &  9.40 &  5.75 & 38.8 & 29.47 & $-$0.48 & .9082 &   +.0419 & .0765 & $-$.0811 \\
 & 6 & 17.08 &  9.39 & 45.0 & 29.46 & $-$0.54 & .9078 &   +.0409 & .0745 & $-$.0756 \\
\midrule

\multirow{4}{*}{\texttt{train}}
 & 1 &  1.83 &  1.17 & 36.2 & 26.55 &   +1.70 & .7992 &   +.0986 & .1886 & $-$.1354 \\
 & 2 &  3.48 &  2.02 & 42.0 & 28.31 &   +1.24 & .8743 &   +.0792 & .0984 & $-$.1178 \\
 & 4 &  7.71 &  4.46 & 42.2 & 30.67 &   +1.28 & .9284 &   +.0546 & .0441 & $-$.0736 \\
 & 6 & 16.44 & 10.25 & 37.6 & 31.29 &   +0.71 & .9428 &   +.0391 & .0311 & $-$.0509 \\
\midrule
\midrule

\multirow{4}{*}{\texttt{fabien}}
 & 1 &  1.56 &  0.58 & 62.7 & 20.71 & $-$12.16 & .8135 & $-$.0467 & .2550 &   +.0487 \\
 & 2 &  2.55 &  0.80 & 68.5 & 21.01 & $-$12.26 & .8198 & $-$.0486 & .2456 &   +.0601 \\
 & 4 &  4.80 &  1.26 & 73.8 & 20.44 & $-$13.43 & .8225 & $-$.0538 & .2411 &   +.0744 \\
 & 6 &  9.05 &  1.96 & 78.3 & 20.71 & $-$13.22 & .8227 & $-$.0561 & .2415 &   +.0839 \\
\midrule

\multirow{4}{*}{\texttt{painter}}
 & 1 & 26.41 &  0.72 & 97.3 & 31.12 &  +12.82 & .8882 &   +.2747 & .1247 & $-$.3069 \\
 & 2 & 26.45 &  1.17 & 95.6 & 33.24 &  +15.00 & .9217 &   +.3097 & .0751 & $-$.3535 \\
 & 4 & 26.41 &  2.47 & 90.6 & 35.58 &  +17.31 & .9521 &   +.3379 & .0371 & $-$.3983 \\
 & 6 & 26.41 &  5.81 & 78.0 & 36.80 &  +18.44 & .9623 &   +.3487 & .0266 & $-$.4038 \\
\midrule
\midrule

\multicolumn{2}{@{}l}{\textbf{Average}} & & & \textbf{52.5 (33.8)} & & $\mathbf{+0.86} \ (+0.40)$ & & $\mathbf{+.0813} \ (+.0441)$ & & $\mathbf{-.1053} \ (-.0759)$ \\
\bottomrule
\end{tabular}
\end{table*}

\begin{table*}[t]
\centering
\caption{%
  Comparison with state-of-the-art methods on the N3V dataset~\cite{li2022neural3dvideosynthesis}.
  Methods are grouped by approach type. ``Size'' is the total compressed
  model for 300 frames unless noted.
  $\ddagger$: uses $1024 \times 768$ resolution (not directly comparable).
  $*$: per-frame streaming bitrate (total $= \text{size} \times 300$).
  TAC-4DGS results shown at two operating levels (L1 \& L6).
}
\label{tab:comparison}
\setlength{\tabcolsep}{3.5pt}
\small
\begin{tabular}{@{}l l rrr r l@{}}
\toprule
Method & Venue & PSNR$\uparrow$ & SSIM$\uparrow$ & LPIPS$\downarrow$ & Size & Approach \\
\midrule
\multicolumn{7}{@{}l}{\textit{Uncompressed representations}} \\[2pt]
Ex4DGS~\cite{lee2024ex4dgs}           & NeurIPS'24   & 29.66 & 0.928 & 0.065 & 115 MB      & Explicit keyframe 4DGS \\
4DGaussians~\cite{yang2023gs4d} & ICLR'24      & 28.63 & ---   & ---   & 34 MB       & Compact 4D Gaussians \\
4DGS~\cite{Wu_2024_CVPR}            & CVPR'24      & 31.15 & 0.930 & ---   & $\sim$2 GB  & HexPlane deformation \\[4pt]

\multicolumn{7}{@{}l}{\textit{Representation-level compression (redesign architecture)}} \\[2pt]
MEGA~\cite{Zhang_2025_ICCV}               & ICCV'25      & 31.49 & ---   & ---   & 25.1 MB & DAC + entropy-constrained deformation \\
OMG4~\cite{lee2025optimizedminimal4dgaussian}               & Preprint'25  & 31.98 & 0.955 & 0.047 & 3.4 MB      & Sub-vector quantization on 4DGS \\
Light4GS~\cite{liu2025light4gs}       & TCSVT'25  & ---   & ---   & ---   & 3.8 MB$^\ddagger$ & Significance pruning + context model \\
TED-4DGS~\cite{ho2025ted4dgstemporallyactivatedembeddingbased}        & WACV'26  & 31.63   & 0.969   & 0.061   & 1.73 MB   & Temporal activation + embedding \\
ADC-GS~\cite{ijcai2025p132}            & IJCAI'25     & 31.41   & 0.972   & 0.066   & 4.04 MB   & Anchor-based + entropy model \\[4pt]

\multicolumn{7}{@{}l}{\textit{Streaming / per-frame methods}} \\[2pt]
4DGC~\cite{Hu_2025_CVPR}               & CVPR'25      & 31.58 & 0.943 & ---   & 0.5 MB$^*$  & Motion grid + entropy model \\
HiCoM~\cite{hicom2024}             & NeurIPS'24   & 31.17 & 0.939 & ---   & 0.7 MB$^*$  & Hierarchical coherent motion \\
3DGStream~\cite{sun20243dgstream}     & CVPR'24      & 31.23 & 0.940 & ---   & 8.1 MB$^*$  & Per-frame 3DGS updates \\
QUEEN~\cite{girish2024queen}             & ICML'25      & $\sim$31 & ---   & ---  & 0.7 MB$^*$  & Online per-frame residual VQ \\[4pt]

\multicolumn{7}{@{}l}{\textit{Coding-level compression (this work)}} \\[2pt]
RD4DGS~\cite{lee2025rd4dgs} L1        & NeurIPS'25   & 27.44 & 0.908 & 0.116 & 1.59 MB      & ECVQ + wavelet on Ex4DGS \\
RD4DGS~\cite{lee2025rd4dgs} L6        &              & 30.05 & 0.940 & 0.067 & 13.86 MB     & \\
\textbf{TAC-4DGS L1 (ours)}     &              & 27.27 & 0.906 & 0.120 & \textbf{0.99 MB} & Wavelet ECVQ + companding \\
\textbf{TAC-4DGS L6 (ours)}     &              & 29.61 & 0.937 & 0.074 & \textbf{7.4 MB} & + delta rotation + pos.\ delta \\
\bottomrule
\end{tabular}
\end{table*}

\begin{table*}[t]
\centering
\caption{\textbf{Quality ablation across operating levels.} Evaluated on \texttt{coffee\_martini} and \texttt{sear\_steak}. $\Delta$ denotes PSNR difference (dB) relative to uncompressed RD4DGS baseline. Each row removes one conditioning component while keeping bitstream size constant ($<$ 1\% variation), isolating quality effects.}
\label{tab:ablation_quality}
\setlength{\tabcolsep}{3.5pt}
\small
\begin{tabular}{@{}l c rr rr@{}}
\toprule
\multirow{2}{*}{\textbf{Configuration}} & \multirow{2}{*}{\textbf{Level}} &
  \multicolumn{2}{c}{\begin{tabular}{@{}c@{}}Coffee\\Martini\end{tabular}} &
  \multicolumn{2}{c}{\begin{tabular}{@{}c@{}}Sear\\Steak\end{tabular}} \\
\cmidrule(lr){3-4} \cmidrule(lr){5-6}
& & PSNR & $\Delta$ & PSNR & $\Delta$ \\
\midrule
\multirow{4}{*}{RD4DGS Baseline~\cite{lee2025rd4dgs}}
 & 1 & 26.11 &   - & 28.73 &   - \\
 & 2 & 26.89 &   - & 30.07 &   - \\
 & 4 & 27.36 &   - & 30.96 &   - \\
 & 6 & 27.98 &   - & 32.28 &   - \\
\midrule
\multirow{4}{*}{ECVQ Only (Unconditioned)}
 & 1 & 25.80 & $-$0.31 & 28.82 & $+$0.09 \\
 & 2 & 26.35 & $-$0.54 & 29.73 & $-$0.34 \\
 & 4 & 27.29 & $-$0.07 & 29.37 & $-$1.59 \\
 & 6 & 27.76 & $-$0.22 & 30.00 & $-$2.28 \\
\midrule
\multirow{4}{*}{w/o Delta Rotation}
 & 1 & 25.31 & $-$0.80 & 28.88 & $+$0.15 \\
 & 2 & 26.71 & $-$0.18 & 29.85 & $-$0.22 \\
 & 4 & 26.91 & $-$0.45 & 29.12 & $-$1.84 \\
 & 6 & 27.28 & $-$0.69 & 31.57 & $-$0.71 \\
\midrule
\multirow{4}{*}{w/o Position Delta}
 & 1 & 25.37 & $-$0.74 & 28.66 & $-$0.08 \\
 & 2 & 26.24 & $-$0.65 & 29.88 & $-$0.19 \\
 & 4 & 26.94 & $-$0.42 & 29.71 & $-$1.25 \\
 & 6 & 27.63 & $-$0.34 & 29.77 & $-$2.51 \\
\midrule
\multirow{4}{*}{w/o Companding}
 & 1 & 25.86 & $-$0.25 & 28.54 & $-$0.19 \\
 & 2 & 26.39 & $-$0.49 & 29.83 & $-$0.24 \\
 & 4 & 26.86 & $-$0.50 & 29.61 & $-$1.35 \\
 & 6 & 27.70 & $-$0.27 & 31.76 & $-$0.52 \\
\midrule
\multirow{4}{*}{\textbf{Full TAC-4DGS (Ours)}}
 & 1 & 25.84 & $-$0.27 & 28.88 & $+$0.15 \\
 & 2 & 26.36 & $-$0.53 & 29.89 & $-$0.19 \\
 & 4 & 27.11 & $-$0.25 & 29.75 & $-$1.21 \\
 & 6 & 27.74 & $-$0.23 & 31.87 & $-$0.41 \\
\bottomrule
\end{tabular}
\end{table*}

\section{Rate-Distortion Performance for Each Scene}
\label{sec:suppl_rd}

\begin{figure*}
    \centering
    \includegraphics[width=\textwidth]{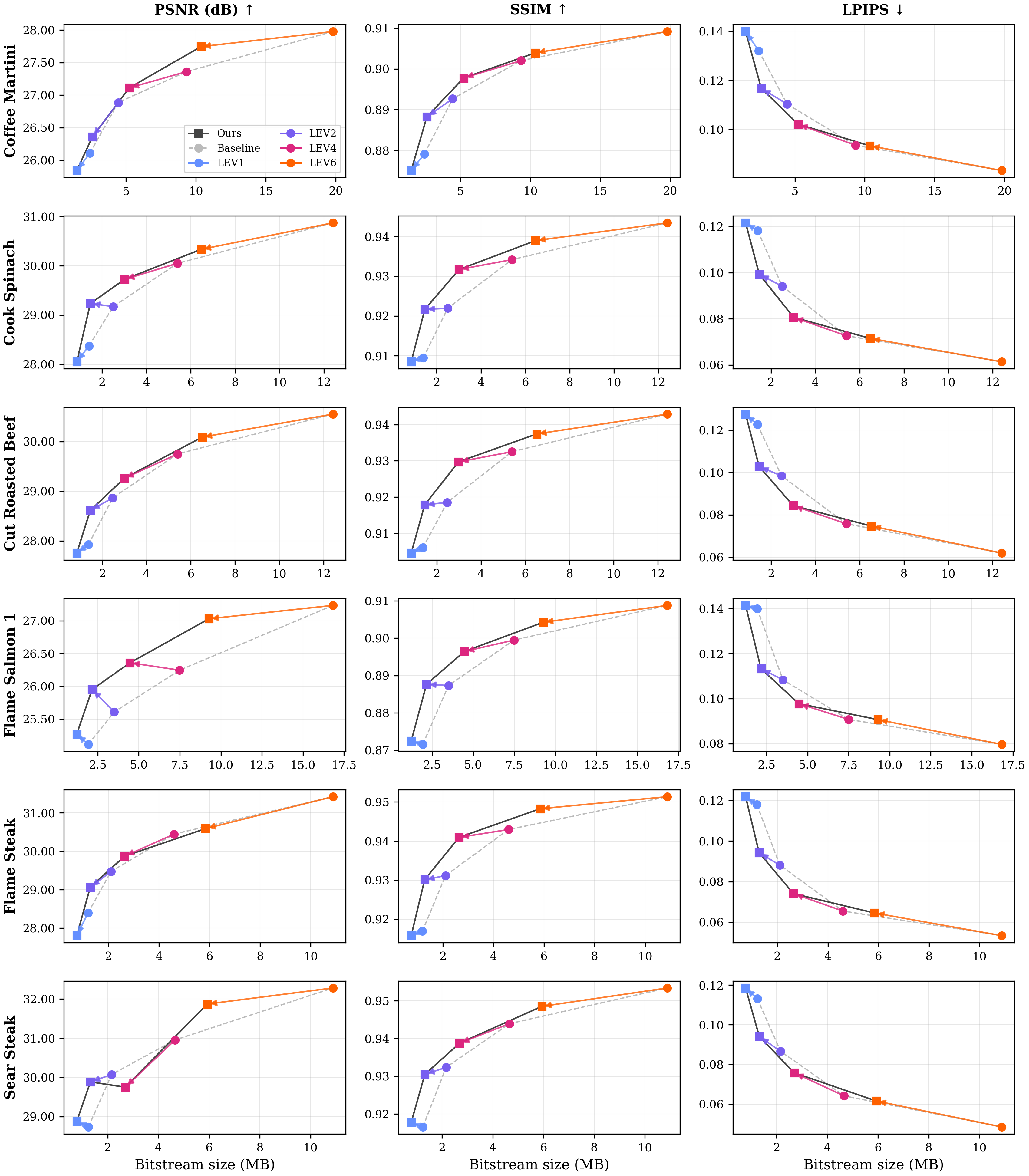}
    \caption{\textbf{RD Curves N3V.} Per-scene rate-distortion curves across PSNR, SSIM, and LPIPS. TAC-4DGS consistently shifts curves leftward, with the largest savings at higher rate points where trajectory data dominates the bitstream.}
    \label{fig:suppl_rd_n3v}
\end{figure*}

\begin{figure*}
    \centering
    \includegraphics[width=\textwidth]{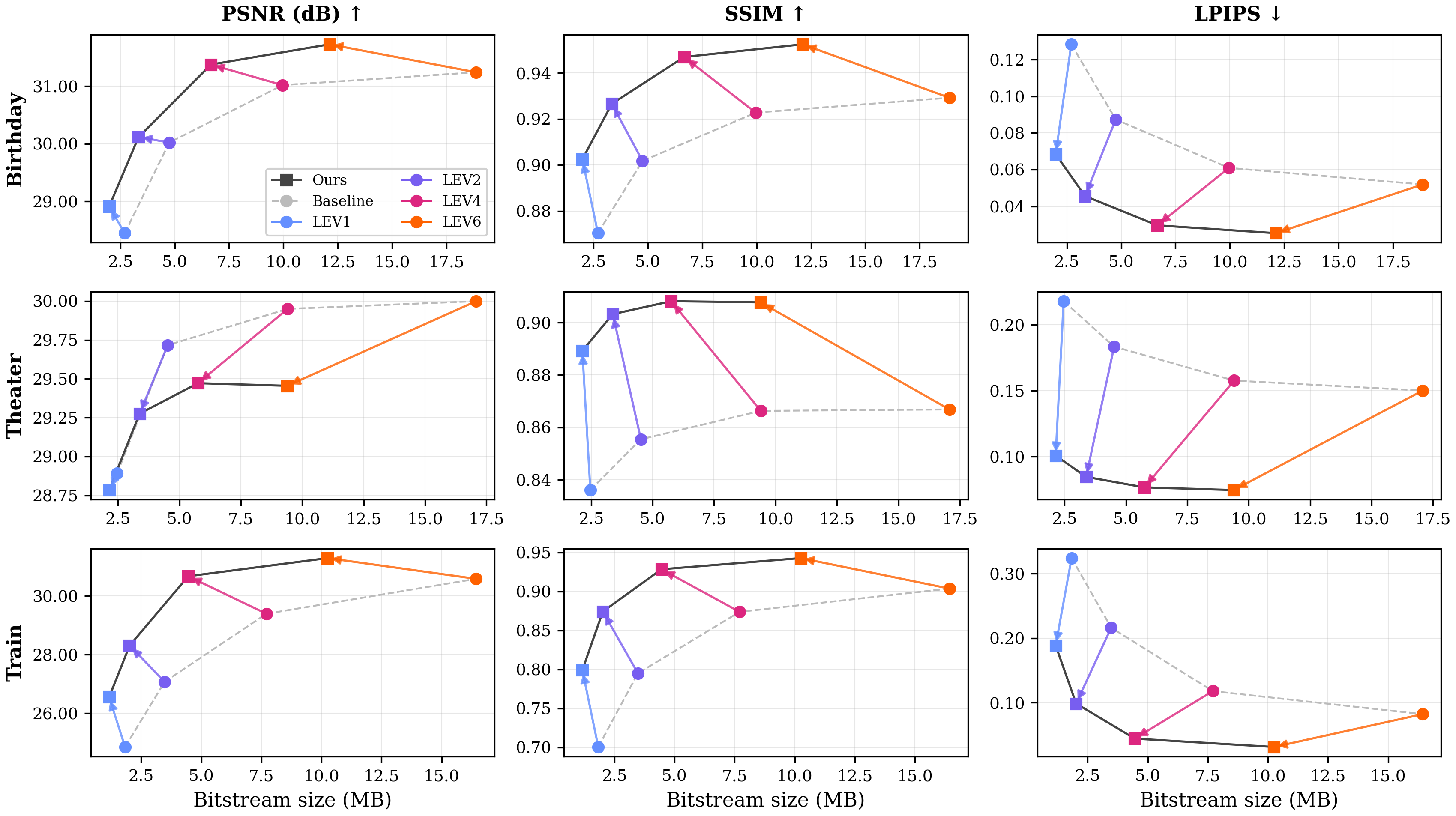}
    \caption{\textbf{RD Curves Technicolor.} Per-scene rate-distortion curves across PSNR, SSIM, and LPIPS. TAC-4DGS consistently shifts curves leftward, with the largest savings at higher rate points where trajectory data dominates the bitstream.}
    \label{fig:suppl_rd_technicolor}
\end{figure*}

\cref{fig:suppl_rd_n3v,fig:suppl_rd_technicolor} show per-scene rate-distortion curves for the N3V~\cite{li2022neural3dvideosynthesis} and Technicolor~\cite{8014955} datasets, respectively. Each plot compares the RD4DGS~\cite{lee2025rd4dgs} baseline (levels 1-6) against ours, TAC-4DGS, at the same four operating levels (1, 2, 4, 6). TAC-4DGS consistently shifts the RD curve to the left across all N3V scenes, achieving almost the same visual quality at lower bitrates. The shift is most prominent at higher rate points (levels 4 and 6), where the baseline allocates more bits to trajectory data and TAC-4DGS's wavelet ECVQ captures proportionally more redundancy. ON Technicolor, the scenes show a similar leftward shift but this time at higher visual fidelity. The \texttt{Train} scene is particularly notable as TAC-4DGS achieves up to $+1.70$\, dB PSNR improvement over the baseline at level 1 suggesting that the reduced model complexity from compression can improve view synthesis quality by reducing overfitting. This is consistent with the reported observations in the RD4DGs paper itself.

\begin{figure*}
    \centering
    \includegraphics[width=\textwidth, height=0.2\textheight]{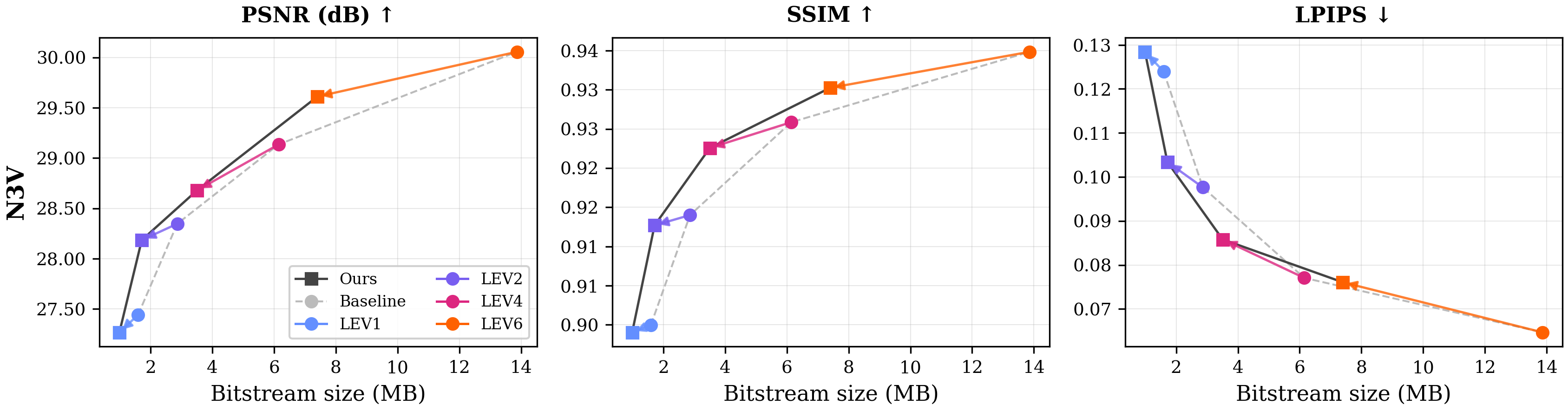}
    \caption{\textbf{Rate-Distortion Curves on N3V~\cite{li2022neural3dvideosynthesis}}. TAC-4DGS consistently shifts rate-distortion boundaries to lower bitrates while maintaining or only slightly decreasing rendering fidelity across all operating levels.}
    \label{fig:rd_n3v}
\end{figure*}

\begin{figure*}
    \centering
    \includegraphics[width=\textwidth, height=0.2\textheight]{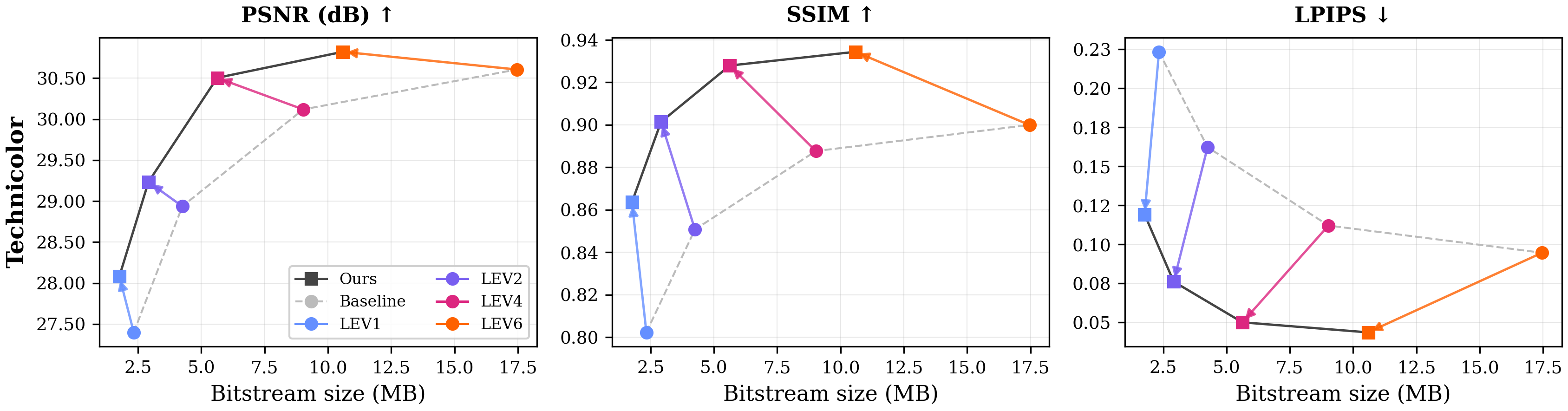}
    \caption{\textbf{Rate-Distortion Curves on Technicolor~\cite{8014955}}. TAC-4DGS consistently shifts rate-distortion boundaries to lower bitrates while maintaining or exceeding rendering fidelity across all operating levels.}
    \label{fig:rd_technicolor}
\end{figure*}

\section{Bitstream Composition Analysis}
\label{sec:suppl_bitstream}

To provide complete transparency into the origin of our compression gains, this section provides an itemized breakdown of bitstream components across operating levels ($L1$ through $L6$) for both the N3V~\cite{li2022neural3dvideosynthesis} and Technicolor~\cite{8014955} datasets.

\paragraph{Bitstream Structure and Savings Distribution}
\cref{tab:supp_breakdown_n3v} and \cref{tab:supp_breakdown_technicolor} detail the per-component bitstream distribution in kilobytes (KB) comparing TAC-4DGS against the RD4DGS~\cite{lee2025rd4dgs} baseline:
\begin{itemize}
    \item \textbf{Wavelet Approximation Elimination (\texttt{WvApprox}):} RD4DGS relies heavily on discrete wavelet transform (DWT) approximations to model temporal trajectories, requiring a dedicated \texttt{WvApprox} component that accounts for nearly 30\% to 40\% of its total bitstream.  TAC-4DGS completely eliminates the need for explicit wavelet approximation frames (\texttt{WvApprox} = 0 KB).
    \item \textbf{Compact Delta and Reference Encoding:} Instead of storing dense, unconditioned spatial and temporal updates, TAC-4DGS introduces dedicated residual terms (\texttt{PosRef}, \texttt{RotRef}, and \texttt{RotBud}). Despite introducing these lightweight additional fields, the combined overhead of our refined position (\texttt{PosS}, \texttt{PosD}, \texttt{PosRef}) and rotation fields (\texttt{RotRef}, \texttt{RotBud}) remains substantially lower than the baseline's uncompressed position vectors.
    \item \textbf{Sorting and Opacity Efficiency (\texttt{Sort}, \texttt{Opac}):} Thanks to improved primitive pruning and structured codebook quantization (\texttt{CB}, \texttt{Idx}), the storage overhead for sorting keys (\texttt{Sort}) and opacity parameters (\texttt{Opac}) is reduced by over 50\% on average compared to RD4DGS across all quality levels.
\end{itemize}

On N3V, TAC-4DGS achieves bitstream savings ranging from 36.6\% up to 47.8\% across all scenes. On Technicolor, bitstream reductions scale up to 45.0\% on dynamic scenes like \texttt{Theater}, maintaining compact total file sizes under high-quality constraints.

\begin{table*}[p]
\centering
\caption{%
  Per-scene bitstream component breakdown for N3V~\cite{li2022neural3dvideosynthesis}. All sizes in KB. ``$-$'' indicates the file does not exist for that method. Primary savings originate from eliminating the WvApprox component (30–40\% of baseline bitstream), partially offset by lightweight PosRef, RotRef, and RotBud fields.
}
\label{tab:supp_breakdown_n3v}
\setlength{\tabcolsep}{2.5pt}
\scriptsize

\vspace{4pt}
\textbf{\texttt{coffee\_martini}}
\vspace{2pt}

\begin{tabular}{@{}c l r r r r r r r r r r r r r r@{}}
\toprule
Lev & Method & Idx & WvApprox & CB & Logits & PosS & PosD & PosRef & RotRef & RotBud & Sort & Opac & Meta & Total & Save\% \\
\midrule
\multirow{2}{*}{1} & RD4DGS & 554 & 707 & 272 & 88 & 224 & 224 & -- & -- & -- & 351 & 53 & -- & 2471 & ref \\
 & TAC-4DGS & 588 & -- & 259 & 86 & 212 & 167 & 31 & 46 & 6 & 70 & 46 & -- & 1511 & 38.8\% \\
\cmidrule(lr){2-16}
\multirow{2}{*}{2} & RD4DGS & 1104 & 1385 & 324 & 96 & 431 & 431 & -- & -- & -- & 677 & 103 & -- & 4551 & ref \\
 & TAC-4DGS & 1142 & -- & 316 & 94 & 404 & 318 & 60 & 89 & 11 & 135 & 89 & -- & 2657 & 41.6\% \\
\cmidrule(lr){2-16}
\multirow{2}{*}{4} & RD4DGS & 2382 & 3021 & 556 & 110 & 911 & 911 & -- & -- & -- & 1438 & 224 & -- & 9553 & ref \\
 & TAC-4DGS & 2397 & -- & 553 & 110 & 837 & 658 & 124 & 183 & 23 & 287 & 183 & -- & 5355 & 43.9\% \\
\cmidrule(lr){2-16}
\multirow{2}{*}{6} & RD4DGS & 5444 & 7189 & 966 & 140 & 1640 & 1640 & -- & -- & -- & 2720 & 533 & -- & 20272 & ref \\
 & TAC-4DGS & 5141 & -- & 963 & 141 & 1479 & 1166 & 273 & 403 & 51 & 588 & 403 & -- & 10607 & 47.7\% \\
\bottomrule
\end{tabular}

\vspace{4pt}
\textbf{\texttt{cook\_spinach}}
\vspace{2pt}

\begin{tabular}{@{}c l r r r r r r r r r r r r r r@{}}
\toprule
Lev & Method & Idx & WvApprox & CB & Logits & PosS & PosD & PosRef & RotRef & RotBud & Sort & Opac & Meta & Total & Save\% \\
\midrule
\multirow{2}{*}{1} & RD4DGS & 308 & 439 & 232 & 76 & 95 & 95 & -- & -- & -- & 159 & 33 & -- & 1436 & ref \\
 & TAC-4DGS & 317 & -- & 214 & 72 & 90 & 72 & 19 & 28 & 4 & 32 & 28 & -- & 876 & 39.0\% \\
\cmidrule(lr){2-16}
\multirow{2}{*}{2} & RD4DGS & 605 & 865 & 274 & 87 & 181 & 181 & -- & -- & -- & 305 & 64 & -- & 2563 & ref \\
 & TAC-4DGS & 636 & -- & 259 & 84 & 170 & 137 & 38 & 56 & 7 & 62 & 56 & -- & 1505 & 41.3\% \\
\cmidrule(lr){2-16}
\multirow{2}{*}{4} & RD4DGS & 1406 & 1998 & 393 & 100 & 400 & 400 & -- & -- & -- & 681 & 148 & -- & 5526 & ref \\
 & TAC-4DGS & 1448 & -- & 388 & 99 & 370 & 297 & 84 & 124 & 16 & 137 & 124 & -- & 3087 & 44.1\% \\
\cmidrule(lr){2-16}
\multirow{2}{*}{6} & RD4DGS & 3419 & 4873 & 836 & 130 & 817 & 817 & -- & -- & -- & 1450 & 361 & -- & 12703 & ref \\
 & TAC-4DGS & 3253 & -- & 828 & 130 & 734 & 589 & 190 & 280 & 35 & 306 & 280 & -- & 6625 & 47.8\% \\
\bottomrule
\end{tabular}

\vspace{4pt}
\textbf{\texttt{cut\_roasted\_beef}}
\vspace{2pt}

\begin{tabular}{@{}c l r r r r r r r r r r r r r r@{}}
\toprule
Lev & Method & Idx & WvApprox & CB & Logits & PosS & PosD & PosRef & RotRef & RotBud & Sort & Opac & Meta & Total & Save\% \\
\midrule
\multirow{2}{*}{1} & RD4DGS & 303 & 435 & 228 & 74 & 92 & 92 & -- & -- & -- & 154 & 32 & -- & 1409 & ref \\
 & TAC-4DGS & 317 & -- & 210 & 71 & 89 & 71 & 19 & 28 & 4 & 32 & 28 & -- & 867 & 38.5\% \\
\cmidrule(lr){2-16}
\multirow{2}{*}{2} & RD4DGS & 595 & 864 & 271 & 85 & 177 & 177 & -- & -- & -- & 299 & 64 & -- & 2533 & ref \\
 & TAC-4DGS & 631 & -- & 257 & 83 & 168 & 135 & 38 & 56 & 7 & 61 & 56 & -- & 1490 & 41.2\% \\
\cmidrule(lr){2-16}
\multirow{2}{*}{4} & RD4DGS & 1419 & 2016 & 397 & 99 & 391 & 391 & -- & -- & -- & 671 & 150 & -- & 5533 & ref \\
 & TAC-4DGS & 1434 & -- & 393 & 98 & 364 & 292 & 83 & 123 & 16 & 135 & 123 & -- & 3062 & 44.7\% \\
\cmidrule(lr){2-16}
\multirow{2}{*}{6} & RD4DGS & 3404 & 4948 & 833 & 129 & 801 & 801 & -- & -- & -- & 1435 & 367 & -- & 12718 & ref \\
 & TAC-4DGS & 3315 & -- & 820 & 129 & 726 & 582 & 191 & 285 & 36 & 305 & 285 & -- & 6673 & 47.5\% \\
\bottomrule
\end{tabular}

\vspace{4pt}
\textbf{\texttt{flame\_salmon\_1}}
\vspace{2pt}

\begin{tabular}{@{}c l r r r r r r r r r r r r r r@{}}
\toprule
Lev & Method & Idx & WvApprox & CB & Logits & PosS & PosD & PosRef & RotRef & RotBud & Sort & Opac & Meta & Total & Save\% \\
\midrule
\multirow{2}{*}{1} & RD4DGS & 421 & 525 & 261 & 85 & 181 & 181 & -- & -- & -- & 280 & 39 & -- & 1974 & ref \\
 & TAC-4DGS & 459 & -- & 250 & 84 & 170 & 134 & 24 & 35 & 5 & 56 & 35 & -- & 1252 & 36.6\% \\
\cmidrule(lr){2-16}
\multirow{2}{*}{2} & RD4DGS & 825 & 1017 & 308 & 94 & 356 & 356 & -- & -- & -- & 550 & 76 & -- & 3581 & ref \\
 & TAC-4DGS & 915 & -- & 299 & 93 & 334 & 264 & 47 & 69 & 9 & 111 & 69 & -- & 2209 & 38.3\% \\
\cmidrule(lr){2-16}
\multirow{2}{*}{4} & RD4DGS & 1833 & 2301 & 498 & 107 & 776 & 776 & -- & -- & -- & 1206 & 171 & -- & 7668 & ref \\
 & TAC-4DGS & 2020 & -- & 499 & 107 & 717 & 564 & 102 & 150 & 19 & 244 & 150 & -- & 4572 & 40.4\% \\
\cmidrule(lr){2-16}
\multirow{2}{*}{6} & RD4DGS & 4527 & 5972 & 946 & 138 & 1428 & 1428 & -- & -- & -- & 2346 & 443 & -- & 17227 & ref \\
 & TAC-4DGS & 4596 & -- & 943 & 139 & 1290 & 1017 & 242 & 358 & 45 & 508 & 358 & -- & 9497 & 44.9\% \\
\bottomrule
\end{tabular}

\vspace{4pt}
\textbf{\texttt{flame\_steak}}
\vspace{2pt}

\begin{tabular}{@{}c l r r r r r r r r r r r r r r@{}}
\toprule
Lev & Method & Idx & WvApprox & CB & Logits & PosS & PosD & PosRef & RotRef & RotBud & Sort & Opac & Meta & Total & Save\% \\
\midrule
\multirow{2}{*}{1} & RD4DGS & 247 & 343 & 221 & 72 & 85 & 85 & -- & -- & -- & 139 & 26 & -- & 1218 & ref \\
 & TAC-4DGS & 262 & -- & 201 & 68 & 78 & 63 & 15 & 22 & 3 & 28 & 22 & -- & 763 & 37.3\% \\
\cmidrule(lr){2-16}
\multirow{2}{*}{2} & RD4DGS & 489 & 678 & 266 & 84 & 160 & 160 & -- & -- & -- & 264 & 50 & -- & 2152 & ref \\
 & TAC-4DGS & 529 & -- & 250 & 81 & 147 & 120 & 31 & 46 & 6 & 54 & 46 & -- & 1309 & 39.2\% \\
\cmidrule(lr){2-16}
\multirow{2}{*}{4} & RD4DGS & 1158 & 1630 & 376 & 97 & 361 & 361 & -- & -- & -- & 602 & 121 & -- & 4706 & ref \\
 & TAC-4DGS & 1230 & -- & 368 & 96 & 327 & 264 & 71 & 105 & 13 & 121 & 105 & -- & 2700 & 42.6\% \\
\cmidrule(lr){2-16}
\multirow{2}{*}{6} & RD4DGS & 2898 & 4140 & 812 & 127 & 765 & 765 & -- & -- & -- & 1327 & 307 & -- & 11140 & ref \\
 & TAC-4DGS & 2867 & -- & 804 & 127 & 678 & 548 & 163 & 242 & 30 & 287 & 242 & -- & 5987 & 46.3\% \\
\bottomrule
\end{tabular}

\vspace{4pt}
\textbf{\texttt{sear\_steak}}
\vspace{2pt}

\begin{tabular}{@{}c l r r r r r r r r r r r r r r@{}}
\toprule
Lev & Method & Idx & WvApprox & CB & Logits & PosS & PosD & PosRef & RotRef & RotBud & Sort & Opac & Meta & Total & Save\% \\
\midrule
\multirow{2}{*}{1} & RD4DGS & 259 & 352 & 223 & 73 & 93 & 93 & -- & -- & -- & 151 & 26 & -- & 1271 & ref \\
 & TAC-4DGS & 279 & -- & 204 & 69 & 83 & 68 & 16 & 24 & 3 & 30 & 24 & -- & 799 & 37.1\% \\
\cmidrule(lr){2-16}
\multirow{2}{*}{2} & RD4DGS & 501 & 689 & 262 & 84 & 171 & 171 & -- & -- & -- & 279 & 51 & -- & 2208 & ref \\
 & TAC-4DGS & 555 & -- & 248 & 81 & 155 & 126 & 32 & 47 & 6 & 56 & 47 & -- & 1351 & 38.8\% \\
\cmidrule(lr){2-16}
\multirow{2}{*}{4} & RD4DGS & 1180 & 1617 & 379 & 97 & 377 & 377 & -- & -- & -- & 623 & 120 & -- & 4771 & ref \\
 & TAC-4DGS & 1257 & -- & 369 & 96 & 339 & 274 & 72 & 106 & 13 & 124 & 106 & -- & 2757 & 42.2\% \\
\cmidrule(lr){2-16}
\multirow{2}{*}{6} & RD4DGS & 2895 & 4087 & 810 & 127 & 785 & 785 & -- & -- & -- & 1350 & 303 & -- & 11142 & ref \\
 & TAC-4DGS & 2907 & -- & 806 & 127 & 696 & 562 & 166 & 245 & 31 & 287 & 245 & -- & 6073 & 45.5\% \\
\bottomrule
\end{tabular}

\end{table*}

\begin{table*}[p]
\centering
\caption{%
  Per-scene bitstream component breakdown on Technicolor~\cite{8014955}. All sizes in KB. ``$-$'' indicates the file does not exist for that method. Primary savings originate from eliminating the WvApprox component (30–40%
}
\label{tab:supp_breakdown_technicolor}
\setlength{\tabcolsep}{2.5pt}
\scriptsize

\vspace{4pt}
\textbf{\texttt{Birthday}}
\vspace{2pt}

\begin{tabular}{@{}c l r r r r r r r r r r r r r r@{}}
\toprule
Lev & Method & Idx & WvApprox & CB & Logits & PosS & PosD & PosRef & RotRef & RotBud & Sort & Opac & Meta & Total & Save\% \\
\midrule
\multirow{2}{*}{1} & RD4DGS & 639 & 952 & 247 & 84 & 127 & 127 & -- & -- & -- & 381 & 212 & -- & 2767 & ref \\
 & TAC-4DGS & 762 & -- & 277 & 93 & 240 & 190 & 103 & 153 & 19 & 99 & 97 & -- & 2033 & 26.5\% \\
\cmidrule(lr){2-16}
\multirow{2}{*}{2} & RD4DGS & 1156 & 1720 & 253 & 85 & 266 & 266 & -- & -- & -- & 737 & 382 & -- & 4865 & ref \\
 & TAC-4DGS & 1380 & -- & 288 & 95 & 449 & 354 & 185 & 275 & 35 & 185 & 177 & -- & 3421 & 29.7\% \\
\cmidrule(lr){2-16}
\multirow{2}{*}{4} & RD4DGS & 2465 & 3551 & 292 & 88 & 667 & 667 & -- & -- & -- & 1678 & 789 & -- & 10198 & ref \\
 & TAC-4DGS & 2894 & -- & 348 & 100 & 943 & 741 & 387 & 575 & 72 & 389 & 380 & -- & 6828 & 33.0\% \\
\cmidrule(lr){2-16}
\multirow{2}{*}{6} & RD4DGS & 4645 & 6620 & 725 & 117 & 1282 & 1282 & -- & -- & -- & 3180 & 1471 & -- & 19322 & ref \\
 & TAC-4DGS & 5365 & -- & 766 & 128 & 1513 & 1190 & 743 & 1107 & 139 & 704 & 757 & -- & 12411 & 35.8\% \\
\bottomrule
\end{tabular}

\vspace{4pt}
\textbf{\texttt{Theater}}
\vspace{2pt}

\begin{tabular}{@{}c l r r r r r r r r r r r r r r@{}}
\toprule
Lev & Method & Idx & WvApprox & CB & Logits & PosS & PosD & PosRef & RotRef & RotBud & Sort & Opac & Meta & Total & Save\% \\
\midrule
\multirow{2}{*}{1} & RD4DGS & 545 & 730 & 232 & 77 & 185 & 185 & -- & -- & -- & 409 & 162 & -- & 2525 & ref \\
 & TAC-4DGS & 725 & -- & 275 & 89 & 386 & 304 & 74 & 110 & 14 & 135 & 80 & -- & 2192 & 13.2\% \\
\cmidrule(lr){2-16}
\multirow{2}{*}{2} & RD4DGS & 1033 & 1293 & 262 & 83 & 416 & 416 & -- & -- & -- & 841 & 288 & -- & 4631 & ref \\
 & TAC-4DGS & 1217 & -- & 307 & 92 & 646 & 509 & 123 & 183 & 23 & 226 & 134 & -- & 3461 & 25.3\% \\
\cmidrule(lr){2-16}
\multirow{2}{*}{4} & RD4DGS & 2153 & 2429 & 377 & 90 & 1051 & 1051 & -- & -- & -- & 1940 & 540 & -- & 9630 & ref \\
 & TAC-4DGS & 2163 & -- & 443 & 99 & 1100 & 866 & 219 & 326 & 41 & 395 & 240 & -- & 5892 & 38.8\% \\
\cmidrule(lr){2-16}
\multirow{2}{*}{6} & RD4DGS & 3838 & 4147 & 715 & 111 & 2050 & 2050 & -- & -- & -- & 3655 & 922 & -- & 17488 & ref \\
 & TAC-4DGS & 3726 & -- & 740 & 118 & 1593 & 1259 & 403 & 600 & 75 & 650 & 453 & -- & 9617 & 45.0\% \\
\bottomrule
\end{tabular}

\vspace{4pt}
\textbf{\texttt{Train}}
\vspace{2pt}

\begin{tabular}{@{}c l r r r r r r r r r r r r r r@{}}
\toprule
Lev & Method & Idx & WvApprox & CB & Logits & PosS & PosD & PosRef & RotRef & RotBud & Sort & Opac & Meta & Total & Save\% \\
\midrule
\multirow{2}{*}{1} & RD4DGS & 401 & 571 & 243 & 83 & 96 & 96 & -- & -- & -- & 255 & 127 & -- & 1873 & ref \\
 & TAC-4DGS & 392 & -- & 269 & 90 & 112 & 88 & 53 & 78 & 10 & 48 & 54 & -- & 1194 & 36.2\% \\
\cmidrule(lr){2-16}
\multirow{2}{*}{2} & RD4DGS & 815 & 1106 & 255 & 86 & 242 & 242 & -- & -- & -- & 569 & 246 & -- & 3562 & ref \\
 & TAC-4DGS & 769 & -- & 286 & 95 & 253 & 198 & 97 & 144 & 18 & 103 & 103 & -- & 2067 & 42.0\% \\
\cmidrule(lr){2-16}
\multirow{2}{*}{4} & RD4DGS & 1854 & 2317 & 305 & 90 & 689 & 689 & -- & -- & -- & 1434 & 515 & -- & 7893 & ref \\
 & TAC-4DGS & 1820 & -- & 347 & 100 & 678 & 537 & 216 & 322 & 40 & 265 & 240 & -- & 4564 & 42.2\% \\
\cmidrule(lr){2-16}
\multirow{2}{*}{6} & RD4DGS & 3821 & 4667 & 763 & 120 & 1616 & 1616 & -- & -- & -- & 3191 & 1037 & -- & 16831 & ref \\
 & TAC-4DGS & 4284 & -- & 779 & 129 & 1496 & 1206 & 506 & 760 & 95 & 657 & 588 & -- & 10500 & 37.6\% \\
\bottomrule
\end{tabular}

\end{table*}

\section{Implementation Details}
\label{sec:suppl_details}

\paragraph{Baseline reproduction.}
The RD4DGS baseline numbers in our N3V table are taken from the RD4DGS paper~\cite{lee2025rd4dgs}, as our reproduction yielded results within 0.1-0.3\,dB PSNR and negligible size differences. Technicolor baseline numbers were obtained by running the public RD4DGS code with provided configurations. All TAC-4DGS experiments were conducted on a single NVIDIA RTX 4090 GPU.

\paragraph{Companding parameters.}
The logarithmic companding uses $\mu = \text{median}(\|\mathbf{v}\|)$ computed once from the pretrained model. Across N3V scenes, the rotation parameter is $\mu_\text{rot} \approx 0.26$ and the wavelet parameter is $\mu_\text{wv} \approx 0.49$--$0.57$. These values are identical across operating levels (shared pretrained checkpoint) but vary slightly between scenes.

\paragraph{Hyperparameters.}
The wavelet ECVQ uses codebook size $|\mathcal{C}| = 1024$, vector dimension $d = 3$, and rate-distortion weight $\lambda_\text{wv} = 1024$. Training follows RD4DGS: 30\,000 pre-training iterations followed by 10\,000 RDO iterations. The three coding techniques (delta rotation, position delta, companding)
add $<$5\% wall-clock overhead to the RDO stage.

\paragraph{Specific Implementation Details.}
Experiments evaluate sequences using $K = 36$ keyframes ($18$ retained wavelet approximation coefficients per dynamic Gaussian). Codebook capacities are configured as $M = 8192$ for scale, rotation, and DC color; $M = 4096$ for higher-order spherical harmonics; and $M = 1024$ for spatial wavelet coefficients.

Training follows a two-stage schedule: base 4DGS parameter learning (iterations $0$--$30{,}000$), followed by RDO fine-tuning (iterations $30{,}001$--$40{,}000$). At iteration $30{,}001$, codebooks are initialized via $k$-means clustering on companded attributes, and median parameters $\mu$ are fixed. Auxiliary metadata arrays are losslessly compressed using standard DEFLATE containers across the proposed models. We evaluate their gains in an ablation.

\section{Videos}
\label{sec:suppl_videos}

The supplementary material includes rendered comparison videos showing TAC-4DGS and the RD4DGS~\cite{lee2025rd4dgs} baseline side-by-side at compression levels 1 and 6 for two N3V scenes as well as one Technicolor scene. These videos demonstrate that TAC-4DGS maintains comparable visual quality to the baseline while operating at 42\% and 34\% lower bitrates, respectively. It exhibits similar temporal and flickering artefacts as the baseline and does not introduce novel flickering with the new compression in place.

\section{Code}
\label{sec:suppl_code}

The full TAC-4DGS codebase, including training scripts and evaluation scripts is available at: \url{https://github.com/StefanMSchulz/TAC-4DGS}. TAC-4DGS is implemented as an extension of the public RD4DGS~\cite{lee2025rd4dgs} repository, requiring only modifications to the trajectory coding stage (wavelet ECVQ, companding, delta rotation, position delta) with no changes to the rendering pipeline or the core 4DGS representations.

\end{document}